%% file: example_paper.tex
\RequirePackage{fix-cm}
\documentclass{article}

\usepackage{microtype}
\usepackage{graphicx}
\usepackage{subcaption}
\usepackage{booktabs,xcolor} 

\usepackage{hyperref}

\usepackage[preprint]{icml2027}

\makeatletter
\renewcommand{\printAffiliationsAndNotice}[1]{\global\icml@noticeprintedtrue
  \stepcounter{@affiliationcounter}%
  {\let\thefootnote\relax\footnotetext{\hspace*{-\footnotesep}\ificmlshowauthors #1\fi%
      \forloop{@affilnum}{1}{\value{@affilnum} < \value{@affiliationcounter}}{
        \textsuperscript{\arabic{@affilnum}}\ifcsname @affilname\the@affilnum\endcsname%
          \csname @affilname\the@affilnum\endcsname%
        \else
          {\bf AUTHORERR: Missing \textbackslash{}icmlaffiliation.}
        \fi
      }.%
      \ { }\textsuperscript{$\dagger$}Corresponding author.%
    }%
  }%
}
\makeatother

\usepackage{amsmath}
\usepackage{amssymb}
\usepackage{mathtools}
\usepackage{amsthm}
\usepackage{xcolor}
\usepackage{amsthm}
\newtheorem{theorem}{Theorem}[section]

\theoremstyle{definition}

\theoremstyle{remark}

\usepackage[capitalize,noabbrev]{cleveref}

\theoremstyle{plain}
\newtheorem{proposition}[theorem]{Proposition}

\theoremstyle{definition}

\usepackage[textsize=tiny]{todonotes}

\begin{document}

\twocolumn[
  \icmltitle{Behavioral Change Supervision for Sequential Decision Making}



  \icmlsetsymbol{equal}{*}
  \icmlsetsymbol{corr}{$\dagger$}

  \begin{icmlauthorlist}
    \icmlauthor{Liyuan Mao}{equal,sch1}
    \icmlauthor{Zhi Zhou}{equal,comp}
    \icmlauthor{Weinan Zhang}{sch1}
    \icmlauthor{Xianyuan Zhan}{sch2,corr}
  \end{icmlauthorlist}

  \icmlaffiliation{sch1}{Shanghai Jiao Tong University}
  \icmlaffiliation{sch2}{Institute for AI Industry Research (AIR), Tsinghua University}
  \icmlaffiliation{comp}{Xiongan AI Institute}

  \icmlkeywords{Machine Learning, ICML}

  \vskip 0.3in
]



\printAffiliationsAndNotice{\icmlEqualContribution}  

\input{0-abstract}

\input{1-introduction}

\input{2-preliminaries}

\input{3-method}

\input{4.1-experiment}


\input{5-relatedwork}

\input{6-conclusions}

\clearpage

\bibliography{example_paper}
\bibliographystyle{icml2027}

\newpage
\appendix
\onecolumn
\input{App-proof}
\input{App-pseudocode}

\input{App-Experimental_detail}

\end{document}

%% file: 0-abstract.tex
\begin{abstract}
In this work, we develop a learning paradigm of sequential decision making that extracts and exploits information about behavioral changes (shifts in policy behavior along trajectories). Inherent in the structure of sequential data, this information is crucial yet largely overlooked. We start from two fundamental but deceptively simple questions: how to characterize behavioral change in the data, and how should the learner interpret it? Answers applicable across diverse problem settings and policy types are nontrivial. 
Behavioral change admits a principled and general characterization through differences between the policy’s probability measures across states. 
To clearly interpret this change, the learner should use its corresponding first-order variation with respect to the state.
These answers exactly constitute a new policy supervision paradigm, which we call \textbf{behavioral change supervision (BCS)}. The first identifies what provides the supervisory signal; the second specifies which learner quantities are supervised. From these principles, we derive tractable objectives for classical and modern policies, including Gaussian and flow policies. Extensive experiments demonstrate that BCS significantly improves performance in both RL and IL. In-depth analyses substantiate the rationale behind both answers and show that the near-orthogonality of the BCS gradient could enable generalization beyond the data support.
\end{abstract}

%% file: 1-introduction.tex
\section{Introduction}
Amid the growing emphasis on scaling sequential decision making\citep{shao2024deepseekmath, intelligence2025pi}, exploiting the structure and information within sequential data is also vital \cite{wu2019behavior, mysore2021regularizing}. Sequential data tell us not only what actions were taken in different situations, but also how behavior changed as the interaction unfolded. For example, robot walking data reveals both how each joint applies force in a motion and how it adjusts this force as the motion shifts. These changes offer a natural source of supervision beyond fitting individual decisions. Intuitively, fitting behaviors at sequential states primarily involves learning pointwise on them \cite{schulman2017proximal, mnih2013playing}. 
However, while the observed data is pointwise, the state shifts gradually through an underlying process, and how policy behavior should adapt along the shift is also learnable.
When a policy learns such behavioral changes, behavior at states in their neighborhoods, particularly along state-change directions, can naturally emerge.
Connecting the data points in this way allows a dataset to provide supervision signals far beyond its support, offering hope for robust policy learning in real-world tasks where collecting data is expensive. Conventional supervision in policy learning focuses on what behavior to produce in a given situation \cite{iql, ross2011reduction}. Such supervision is referred to as zeroth-order supervision, as it concerns the behavior itself without considering its derivatives with respect to the state \cite{cheng2026higherorder}. Existing work has also explored higher-order information about how behavior changes across situations, using this information either directly as supervision or indirectly in policy optimization \cite{cheng2026higherorder, hafner2019dream}.

Learning from behavioral changes in a general and principled manner is deceptively simple. Existing attempts are either restricted to specific settings (e.g., with differentiable dynamics or with accessible expert policy) \cite{liao2026supermimic, pfrommer2022tasil}, or hold only when action sequence satisfies specific temporal dependencies (e.g., action noise following an Ornstein–Uhlenbeck process) \cite{cheng2026higherorder}. Two fundamental questions remain unaddressed: how to characterize behavioral change in the data, and how should the learner interpret it? In this work, we answer both questions and thereby establish a theoretical and practical foundation for behavioral change supervision. Based on them, we further derive tractable training objectives.

To answer the first question, we examine what behavioral change means for deterministic and stochastic policies. For deterministic policies, differences in action outputs directly describe how behavior changes between states. For the more widely used stochastic policies, however, behavioral change is not as straightforward to characterize. The pattern of differences between action random variables depends not only on their individual properties but also on the dependency between them \cite{lindvall2002coupling}. Since such dependencies can be diverse and complex in real-world data, we seek a characterization of behavioral change that remains valid under any such dependency. Our key insight is that the action distribution at each state is unaffected by the particular dependency underlying the data. Therefore, we measure behavioral change through differences in the probabilities assigned by the action distributions, rather than differences between paired action samples. We formalize this distributional change as a signed-measure, yielding a supervisory target for stochastic policies that is invariant to such dependencies. We further prove that overlooking the effects of such dependencies can harm policy learning, while our signed-measure formulation neatly sidesteps this issue.

The second question concerns how the model should interpret these distributional supervisory signals during training. Since the target signed measures established in the first answer admit a direct counterpart on the learner side, we develop a method directly minimizing the measure distance between the learner and target signed measures. Specifically, we use kernel embeddings to transform signed measure matching into a tractable objective, and use the first-order variation of the learner-side kernel embedding difference to make the interpretation clearer. To understand the necessity of the latter, we Taylor-expand the kernel embedding difference. The full difference mixes contributions from multiple orders of variation, allowing errors at different orders to compensate for one another. Matching such aggregate change can therefore hinder policy learning from the behavioral change target. In contrast, we retain only the first-order variation on the learner side, computed via Jacobian–vector products (JVPs). The model is thus trained to explain the observed change with the first-order component rather than a mixture of orders, avoiding error cancellation across orders.
We also show that this can yield a distinct gradient signal nearly orthogonal to that from fitting individual actions, suggesting that it provides supervision in directions that individual-action fitting alone largely misses.

Together, these two questions capture the two fundamental aspects of behavioral change supervision (BCS).
The first answer identifies what provides the supervision signal, while the second answer specifies which learner quantities are supervised.
For Gaussian-based policies, we further exploit their distributional structure to simplify the computation of the objective, avoiding multi-sample estimation over learner actions and thus reducing sampling noise and improving computational efficiency.

We conduct extensive experiments spanning both imitation learning and reinforcement learning, and including challenging benchmarks such as LIBERO \cite{liu2023libero} and OGBench \cite{park2025ogbench}. The results demonstrate the effectiveness of our framework in improving policy performance across these settings. Beyond overall performance, our analyses demonstrate the rationale behind both answers, and reveals that the near-orthogonality of BCS gradients could drive generalization beyond data support. Taken together, these findings demonstrate that our formulation of first-order supervision is not only theoretically grounded but also practically valuable for learning from sequential data.

%% file: 2-preliminaries.tex
\section{Preliminaries}

We consider a Markov decision process with state space \(\mathcal S\), action space \(\mathcal A\), and dynamics \(P\) \cite{bellman1957markovian}. At each step, the agent outputs an action \(a_s(\theta):=\pi_\theta(s)\), and the environment transitions to \(s'\sim P(\cdot\mid s,a_s(\theta))\). Policy learning seeks a high-performing policy \(\pi_\theta(s)\), so a standard approach is to fit policy behavior at individual states \cite{agarwal2021theory}. Yet sequential data also reveal how policy behavior changes as the state shifts, and this change is also learnable, with profound implications. Although data samples are pointwise, their states shift gradually through a process. To determine how to behave at states beyond the data support (e.g., intermediate states during this process), behavior learning at individual states typically requires additional data samples at those states. By contrast, explicitly learning how policy behavior should change with the state enables extrapolation to out-of-sample states for free.

Prior work has attempted to learn from such behavioral change. Most approaches do not develop tailored methods, instead treating behavioral change as a link in backpropagation through actions across rollout timesteps or constraining it to regularize the policy \cite{hafner2019dream, lee2024gradient}. \citet{cheng2026higherorder} pursue a tailored method; like our formulation, they explicitly learn from the behavioral change given two consecutive state-action pairs \((s_0,a_0),(s_1,a_1)\).
However, they characterize this change via action difference \(\Delta a:=a_1-a_0\), which is problematic for stochastic policy. In the next section, we establish a general paradigm for learning from behavioral changes by answering the two fundamental questions.

%% file: 3-method.tex
\section{Behavioral Change Supervision}
\subsection{How to Characterize Behavioral Change?}
\begin{figure}[t]
    \centering
    \graphicspath{{figures/}{./}}
    \includegraphics[width=0.95\linewidth,clip]{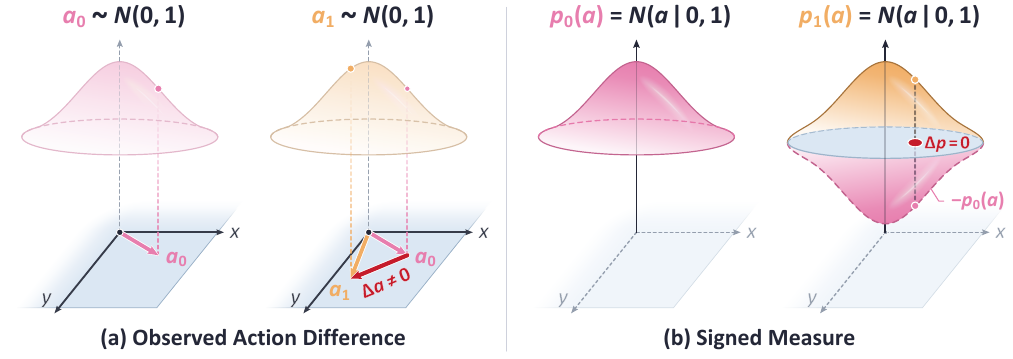}
    \caption{Two characterizations of behavioral change (colored in red). (a): The observed action difference is always nonzero while the policy distribution is completely unchanged. (b): The probability difference is zero everywhere in the probability space.}
    \label{fig:method-coupling}
\end{figure}

Before presenting our answer to the question of how to characterize behavioral change in the data, we first examine the widely used observed action difference $\Delta a$.
For a deterministic policy, the action output fully characterizes the policy's behavior at each state, so $\Delta a$ directly describes the behavioral change.
However, it fails to characterize behavioral change for stochastic policies, despite remaining intuitively appealing.
An illustrative example is given in Fig.~\ref{fig:method-coupling} (a). When data are collected independently at $s_0$ and $s_1$ (as is often the case in RL) with the identical policy, the policy behavior does not change at all, yet $\Delta a$ is almost surely \textbf{nonzero}, which seems contradictory.

This contradiction arises from the dependency between $A_0$ and $A_1$ (mathematically described as coupling).
If this dependency is ignored, directly treating $\Delta a$ as the behavioral change and using it to provide supervision can be detrimental to policy learning (see Theorem~\ref{theorem:cross-state coupling} and Appendix~\ref{app:theorem:cross-state-coupling} for the proof and concrete examples).
Since such dependencies in the data can be complex and unknown, we seek a coupling-invariant characterization of behavioral change that admits a tractable objective.

\begin{theorem}
    When the cross-state coupling in the data is unknown, matching the distribution of action differences ($a_1-a_0$) can be incompatible with matching the action distributions at the two states ($a_0$ and $a_1$), even when each objective can be satisfied separately.
    \label{theorem:cross-state coupling}
\end{theorem}

Our key insight is that although the coupling determines how actions are paired when forming $A_1-A_0$, it does not change the action distribution at either state.
We therefore characterize behavioral change through \textbf{the difference of action distributions} rather than \textbf{the distribution of action difference}.
In the same example, the difference of action distributions (Fig.~\ref{fig:method-coupling}(b)) is identically zero under any coupling.
Formally, let $p_{i} := \pi(\cdot \mid s_i)$ denote the action
distribution in the data at state $s_i$, for $i \in \{0,1\}$. We define the supervisory target as the difference between these distributions,
which is a \textit{signed measure}:

\begin{equation}
    \Delta p := p_{1} - p_{0},
    ~
    \Delta p(a) = p_{1}(a) - p_{0}(a).
    \label{eq:data-signed-change}
\end{equation}
Here, $p_{i}(a)$ denotes the density at action $a$, so $\Delta p(a)$
compares the densities at the same action across the two states.
The target thus captures where in the action space probability density increases or decreases as the state changes from \(s_0\) to \(s_1\), rather than how two sampled actions differ. The following proposition establishes the target’s coupling invariance and compatibility with zeroth-order supervision.

\begin{proposition}
\label{prop:signed-change-compatibility}
The behavioral change target $\Delta p = p_{1} - p_{0}$ is invariant to the
choice of coupling between $p_{0}$ and $p_{1}$. Moreover, any policy
$\pi_\theta$ that satisfies $\pi_\theta(\cdot \mid s_i) = p_{i}$
for $i \in \{0,1\}$ also satisfies
$
    \pi_\theta(\cdot \mid s_1) - \pi_\theta(\cdot \mid s_0) = \Delta p.
$
Thus, the signed-measure target is always compatible with
zeroth-order supervision.
\end{proposition}

The proof is given in Appendix~\ref{app:prop:signed-change-compatibility}.
This proposition provides the target signed measure with a direct
counterpart on the learner side: the difference between the learner's
action distributions, $\pi_\theta(\cdot \mid s_1) - \pi_\theta(\cdot \mid s_0)$.
A further reason for choosing this target is that it admits a tractable
objective for directly matching these two signed measures, as we show
in the next section.
The above discussion clearly answers the first question of which changes in sequential data should serve as supervision.

\subsection{How Should Learner Interpret Behavioral Change?}
In this section, we continue by addressing our second question of how the learner should interpret this behavioral change during training.
\subsubsection{A Direct Interpretation via Kernel Embeddings}
We begin by identifying a straightforward way to match the learner’s signed measure to the behavioral change target $\Delta p$, namely by minimizing their measure distance. Specifically, as on the data side, we define the learner-side signed measure and give the corresponding objective in Eq. (\ref{eq: distance of two signed measures}), with \(d\) denoting a distance between signed measures. Note that, following measure-theoretic convention, we refer to action distributions as probability measures and to their differences as signed measures throughout what follows.
\begin{equation}
\label{eq: distance of two signed measures}
\begin{gathered}
\Delta p(\theta):=p_{1}(\theta)-p_{0}(\theta),
\qquad
\min_\theta\;d\!\left(\Delta p(\theta),\Delta p\right)
\end{gathered}
\end{equation}
The requirement that \(d\) apply to signed measures rules out familiar choices such as KL distance. This calls for a tailored objective that admits a tractable estimator based on a single observed data action pair, since training relies on a collected dataset rather than direct access to \(\Delta p\). We find an elegant solution by choosing \(d\) to be the measure distance induced by a characteristic kernel (e.g., the Gaussian kernel \(k(x,y)=\exp(-\|x-y\|^2/2\sigma^2)\)).

This choice has two appealing properties. First, the kernel distance admits an equivalent expression as the norm of the difference between the two kernel embeddings (Eq. (\ref{eq:dk-def}))~\cite{gretton2012kernel}. Kernel embedding turns a \textbf{difference between action distributions} into an \textbf{expected difference between embedded actions} (Eq. (\ref{eq:mu-def})). Using this, we derive a one-sample estimator of the training objective in Eq. (\ref{method eq:Lhat}). Second, a characteristic kernel ensures that the two signed measures are equal if and only if their embeddings are equal (Eq. (\ref{eq:delta-equiv}))~\cite{simon2018kernel}, making \(d_k\) an exact optimization criterion for signed-measure matching. Formal characterizations are given in Theorem \ref{theorem:one-data-pair-estimator}, with proof in Appendix~\ref{app:theorem:one-data-pair-estimator}.

\begin{subequations}\label{eq:delta-embedding}
\begin{align}
&d_k(\Delta p(\theta),\Delta p)
:=\bigl\|\mu_k(\Delta p(\theta))-\mu_k(\Delta p)\bigr\|_{\mathcal H_k},
\label{eq:dk-def}\\
&\mu_k(\Delta p(\theta))=\underset{a_0(\theta), a_1(\theta)}{\mathbb E}\!\left[k(a_1(\theta),\cdot)-k(a_0(\theta),\cdot)\right];
\label{eq:mu-def}
\end{align}
\end{subequations}

\begin{equation}\label{eq:delta-equiv}
\begin{aligned}
\Delta p(\theta)=\Delta p &\Longleftrightarrow
 \mu_k(\Delta p(\theta))=\mu_k(\Delta p) \\
&\Longleftrightarrow d_k(\Delta p(\theta),\Delta p)=0.
\end{aligned}
\end{equation}

\begin{theorem}
\label{theorem:one-data-pair-estimator}
Let $\{(s_0,a_0),(s_1,a_1)\}\sim \mathcal{D}$ be a single data sample consisting of two
consecutive state-action pairs. At these same states, draw two independent
learner action pairs $(a_0(\theta),a_1(\theta))$ and
$(a'_0(\theta),a'_1(\theta))$.
Then $\widehat{\mathcal{L}}_k$ gives a training estimator
for $\mathcal{L}_k$ that can be evaluated using only
this single data sample. Minimizing $\mathcal{L}_k$ is an exact optimization criterion for signed-measure matching.
\end{theorem}
\begin{align}
\mathcal L_{k}
&=\mathbb E_{(s_0,s_1)}
\!\left[d_k^2\!\left(\Delta p(\theta),\Delta p\right)\right],
\label{eq:L}\\[2pt]
\widehat{\mathcal L}_{k}
&=
     k\bigl(a_1(\theta),a'_1(\theta)\bigr)
    +k\bigl(a_0(\theta),a'_0(\theta)\bigr)
    \notag\\[2pt]
&
    -2k\bigl(a_1(\theta),a'_0(\theta)\bigr)
    -2k\bigl(a_1(\theta),a_1\bigr)
    +2k\bigl(a_1(\theta),a_0\bigr)
    \notag\\[2pt]
&
    +2k\bigl(a_0(\theta),a_1\bigr)
    -2k\bigl(a_0(\theta),a_0\bigr).
\label{method eq:Lhat}
\end{align}

Appendix~\ref{app:direct-matching} provides pseudocode for behavioral change supervision based on Eq. (\ref{method eq:Lhat}) and a more general estimator that uses additional independent action pairs from the learner. Although this straightforward interpretation offers an elegant route to a practical training objective, a closer look reveals that it is not the most suitable one. The reason is that matching the learner’s embedded signed measure between the two states to the data side allows errors at different orders to compensate for one another, hindering the policy to learn from behavioral change target.

\subsubsection{A Clearer Interpretation through First-Order Variation}

Let \(m_\theta(s):=\mu_k(\pi_\theta(\cdot\mid s))\) and \(\delta s:=s_1-s_0\). Expanding the learner’s embedded change $\mu_k(\Delta p_\theta)$ around \(s_0\) along \(\delta s\) gives Eq. (\ref{eq:taylor-exp-a}). An analogous expansion applies to $\mu_k(\Delta p)$ using \(m(s)\). Substituting both expansions into \(\mathcal L_k\) gives Eq. (\ref{eq:taylor-exp-b}). Importantly, errors across orders can cancel inside the squared norm in Eq. (\ref{eq:taylor-exp-b}): when their sum is zero, the objective provides no gradient to correct them individually, even if the learner’s variation is incorrect at every order.

\begin{subequations}\label{eq:taylor-exp}
\begin{align}
&\mu_k(\Delta p_\theta)
= m_\theta(s_1)-m_\theta(s_0) \notag\\
&= \nabla_s m_\theta(s_0)^\top \delta s
   + \tfrac12\,\delta s^\top \nabla_s^2 m_\theta(s_0)\,\delta s
   + \cdots .
\label{eq:taylor-exp-a}
\end{align}
\begin{align}
\mathcal L_k
&= \Bigl\|
     \nabla_s(m_\theta-m)(s_0)^\top \delta s \notag\\
&\quad
   + \tfrac12\,\delta s^\top \nabla_s^2(m_\theta-m)(s_0)\,\delta s
   + \cdots
   \Bigr\|^2 .
\label{eq:taylor-exp-b}
\end{align}
\end{subequations}

To address this, our key insight is to interpret the same behavioral change target through the learner’s first-order term alone (i.e., $\nabla_s m_\theta(s_0)^\top\delta s$), rather than through the sum of all terms across orders. Specifically, instead of matching the full embedding difference \(m_\theta(s_1)-m_\theta(s_0)\) to the target, we use a Jacobian–vector product (JVP) to compute the first-order term at \(s_0\) along the observed state displacement \(\delta s=s_1-s_0\), and match this term to the same target. Intuitively, since consecutive states are typically close, the behavioral change target $\mu_k(\Delta p)$ can serve as an approximation of the target first-order term. The following theorem presents the resulting objective and establishes its one-sample estimator. Moreover, we prove that the error in this target approximation can be well-bounded.

\begin{theorem}
\label{theorem: jvp objective exists one sample estimator}
    Following the notation above, Eq. (\ref{eq:jvp-loss}) gives $\mathcal L_k^{1\mathrm{st}}$ where behavior change target $\mu_k(\Delta p)$ is interpreted through the learner’s first-order term $\nabla_s m_\theta(s_0)^\top\delta s$.
    Similar with $\mathcal L_{k}$, $\mathcal L_k^{1\mathrm{st}}$ has a tractable one-sample estimator (as is given in Appendix~\(\ref{app:theorem:jvp-objective-exists-one-sample-estimator}\)). Under a mild local smoothness condition, $\mu_k(\Delta p)$ approximates the first-order target $\nabla_s m(s_0)^\top\delta s$ with an $O(\| \delta s \|^2)$ error.
\end{theorem}
\begin{subequations}\label{eq:jvp}
\begin{equation}
\mathcal L_k^{1\mathrm{st}}
=
\left\|
\operatorname{JVP}(m_\theta;\,s_0,\delta s)
-
\mu_k(\Delta p)
\right\|_{\mathcal H_k}^{2}.
\label{eq:jvp-loss}
\end{equation}
\begin{equation}
\left\|
\mu_k(\Delta p)
-
\operatorname{JVP}(m;\,s_0,\delta s)
\right\|_{\mathcal H_k}
=
O\!\left(\|\delta s\|^2\right).
\label{eq:jvp-approx}
\end{equation}
\end{subequations}

The proof is in Appendix~\ref{app:theorem:jvp-objective-exists-one-sample-estimator}. Note that there exists two ways of calculating the JVP of the kernel embedding difference in Eq. (\ref{eq:jvp-loss}), using the JVP of a reparameterized action sample ($a_\theta(s_0, \epsilon)$) or the JVP of the action log probability ($\log\pi_\theta(a|s_0)$). We provide the pseudocode for them in Appendix~\ref{app:first-order-algorithm}. For policies with suitable distributional structure (e.g., Gaussian policies), we further derive a closed-form expression for the squared kernel embedding distance in Eq. (\ref{eq:jvp-loss}). By analytically integrating out learner actions, we avoid Monte Carlo estimation over them, as detailed in Section~\ref{section: algorithm instantiation}. Together, these complete the learner-side formulation of behavioral change supervision from a first-order supervision perspective, thereby answering the second question.

\subsubsection{Emergent Near-Orthogonality of Gradients}
\label{sec:subsubsection 3}
Although we introduce JVP to prevent errors across orders from compensating for one another, we surprisingly find that, behavioral change supervision in this way yields a parameter gradient nearly orthogonal to the gradient from zeroth-order policy learning. This indicates that supervising JVP with behavioral change target provides a distinct learning signal: it points in a direction in parameter space that fitting individual actions alone largely misses. We also provide an explanation for how this orthogonality can arise.

\begin{table}[!ht]
    \centering
    \caption{Observed gradient orthogonality across diverse benchmarks and datasets. Details are given in Appendix~\ref{app:gradient_details}.}
    \label{tab:bcs-orthogonality}
    \small
    \setlength{\tabcolsep}{0pt}
    \renewcommand{\arraystretch}{1.12}
    \begin{tabular*}{0.80\linewidth}{@{\extracolsep{\fill}}llr@{}}
        \toprule
        Benchmark & Coverage & Orthogonality \\
        \midrule
        D4RL    & 12 datasets & \textbf{97.7\%} \\
        OGBench & 35 tasks    & \textbf{96.9\%} \\
        LIBERO  & 40 tasks    & \textbf{95.7\%} \\
        \bottomrule
    \end{tabular*}
\end{table}

The above results demonstrate the near-orthogonality between the gradients induced by first-order supervision using JVP and zeroth-order supervision. Prior work has explored the benefits of orthogonal gradients \cite{yu2020gradient, farajtabar2020orthogonal}, while we show in Section~\ref{experiments: In-depth Analysis with Empirical Results} that near-orthogonality could drive generalization beyond data support. Here, the notable observation is that this near-orthogonality emerges naturally from the JVP-based objective, without explicitly orthogonalizing any gradients \cite{mao2024odice}. Proposition~\ref{prop:gradient-orthogonality} provides an intuitive geometric explanation for this observation. For an action dimension, the correlation between the gradients of a zeroth-order loss (calculated from \(a_\theta(s)\)) and a first-order loss (calculated from \(\nabla_s a_\theta(s)\)) can be interpreted through the geometry of \(\nabla_\theta a_\theta(s)\), viewed as a state feature in the neural tangent kernel (NTK) representation. Along the state-change direction, if this feature approximately preserves its norm while changing primarily in direction, the two gradients are nearly orthogonal. The proof is provided in Appendix~\ref{app:prop:gradient-orthogonality}, and we also present empirical evidence in Appendix~\ref{app: Empirical Evidence of Orthogonality's Geometric Interpretation} that changes in these state features are indeed dominated by rotation rather than changes in norm.
\begin{proposition}
    Let \(\psi(s)\) denote \(\nabla_\theta a_\theta(s)\), which is the NTK
feature of state \(s\). Let \(g^{0\mathrm{th}}\) and \(g^{1\mathrm{st}}\)
be the parameter gradients of the zeroth-order objective and the BCS
objective (constructed respectively from \(a_\theta(s_0)\) and
\(\nabla_s a_\theta(s_0)^\top\delta s\)).
The following geometric interpretation holds,
\[
 \left|\cos\!\left(g^{0\mathrm{th}},g^{1\mathrm{st}}\right)\right|
 =
 \frac{\left|\bigl[\nabla_s\|\psi(s)\|\bigr]_{s=s_0}^{\top}\delta s\right|}
      {\left\|\nabla_s\psi(s_0)^\top\delta s\right\|}.
\]
This ratio measures how much of the total first-order change in $\psi(s_0)$ along $\delta s$ comes from radial change.
\label{prop:gradient-orthogonality}
\end{proposition}

\subsection{Instantiation across Settings and Policy Types
}
\label{section: algorithm instantiation}
We continue to instantiate our framework for specific policy families and sequential decision-making settings. Behavioral change supervision can serve as an effective auxiliary objective in both imitation learning (IL) and reinforcement learning (RL), with policy families ranging from Gaussian to flow-based policies. As shown in the proof of Theorem \ref{theorem: jvp objective exists one sample estimator}, \(\mathcal L_k^{1\mathrm{st}}\) can be computed whenever \(\nabla_s a_\theta(s_0,\epsilon)\) or \(\nabla_s\log\pi_\theta(a\mid s_0)\) is available. For Gaussian policies, differentiating through action sampling and log probabilities is already standard in actor–critic and policy-gradient methods \cite{haarnoja2018soft, schulman2017proximal}, so obtaining the corresponding state derivatives is straightforward. For flow policies, these derivatives can be obtained using adjoint methods \cite{chen2018neural}. Moreover, for Gaussian policies with a Gaussian RBF kernel, we derive closed-form expression for the squared kernel embedding distance in Eq. (\ref{eq:jvp-loss}), without relying on Monte Carlo estimation like Eq. (\ref{eq:Lhat}). This eliminates the need to sample learner actions, removing the associated sampling cost and noise and making its implementation more practical and computationally efficient. The explicit expression of this objective for Gaussian policy, along with the complete instantiation for flow policy are provided in Appendix~\ref{app:practical-implementation}.

The final step in applying this supervision to sequential decision making is determining which data to learn behavioral changes from under different settings. When a dataset contains suboptimal data, we seek to learn behavioral changes from high-quality data rather than low-quality data. In IL, the dataset is collected by an expert policy, so all data can be used for behavioral-change supervision. In RL, however, we do not wish to learn the behavior or its changes from suboptimal data collected by the behavior policy. A line of RL methods uses weighted regression and critic-based action weights \(w(a)\) to selectively learn from high-quality actions \cite{nair2020awac, iql}. We find that a corresponding approach applies to our behavioral-change objective: we multiply the per-data-sample objective in Eq. (\ref{eq:jvp-loss}) by the product \(w(a_0)w(a_1)\) (i.e., the weights of the two consecutive actions in the data). The resulting objective supervises \textbf{exactly} the behavioral change of the target policy induced by weighted regression, so incorporating our behavioral-change supervision into RL does not affect optimality. The formal theorem, proof, and full pseudocode are provided in Appendix~\ref{app:theorem:rl-product-reweighting} and Algorithm~\ref{alg:rl-weighted-bcs}.

%% file: 4.1-experiment.tex
\section{Experiments}
\begin{table*}[t]
\centering
\color{black}
\caption{Results on OGBench. Following official evaluation protocol, we report final success rates (\%). Unless otherwise stated, all subsequent results are averaged over three random seeds, with \(\pm\) denoting the standard deviation. Moreover, bold marks each group's highest mean, including ties. Arrows show changes from baseline in percentage points. See Appendix~\ref{app:Experimental Details} for experimental details.}
\label{tab:ogbench-policy-comparison}
\fontsize{8.32}{9.9}\selectfont
\setlength{\tabcolsep}{8pt}
\renewcommand{\arraystretch}{1}
\setlength{\aboverulesep}{1.42pt}
\setlength{\belowrulesep}{1.42pt}
\newcommand{\ogslot}[2]{\makebox[#1pt][l]{\rule[-.24em]{0pt}{1.03em}\hspace{2pt}#2}}
\newcommand{\ogstd}[1]{{\color{black!58}\mdseries\unboldmath
  \fontsize{6.36}{8}\selectfont\(\pm#1\)}}
\newcommand{\ogchange}[2]{{\color{black!75}\fontsize{6.36}{8}\selectfont(\({#1}\)#2)}}
\newcommand{\ogbestgain}[1]{{\fontsize{6.36}{8}\selectfont
  \bfseries\boldmath\scriptspace=0pt (\({\uparrow_{}}\)#1)}}
\newcommand{\ogscore}[2]{\ogslot{30}{#1\kern.4pt\ogstd{#2}}}
\newcommand{\ogwin}[2]{\ogscore{\textbf{#1}}{#2}}
\newcommand{\ogavg}[2]{\ogslot{30}{#1\kern.8pt#2}}
\newcommand{\ogtopavg}[2]{\ogavg{\textbf{#1}}{#2}}

\newcommand{\oghead}[2]{\ogslot{#1}{\fontsize{8}{9.9}\selectfont #2}}
\newcommand{\oggroupgap}{36pt}
\resizebox{\textwidth}{!}{%
\begin{tabular}{@{}l
  l@{\hspace{6pt}}l@{\hspace{6pt}}l@{\hspace{8pt}\hspace{\oggroupgap}}
  l@{\hspace{4pt}}l@{\hspace{4pt}}l@{}}
\toprule
& \multicolumn{3}{@{}c@{\hspace{\oggroupgap}}}{\textbf{Gaussian Policy}}
& \multicolumn{3}{@{}c@{}}{\textbf{Flow Policy}} \\
\cmidrule[.4pt](r{\oggroupgap}){2-4}\cmidrule[.4pt]{5-7}
Task Category
  & \oghead{30}{IQL} & \oghead{42}{+HOAS} & \oghead{36}{+BCS}
  & \oghead{30}{FIQL} & \oghead{52}{+HOAS} & \oghead{46}{+BCS} \\
\midrule
antmaze-large-navigate
  & \ogscore{50}{12} & \ogscore{57}{11} & \ogwin{72}{12}
  & \ogscore{17}{10} & \ogscore{12}{8} & \ogwin{20}{8} \\
antmaze-giant-navigate
  & \ogscore{4}{1} & \ogscore{3}{2} & \ogwin{6}{3}
  & \ogscore{0}{0} & \ogscore{0}{0} & \ogscore{0}{0} \\
humanoidmaze-medium-navigate
  & \ogscore{26}{6} & \ogscore{25}{5} & \ogwin{28}{5}
  & \ogscore{27}{8} & \ogscore{11}{6} & \ogwin{28}{4} \\
humanoidmaze-large-navigate
  & \ogscore{2}{1} & \ogscore{1}{2} & \ogwin{3}{2}
  & \ogscore{0}{0} & \ogscore{0}{0} & \ogscore{0}{0} \\
scene-play
  & \ogscore{20}{7} & \ogscore{20}{6} & \ogwin{30}{7}
  & \ogwin{32}{4} & \ogscore{21}{10} & \ogscore{31}{5} \\
puzzle-3x3-play
  & \ogscore{9}{7} & \ogscore{10}{2} & \ogwin{12}{8}
  & \ogwin{16}{6} & \ogscore{11}{3} & \ogscore{15}{4} \\
puzzle-4x4-play
  & \ogscore{8}{4} & \ogscore{10}{6} & \ogwin{12}{7}
  & \ogscore{1}{1} & \ogwin{2}{3} & \ogwin{2}{2} \\
\midrule
\textbf{Average Score (35 tasks)}
  & \ogavg{17}{} & \ogavg{18}{\ogchange{\uparrow}{1}} & \ogtopavg{23}{\ogbestgain{6}}
  & \ogavg{13}{} & \ogavg{8}{\ogchange{\downarrow}{5}} & \ogtopavg{14}{\ogbestgain{1}} \\
\bottomrule
\end{tabular}%
}
\end{table*}

\begin{table*}[t]
\centering
\color{black}
\caption{Results on D4RL MuJoCo in both IL and RL settings. We report final score in terms of the standard normalized return. 
During training, we use randomly sampled 10k transitions from each dataset for both IL and RL. Experimental details are provided in Appendix~\ref{app:Experimental Details}.}
\label{tab:d4rl-il-rl}
\fontsize{8.5}{10.1}\selectfont
\setlength{\tabcolsep}{0pt}
\renewcommand{\arraystretch}{1}
\setlength{\aboverulesep}{1.45pt}
\setlength{\belowrulesep}{1.45pt}
\newcommand{\dslot}[2]{\makebox[#1pt][l]{\rule[-.24em]{0pt}{1.03em}\hspace{2pt}#2}}
\newcommand{\dstd}[1]{{\color{black!58}\mdseries\unboldmath
  \fontsize{6.5}{8}\selectfont\(\pm#1\)}}
\newcommand{\dchange}[2]{{\color{black!75}\fontsize{6.5}{8}\selectfont(\({#1}\)#2)}}
\newcommand{\dbestgain}[1]{{\fontsize{6.5}{8}\selectfont
  \bfseries\boldmath\scriptspace=0pt (\({\uparrow_{}}\)#1)}}
\newcommand{\dscore}[2]{\dslot{29}{#1\kern.4pt\dstd{#2}}}
\newcommand{\dwin}[2]{\dscore{\textbf{#1}}{#2}}
\newcommand{\davg}[2]{\dslot{29}{#1\kern.8pt#2}}
\newcommand{\dtopavg}[2]{\davg{\textbf{#1}}{#2}}

\resizebox{\textwidth}{!}{%
\begin{tabular}{@{}l@{\hspace{7pt}}l@{\hspace{9pt}}
  *{3}{l@{\hspace{2pt}}l@{\hspace{2pt}}l@{\hspace{16pt}}}
  l@{\hspace{2pt}}l@{\hspace{2pt}}l@{}}
\toprule
& & \multicolumn{3}{@{}c@{\hspace{16pt}}}{\textbf{Gaussian IL}}
  & \multicolumn{3}{@{}c@{\hspace{16pt}}}{\textbf{Flow IL}}
  & \multicolumn{3}{@{}c@{\hspace{16pt}}}{\textbf{Gaussian RL}}
  & \multicolumn{3}{@{}c@{}}{\textbf{Flow RL}} \\
\cmidrule(r{16pt}){3-5}\cmidrule(r{16pt}){6-8}\cmidrule(r{16pt}){9-11}\cmidrule{12-14}
Environment & Dataset
  & \dslot{29}{Base} & \dslot{29}{+HOAS} & \dslot{29}{+BCS}
  & \dslot{29}{Base} & \dslot{29}{+HOAS} & \dslot{29}{+BCS}
  & \dslot{29}{IQL} & \dslot{29}{+HOAS} & \dslot{29}{+BCS}
  & \dslot{29}{FIQL} & \dslot{29}{+HOAS} & \dslot{29}{+BCS} \\
\midrule
Hopper & e
  & \dscore{50}{5} & \dscore{88}{25} & \dwin{104}{5}
  & \dscore{62}{14} & \dwin{96}{5} & \dscore{78}{5}
  & \dscore{81}{14} & \dscore{60}{18} & \dwin{106}{5}
  & \dscore{60}{9} & \dwin{100}{2} & \dscore{90}{3} \\
 & m
  & \dwin{46}{1} & \dscore{43}{7} & \dwin{46}{3}
  & \dscore{44}{4} & \dscore{42}{3} & \dwin{47}{1}
  & \dscore{48}{2} & \dscore{46}{1} & \dwin{54}{4}
  & \dscore{45}{1} & \dwin{47}{0} & \dscore{45}{2} \\
 & me
  & \dscore{48}{6} & \dscore{49}{4} & \dwin{53}{9}
  & \dscore{52}{5} & \dscore{49}{6} & \dwin{57}{8}
  & \dscore{58}{17} & \dscore{55}{15} & \dwin{72}{14}
  & \dscore{47}{2} & \dscore{44}{3} & \dwin{51}{6} \\
 & mr
  & \dwin{21}{3} & \dscore{19}{4} & \dscore{20}{1}
  & \dscore{23}{4} & \dscore{17}{8} & \dwin{24}{10}
  & \dscore{24}{13} & \dscore{20}{11} & \dwin{29}{5}
  & \dscore{17}{7} & \dwin{20}{3} & \dscore{19}{3} \\
\cmidrule{1-14}
HalfCheetah & e
  & \dscore{2}{1} & \dwin{26}{11} & \dscore{23}{11}
  & \dscore{17}{4} & \dscore{25}{5} & \dwin{34}{14}
  & \dscore{4}{2} & \dscore{8}{1} & \dwin{18}{3}
  & \dscore{3}{1} & \dwin{9}{3} & \dscore{5}{1} \\
 & m
  & \dwin{40}{1} & \dscore{37}{1} & \dscore{37}{0}
  & \dscore{40}{2} & \dscore{37}{2} & \dwin{41}{0}
  & \dscore{36}{2} & \dscore{36}{4} & \dwin{40}{1}
  & \dscore{37}{2} & \dscore{36}{6} & \dwin{40}{1} \\
 & me
  & \dscore{38}{1} & \dscore{36}{3} & \dwin{39}{1}
  & \dscore{34}{2} & \dscore{37}{2} & \dwin{40}{2}
  & \dscore{32}{2} & \dscore{34}{3} & \dwin{39}{3}
  & \dscore{38}{2} & \dscore{33}{1} & \dwin{40}{0} \\
 & mr
  & \dwin{24}{7} & \dscore{18}{16} & \dscore{17}{11}
  & \dwin{24}{3} & \dscore{20}{11} & \dwin{24}{9}
  & \dscore{27}{1} & \dscore{22}{7} & \dwin{31}{2}
  & \dwin{25}{5} & \dscore{18}{12} & \dscore{22}{8} \\
\cmidrule{1-14}
Walker2d & e
  & \dscore{38}{13} & \dscore{88}{11} & \dwin{100}{7}
  & \dscore{103}{8} & \dwin{106}{3} & \dscore{104}{1}
  & \dscore{50}{28} & \dscore{71}{31} & \dwin{99}{8}
  & \dscore{102}{2} & \dwin{107}{0} & \dscore{100}{4} \\
 & m
  & \dscore{47}{13} & \dscore{57}{14} & \dwin{59}{8}
  & \dscore{48}{9} & \dwin{62}{11} & \dscore{60}{7}
  & \dscore{45}{13} & \dscore{51}{6} & \dwin{62}{9}
  & \dscore{58}{10} & \dscore{51}{2} & \dwin{60}{5} \\
 & me
  & \dscore{42}{18} & \dscore{58}{35} & \dwin{74}{18}
  & \dscore{52}{9} & \dwin{69}{6} & \dscore{68}{16}
  & \dscore{40}{6} & \dscore{46}{17} & \dwin{81}{15}
  & \dscore{42}{2} & \dwin{63}{14} & \dscore{61}{9} \\
 & mr
  & \dscore{14}{6} & \dscore{12}{5} & \dwin{30}{6}
  & \dscore{8}{3} & \dwin{20}{5} & \dscore{17}{7}
  & \dscore{17}{2} & \dscore{17}{4} & \dwin{29}{7}
  & \dscore{14}{3} & \dscore{21}{10} & \dwin{24}{8} \\
\midrule
\multicolumn{2}{@{}l}{\textbf{Average}}
  & \davg{34}{} & \davg{44}{\dchange{\uparrow}{10}} & \dtopavg{50}{\dbestgain{16}}
  & \davg{42}{} & \davg{48}{\dchange{\uparrow}{6}} & \dtopavg{49}{\dbestgain{7}}
  & \davg{39}{} & \davg{39}{} & \dtopavg{55}{\dbestgain{16}}
  & \davg{41}{} & \dtopavg{46}{\dbestgain{5}} & \dtopavg{46}{\dbestgain{5}} \\
\bottomrule
\end{tabular}%
}
\end{table*}

In this section, we conduct extensive experiments to demonstrate the performance gains from behavioral change supervision in policy learning, validate the rationale behind our answers to the two questions, and provide further evidence for gradient near-orthogonality and generalization beyond the data support. To demonstrate performance improvements, we conduct standard experiments on widely used IL and RL benchmarks, while our in-depth analyses are based on some of the environments in them for more intuitive demonstrations.

\begin{figure}[!t]
    \centering
    \graphicspath{{figures/}{./}}
    \includegraphics[width=\linewidth,clip]{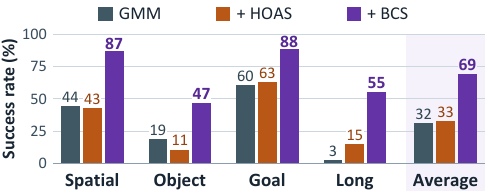}
    \caption{Following the training protocol in the LeRobot codebase,
    we train a separate policy for each LIBERO suite (4 in total),
    jointly learning all 10 tasks in one suite.
    We report average success rates
    after 20,000 steps. See
    Appendix~\ref{app:libero_full_results} for more details.}
    \label{fig:libero-gmm}
\end{figure}

\subsection{Results on Standard Benchmarks}
\label{sec:standard-benchmarks}
We use OGBench~\citep{park2025ogbench} as our RL benchmark and LIBERO~\citep{liu2023libero} as our IL benchmark, with D4RL~\citep{fu2020d4rl} supplementing both settings.
Although BCS can also directly exploit behavioral change information from replay
buffers in online settings, fixed datasets allow us to more
clearly assess its ability to leverage this information, which
is our primary goal. 
We follow the original protocols for OGBench and 
LIBERO (based on LeRobot~\citep{cadene2024lerobot}), while for the relatively simpler D4RL benchmark, we follow prior work~\citep{cheng2026higherorder} by 
reducing the dataset size to around 1\% and keeping all other settings unchanged.

\textbf{Baseline Methods.} Since BCS exploits information beyond that used in learning from individual states, we evaluate it as a plug-and-play addition to classic decision-making algorithms rather than as a standalone competitor. 
We choose BC and IQL~\citep{iql} as canonical IL and RL baselines, respectively, and demonstrate that behavioral change supervision significantly improves both. 
Starting from their Gaussian-policy implementations, 
we also implement their flow-based counterparts, Flow BC~\citep{cheng2026higherorder} (FBC) and Flow IQL (FIQL). While FBC is straightforward to implement, FIQL follows the FAWAC baseline implementation in the FQL paper~\citep{Park2025FlowQ}. We keep IQL-style critic learning unchanged and use the learned critic to reweight the flow-matching objective for policy extraction. We also include HOAS~\citep{cheng2026higherorder}, which similarly uses a plug-and-play objective to explicitly exploit behavioral change information. The key difference is that HOAS directly uses observed action differences as supervision and requires overly strong assumptions about temporal dependencies in action sequences. We provide further details of the baseline methods in Appendix~\ref{app:architectures}.

\textbf{Results and Interpretation.} Tables~\ref{tab:d4rl-il-rl}, and Figure~\ref{fig:libero-gmm} show that BCS delivers significant performance improvements across IL benchmarks. In RL, these improvements remain consistent and significantly surpass HOAS. This is because BCS tracks behavioral changes of the in-support optimal policy targeted by IQL in a principled manner, whereas HOAS still tracks those of the dataset behavior policy. Moreover, suboptimal data complicate temporal dependencies in action sequences, challenging HOAS’s assumptions, while BCS’s supervisory target remains invariant to such dependencies. The gains for FBC and FIQL are somewhat moderate, as differentiating through the full generation process with adjoint methods introduces substantial noise into the BCS gradient and departs from flow matching’s direct velocity-field learning; we will address this with a BCS framework that directly supervises the velocity field in a future version, as discussed in Section~\ref{sec: conclusion and discussion}. Detailed results are provided in Appendix~\ref{app:additional_results}.

\subsection{In-depth Analysis with Empirical Results}
\label{experiments: In-depth Analysis with Empirical Results}

Using empirical results from illustrative experiments on practical tasks, we analyze in depth the rationale behind the design choices in both answers and show that the near-orthogonality of the BCS gradient could enable generalization beyond the data support. We use selected tasks from the preceding benchmarks, deliberately modifying some experimental settings to facilitate these demonstrations. Experimental details are provided in Appendices~\ref{app:coupling_details}--\ref{app:cross_frequency}.

\begin{figure}[!t]
    \centering
    \includegraphics[width=0.96\linewidth]{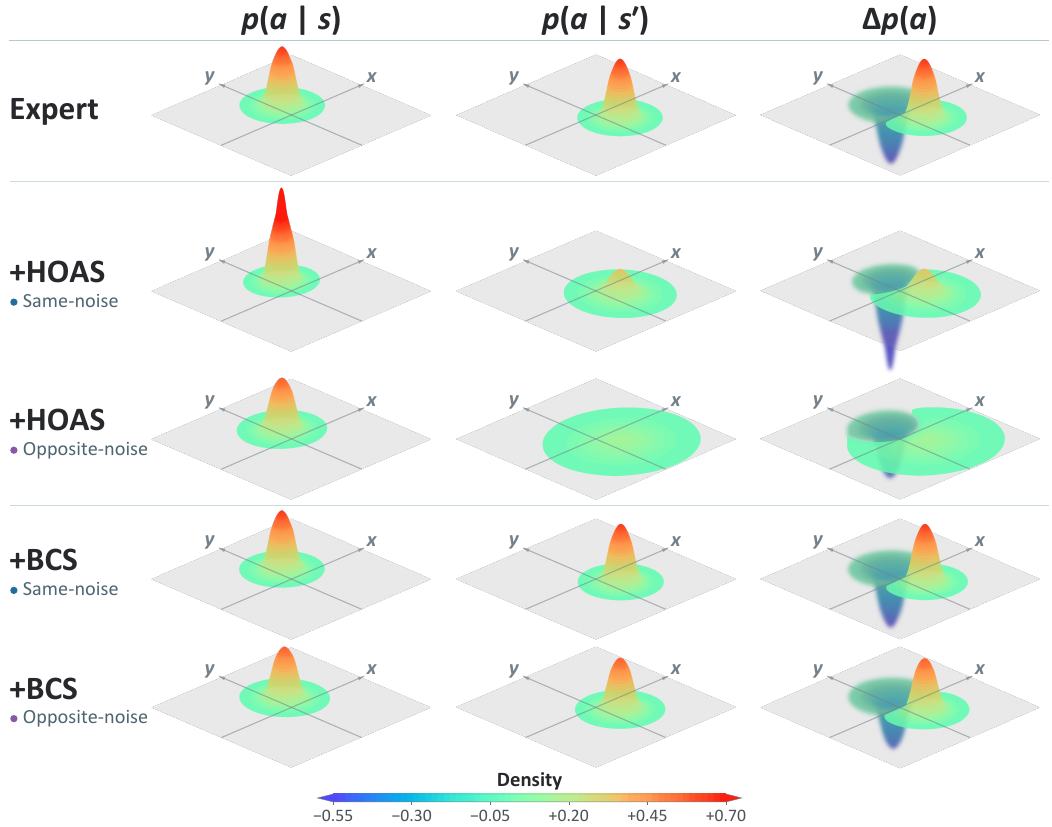}
    \caption{
    \textbf{Visualization of learned policies under different couplings.}
    For a consecutive state pair \((s_0,s_1)\) randomly sampled from the collected OGBench PointMaze dataset, we plot, from left to right, the action distributions 
    (\(p(\cdot\mid s_0)\), \(p(\cdot\mid s_1)\))
    and the corresponding signed measure defined as in Eq.~(\ref{eq:data-signed-change}), where 
    \(p\)
    denotes a different policy in each row. 
    We write coupling type under the method names. The color fade across the surface depicts the variation of the (signed) measure value.
    }
    \label{fig:coupling_invariance}
\end{figure}

\begin{figure}[!t]
    \centering
    \captionsetup{skip=14pt}
    \includegraphics[width=\linewidth]{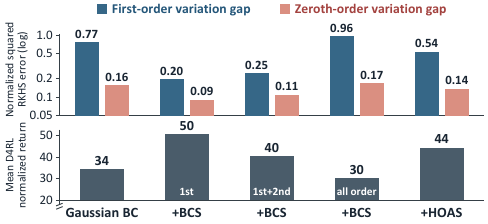}
    \caption{
    \textbf{Top: Comparison of zeroth- and first-order variation gaps based on Eq.~(\ref{eq:taylor-exp-b}).} 
    Metrics are calculated with the final checkpoints in the experiments in Table~\ref{tab:d4rl-il-rl}.
    We compute the zeroth-order variation gap by evaluating Eq.~(\ref{eq:taylor-exp-b}) without a Taylor expansion. 
    Access to the expert policy allows us to compute the first-order variation gap exactly, without finite-difference approximations. 
    The retained order of variation is annotated above `+BCS'.
    See Appendix~\ref{app:finite_local_details} for more results. \textbf{Bottom: Overall performance on D4RL MuJoCo tasks (IL setting).} Smaller zeroth- and first-order variation gaps correspond to higher performance.
    }
    \label{fig:finite_vs_local}
\end{figure}

\begin{figure*}[!t]
    \centering
    \includegraphics[width=\textwidth]{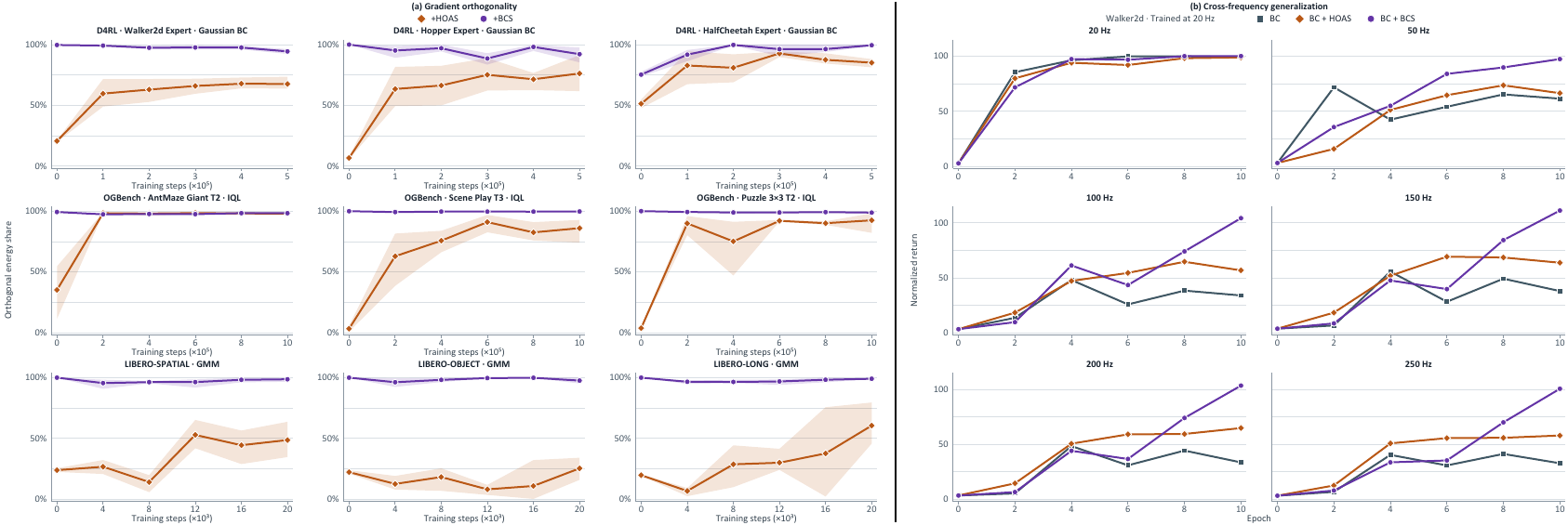}
    \caption{
    \textbf{(a): Orthogonality between \(g^{\mathrm{0th}}\) and \(g^{\mathrm{1st}}\) during training.}
    We track \(1-\cos^2(g^{\mathrm{0th}},g^{\mathrm{1st}})\) throughout training, with \(100\%\) indicating orthogonality. Results are based on three random seeds, and the shaded area spans the minimum and maximum values across seeds. We provide more results in Appendix~\ref{app:gradient_details}. \textbf{(b): Performance curves for policies trained at a lower control frequency and evaluated at a higher one.} Performance at the original control frequency largely saturates by epoch 6, after which only BCS yields further gains at the higher frequency. See Appendix~\ref{app:cross_frequency} for more experimental details.
    }
    \label{fig:jvp_orthogonality}
\end{figure*}

\textbf{Coupling invariance is vital to compatibility.} We demonstrate that the coupling invariance of BCS, as formalized in Proposition~\ref{prop:signed-change-compatibility}, is essential for compatibility between learning from behavioral change and learning at individual states. Our experiments use OGBench PointMaze, where \(s,a\in\mathbb{R}^2\), the agent learns to navigate out of a maze, and an expert policy is easy to obtain. We first collect a dataset using the expert policy under a particular action-sequence dependency. We then construct additional datasets by fixing \(s_0,s_1\) in every consecutive state-action pair \((s_0,a_0,s_1,a_1)\) and resampling \(a_0,a_1\) under different dependencies while preserving the expert action distribution at each state. Each method is trained as usual on \textbf{all} samples in each dataset; for ease of visualization, we randomly select \textbf{one} consecutive state pair to display the policy distributions (see Appendix~\ref{app:coupling_details} for more examples). Figure~\ref{fig:coupling_invariance} clearly shows that BCS consistently matches the expert policy distributions at both \(s_0\) and \(s_1\) regardless of the action-sequence dependency, whereas HOAS’s incorrect dependency assumptions cause clear distributional deviations; BCS’s coupling invariance is precisely what underlies this compatibility.

\textbf{First-order variation most clearly interprets behavioral change.} We demonstrate that, within our framework of directly minimizing the distance between the learner and target signed measures, the learner’s first-order variation is the most suitable quantity to supervise. As shown in Eq.~\ref{eq:taylor-exp-a}, the supervised learner quantity can be either the full embedded signed measure \(\mu_k(\Delta p_\theta)\) or the sum of its variations up to a given order. 
As shown in Figure~\ref{fig:finite_vs_local}, BCS using only first-order variation simultaneously achieves close matching between the learner and the target at both the zeroth and first orders. In contrast, increasing the expansion order worsens at least one of these matches.
Note that both training and evaluation use D4RL official training data. Since it also includes the corresponding expert policies, we can compute the learner–expert gaps in the zeroth- and first-order variations of their signed measures. We also report overall performance on D4RL, showing that the quality of these two matches is closely related to the learner–expert performance gap. Details are provided in Appendix~\ref{app:finite_local_details}.

\textbf{Near-orthogonality could enable generalization beyond the data support.} Figure~\ref{fig:jvp_orthogonality} shows the degree of orthogonality between the BCS gradient and the gradient from individual-state learning throughout training in the experiments from Section~\ref{sec:standard-benchmarks}. Near-orthogonality persists across benchmarks and at almost all training stages. Moreover, comparison with HOAS shows that near-orthogonality does not arise from JVP expansion alone, but also depends on the correctness of the objective. Intuitively, learning from behavioral change should provide information fundamentally different from that obtained by learning behavior at individual states, and we believe that this distinct gradient information could enable generalization beyond the data support. To validate this, we train policies at a lower control frequency and evaluate them directly at higher frequencies. On D4RL Walker2d with easily adjustable control frequency, we train an expert policy, collect sufficient data, and fully train all methods at the lower frequency before testing at higher frequencies. These higher-frequency evaluations necessarily involve states outside the low-frequency training data support, challenging policy generalization. As shown in Figure~\ref{fig:jvp_orthogonality}, although all methods converge to near-expert performance at the original control frequency, only BCS continues to improve performance at higher frequencies after performance at the original frequency has saturated, indicating that gradient near-orthogonality could enable generalization beyond the data support.

%% file: 5-relatedwork.tex
\section{Related Works}
\textbf{Without explicit learning from behavioral change.} Classic sequential decision-making algorithms, such as PPO~\citep{schulman2017proximal}, AWAC~\citep{nair2020awac}, and BC~\citep{pomerleau1988alvinn}, directly supervise policy behavior at individual states without drawing supervision from behavioral changes~\citep{sutton1999policy,ross2010efficient}. A line of model-based methods, including SVG~\citep{heess2015learning}, Dreamer~\citep{hafner2019dream}, and more recently SuperMimic~\citep{liao2026supermimic}, implicitly leverage behavioral change by considering how the current action affects the next state and thereby the next action. During policy updates, these methods propagate this information through derivatives of the transition dynamics and of actions with respect to the state. Unlike our behavioral change supervision, these methods treat action derivatives as one link in a complex gradient chain and require differentiable dynamics. Theoretical analyses, such as Gradients are Not All You Need~\citep{metz2021gradients}, highlight potential instability in gradient propagation through dynamics~\citep{parmas2018pipps,parmas2023model}. Another line of work simply leverages behavioral change to impose policy smoothness~\citep{lee2024gradient}, which takes a narrow view of the supervisory signal that behavioral change can provide \citep{mysore2021regularizing, shen2020deep}. In contrast, BCS clearly defines what provides the supervisory signal and which learner quantities are supervised, yielding supervision tailored to behavioral change.

\textbf{With explicit learning from behavioral change.} A few works explicitly design supervision for behavioral change, but their limited scope or strong assumptions restrict their applicability across common problem settings and policy types. Sobolev Training~\citep{czarnecki2017sobolev} and TaSIL~\citep{pfrommer2022tasil} require access to the target policy’s derivatives with respect to the state, which are generally unavailable in standard sequential decision-making settings~\citep{fu2020d4rl,mandlekar2022what}. Higher-Order Action Supervision (HOAS)~\citep{cheng2026higherorder} instead relies on specific temporal dependencies in action sequences~\citep{korenkevych2019autoregressive} (e.g., Ornstein–Uhlenbeck (OU) action noise~\citep{uhlenbeck1930theory} for both the dataset and the learner under Gaussian policies). Consequently, when either the dataset or the learner violates these assumptions, the validity of its supervision is no longer guaranteed, and it may even misguide policy learning. In contrast, our behavioral change supervision applies broadly across sequential decision-making settings and policy types, without assumptions on the temporal dependence of actions.

%% file: 6-conclusions.tex
\section{Conclusion \& Discussion}
\label{sec: conclusion and discussion}
In this work, we establish a rigorous foundation for behavioral change supervision, a paradigm tailored to leveraging behavioral changes in sequential decision making. Using signed measure, it captures how behavior changes with the state and maps these changes to the learner’s corresponding first-order variation expressed through JVP. This specifies the supervisory target, the learner quantity being supervised, and a tractable optimization objective. Behavioral change supervision applies broadly across sequential decision making settings and policy types, achieves strong and robust performance, and provides effective gradient signals unavailable from learning individual-state behavior alone.

Looking more closely, standard training of flow policies turns action-distribution learning into velocity-field learning, avoiding optimization through the full generative process. In this paper, we directly apply behavioral change supervision to flow policies using adjoint methods to differentiate through the generative process, thereby bringing optimization through the full process back into training. Yet, since standard flow policy learning operates on the velocity field, behavioral change supervision need not return to action distribution. We have already developed a behavioral change target and a corresponding supervision algorithm tailored to the velocity field, which will be released soon in an updated version of this paper. Intuitively, at a fixed flow time and noisy-action location, we characterize how the conditional mean velocity changes with the state and derive an objective that directly supervises the corresponding first-order variation (JVP) of the learner-predicted velocity field.

%% file: App-proof.tex
\section{Proof Details}
\begingroup
\let\appOriginalHead\thmhead
\newcommand{\appRestateNumber}[1]{%
  \renewcommand{\thmhead}[3]{\appOriginalHead{##1}{\ref*{#1}}{##3}}%
}

\appRestateNumber{theorem:cross-state coupling}
\subsection{Proof of Theorem~\ref{theorem:cross-state coupling}}
\begin{theorem}
\label{app:theorem:cross-state-coupling}
When the cross-state coupling in the data is unknown, matching the
distribution of action differences ($a_1-a_0$) can be incompatible
with matching the action distributions at the two states ($a_0$ and
$a_1$), even when each objective can be satisfied separately.
\end{theorem}

\begin{proof}
We show by contradiction that the two objectives can conflict even
when the learner follows the common practice of sampling actions
independently at the two states. Fix two states and consider scalar
actions. The data use a coupling based on \emph{shared randomness}.
We draw $Z\sim\mathcal N(0,1)$ once and set
\[
 A_0=Z,\qquad A_1=Z.
\]
Both marginals are standard Gaussian. Since the two actions always use
the same draw, they are equal and $A_1-A_0$ is always zero.

Suppose the learner could satisfy both objectives under independent sampling.
Matching the two marginals would make $a_0(\theta)$ and $a_1(\theta)$
independent standard Gaussians. Their difference would also be Gaussian,
with mean zero and variance $1+1=2$. Thus
\[
 a_1(\theta)-a_0(\theta)\sim\mathcal N(0,2).
\]
Yet matching the data's action differences would require
$a_1(\theta)-a_0(\theta)=0$ almost surely, a contradiction.

We note that each objective is attainable on its own. Independent standard Gaussian
draws match both marginals, and two constant-zero outputs match the
action differences. Moreover, through this example, it's clear that once the learner's coupling doesn't exactly match the data's coupling (e.g., other couplings that are different with shared randomness), these two objectives can
 be inconsistent.
\end{proof}

\appRestateNumber{prop:signed-change-compatibility}
\subsection{Proof of Proposition~\ref{prop:signed-change-compatibility}}
\begin{proposition}
\label{app:prop:signed-change-compatibility}
The behavioral change target $\Delta p = p_{1} - p_{0}$ is invariant to the
choice of coupling between $p_{0}$ and $p_{1}$. Moreover, any policy
$\pi_\theta$ that satisfies $\pi_\theta(\cdot \mid s_i) = p_{i}$
for $i \in \{0,1\}$ also satisfies
$
    \pi_\theta(\cdot \mid s_1) - \pi_\theta(\cdot \mid s_0) = \Delta p.
$
Thus, the signed-measure target is always compatible with
zeroth-order supervision.
\end{proposition}

\begin{proof}
For $i\in\{0,1\}$, let $p_i=p(\cdot\mid s_i)$ and
$p_i(\theta)=\pi_\theta(\cdot\mid s_i)$ denote the data and learner
action distributions at $s_i$. Their changes are the signed measures
\[
 \Delta p=p_1-p_0,\qquad \Delta p_\theta=p_1(\theta)-p_0(\theta).
\]
Both have total mass zero.

We first show why changing the dependence between the actions leaves
$\Delta p$ unchanged. A \emph{coupling} of $p_0$ and $p_1$ is a joint
distribution $\gamma$ of $(a_0,a_1)$ under which $a_0$ has marginal distribution
$p_0$ and $a_1$ has marginal distribution $p_1$. We write $\Pi(p_0,p_1)$ for
the set of all such couplings. In integral form, the marginal conditions
mean that for any integrable function $g$ of a single action,
\begin{equation}
 \int_{\mathcal{A}\times\mathcal{A}} g(a_i)\,\gamma(\mathrm da_0,\mathrm da_1)
 =\int_{\mathcal{A}} g(a_i)\,p_i(\mathrm da_i),\qquad i\in\{0,1\}.
 \label{app:eq:coupling-marginalization}
\end{equation}

Fix a measurable set $B\subseteq\mathcal{A}$ and take $g(a)=\mathbf{1}\!\left[a\in B\right]$.
The event $(a_0,a_1)\in B\times\mathcal{A}$ restricts only $a_0$, so its
indicator is $\mathbf{1}\!\left[a_0\in B\right]$ and the integral ranges over all $a_1\in\mathcal{A}$.
Likewise, $\mathcal{A}\times B$ restricts only $a_1$. Writing each probability
as the integral of its indicator and applying
\eqref{app:eq:coupling-marginalization} gives
\begin{equation}
\begin{aligned}
 \gamma(B\times\mathcal{A})
 &=\int_{\mathcal{A}\times\mathcal{A}}\mathbf{1}\!\left[a_0\in B\right]\,\gamma(\mathrm da_0,\mathrm da_1)
   =\int_{\mathcal{A}}\mathbf{1}\!\left[a_0\in B\right]\,p_0(\mathrm da_0)=p_0(B),\\
 \gamma(\mathcal{A}\times B)
 &=\int_{\mathcal{A}\times\mathcal{A}}\mathbf{1}\!\left[a_1\in B\right]\,\gamma(\mathrm da_0,\mathrm da_1)
   =\int_{\mathcal{A}}\mathbf{1}\!\left[a_1\in B\right]\,p_1(\mathrm da_1)=p_1(B).
\end{aligned}
\label{app:eq:coupling-marginals}
\end{equation}

For any $\gamma\in\Pi(p_0,p_1)$, linearity of the integral and
\eqref{app:eq:coupling-marginals} give
\begin{align*}
 &\int_{\mathcal{A}\times\mathcal{A}}
    \bigl(\mathbf{1}\!\left[a_1\in B\right]-\mathbf{1}\!\left[a_0\in B\right]\bigr)
    \,\gamma(\mathrm da_0,\mathrm da_1)\\
 &\quad=\int_{\mathcal{A}\times\mathcal{A}}\mathbf{1}\!\left[a_1\in B\right]\,\gamma(\mathrm da_0,\mathrm da_1)
       -\int_{\mathcal{A}\times\mathcal{A}}\mathbf{1}\!\left[a_0\in B\right]\,\gamma(\mathrm da_0,\mathrm da_1)\\
 &\quad=p_1(B)-p_0(B)=\Delta p(B).
\end{align*}
Changing $\gamma$ while keeping its marginals fixed leaves both terms
unchanged. Since this holds for every measurable $B$, all such couplings
give the same signed measure.

For compatibility with zeroth-order supervision, we simply substitute
the two marginal equalities $\pi_\theta(\cdot\mid s_i)=p_i$ into the
definition of the learner's change. For every measurable $B$,
\[
 \Delta p_\theta(B)
 =\pi_\theta(B\mid s_1)-\pi_\theta(B\mid s_0)
 =p_1(B)-p_0(B)=\Delta p(B).
\]
Hence matching both marginals also matches the signed change.
\end{proof}

\appRestateNumber{theorem:one-data-pair-estimator}
\subsection{Proof of Theorem~\ref{theorem:one-data-pair-estimator}}
\begin{theorem}
\label{app:theorem:one-data-pair-estimator}
Let $\{(s_0,a_0),(s_1,a_1)\}\sim \mathcal{D}$ be a single data sample consisting of two
consecutive state-action pairs. At these same states, draw two independent
learner action pairs $(a_0(\theta),a_1(\theta))$ and
$(a'_0(\theta),a'_1(\theta))$.
Then $\widehat{\mathcal{L}}_k$ gives a one-sample estimator
for $\mathcal{L}_k$ that can be evaluated using only
this single data sample. For a characteristic kernel, minimizing
$\mathcal{L}_k$ is an exact optimization criterion for signed-measure matching.
The objective and its estimator are given by
\begin{align}
\mathcal L_{k}
&=\mathbb E_{(s_0,s_1)\sim\rho}
\!\left[d_k^2\!\left(\Delta p_\theta,\Delta p\right)\right],
\label{app:eq:L}\\[2pt]
\widehat{\mathcal L}_{k}
&=
     k\bigl(a_1(\theta),a'_1(\theta)\bigr)
    +k\bigl(a_0(\theta),a'_0(\theta)\bigr)
    \notag\\[2pt]
&
    -2k\bigl(a_1(\theta),a'_0(\theta)\bigr)
    -2k\bigl(a_1(\theta),a_1\bigr)
    +2k\bigl(a_1(\theta),a_0\bigr)
    \notag\\[2pt]
&
    +2k\bigl(a_0(\theta),a_1\bigr)
    -2k\bigl(a_0(\theta),a_0\bigr).
\label{app:eq:Lhat}
\end{align}
\end{theorem}

\begin{proof}
Let $(S_0,A_0,S_1,A_1)\sim\mathcal D$ denote two consecutive
state--action observations on standard Borel spaces
$\mathcal{S}\subseteq\mathbb{R}^{d_s}$ and $\mathcal{A}\subseteq\mathbb{R}^{d_a}$.
Let $\rho$ denote the state-pair marginal of $\mathcal D$ and write
$\delta s=s_1-s_0$. Sampling $(s_0,s_1)\sim\mathcal D$ refers to
drawing the state pair from this marginal. We use $\mathbb{E}[\,\cdot\mid s_0,s_1]$ for the
expectation conditional on $S_0=s_0$ and $S_1=s_1$.
We hold $p$ and $\rho$ fixed when optimizing $\theta$.

Let $k:\mathcal{A}\times\mathcal{A}\to\mathbb{R}$ be a measurable, symmetric, positive-definite
kernel with separable reproducing kernel Hilbert space (RKHS) $\mathcal{H}_k$.
For fixed $a\in\mathcal{A}$, $k(a,\cdot)$ denotes the function
$a'\mapsto k(a,a')$ in $\mathcal{H}_k$ \cite{gretton2012kernel}.
The kernel embedding of a finite signed measure $\nu$ is the
RKHS-valued Bochner integral
\[
 \mu_k(\nu)=\int_{\mathcal{A}} k(a,\cdot)\,\nu(\mathrm da).
\]
Write $m(s)=\mu_k(p(\cdot\mid s))$ and
$m_\theta(s)=\mu_k(\pi_\theta(\cdot\mid s))$. By linearity,
\[
 \mu_k(\Delta p)=m(s_1)-m(s_0),\qquad
 \mu_k(\Delta p_\theta)=m_\theta(s_1)-m_\theta(s_0).
\]

Fix $s_0,s_1$ and let $\mathbb B_k=\{f\in\mathcal{H}_k:\left\|f\right\|_{\mathcal{H}_k}\leq1\}$.
We apply the RKHS unit-ball definition of maximum mean discrepancy
\cite{gretton2012kernel} to two signed measures $\nu_1,\nu_2$, and the resulting kernel distance is
\begin{equation}
 d_k(\nu_1,\nu_2)
 :=\sup_{f\in\mathbb B_k}
 \left|\int_{\mathcal{A}} f\,\mathrm d\nu_1-\int_{\mathcal{A}} f\,\mathrm d\nu_2\right|.
 \label{app:eq:kernel-ipm}
\end{equation}
We first express this distance as an RKHS norm and then show
why zero distance identifies the signed change.

The reproducing property \cite{gretton2012kernel} gives
$f(a)=\left\langle f, k(a,\cdot)\right\rangle_{\mathcal{H}_k}$ for every $f\in\mathcal{H}_k$. Taking $f=k(a,\cdot)$
gives $\left\|k(a,\cdot)\right\|_{\mathcal{H}_k}^2=k(a,a)$. As a result, the bounded kernel value
ensures Bochner integrability for every finite signed measure $\nu$
considered here, since
\[
 \int_{\mathcal{A}}\left\|k(a,\cdot)\right\|_{\mathcal{H}_k}\,|\nu|(\mathrm da)
 =\int_{\mathcal{A}}\sqrt{k(a,a)}\,|\nu|(\mathrm da)
 \leq|\nu|(\mathcal{A})\sup_{a\in\mathcal{A}}\sqrt{k(a,a)}<\infty.
\]
For fixed $f\in\mathcal{H}_k$, Cauchy--Schwarz shows that $g\mapsto\left\langle f, g\right\rangle_{\mathcal{H}_k}$
is a bounded linear functional. Such functionals commute with Bochner
integration \cite{aydin2021probability}, which means we can extract the Bochner integration out of the inner product, as shown below. Applying this result
to the positive and negative parts of $\nu$ and subtracting gives
\begin{align}
 \left\langle f, \mu_k(\nu)\right\rangle_{\mathcal{H}_k}
 &=\left\langle f, \int_{\mathcal{A}} k(a,\cdot)\,\nu(\mathrm da)\right\rangle_{\mathcal{H}_k}\notag\\
 &=\int_{\mathcal{A}}\left\langle f, k(a,\cdot)\right\rangle_{\mathcal{H}_k}\,\nu(\mathrm da)
 =\int_{\mathcal{A}} f(a)\,\nu(\mathrm da),
 \label{app:eq:embedding-test-function}
\end{align}
where the last equality uses the reproducing property.

We claim that
\begin{equation}
 \sup_{f\in\mathbb B_k}\left|\int_{\mathcal{A}} f\,\mathrm d\nu\right|
 =\left\|\mu_k(\nu)\right\|_{\mathcal{H}_k}.
 \label{app:eq:rkhs-duality}
\end{equation}
When $\mu_k(\nu)\ne0$, choose
\[
 f^\star=\frac{\mu_k(\nu)}{\left\|\mu_k(\nu)\right\|_{\mathcal{H}_k}}.
\]
This function has unit norm and attains the right-hand side, since
\eqref{app:eq:embedding-test-function} gives
\[
 \int_{\mathcal{A}} f^\star\,\mathrm d\nu
 =\frac{\left\langle \mu_k(\nu), \mu_k(\nu)\right\rangle_{\mathcal{H}_k}}{\left\|\mu_k(\nu)\right\|_{\mathcal{H}_k}}
 =\left\|\mu_k(\nu)\right\|_{\mathcal{H}_k}.
\]
No other function in the unit ball can give a larger absolute value,
since for every $f\in\mathbb B_k$,
\[
 \left|\int_{\mathcal{A}} f\,\mathrm d\nu\right|
 =\left|\left\langle f, \mu_k(\nu)\right\rangle_{\mathcal{H}_k}\right|
 \leq\left\|f\right\|_{\mathcal{H}_k}\,\left\|\mu_k(\nu)\right\|_{\mathcal{H}_k}
 \leq\left\|\mu_k(\nu)\right\|_{\mathcal{H}_k}.
\]
This bound also proves \eqref{app:eq:rkhs-duality} when $\mu_k(\nu)=0$.

We now apply the definition \eqref{app:eq:kernel-ipm} to the two signed
changes. Combining their integrals, using \eqref{app:eq:rkhs-duality} with
$\nu=\Delta p_\theta-\Delta p$, and applying linearity of $\mu_k$ gives
\begin{align}
 d_k(\Delta p_\theta,\Delta p)
 &=\sup_{f\in\mathbb B_k}
   \left|\int_{\mathcal{A}} f\,\mathrm d\Delta p_\theta
              -\int_{\mathcal{A}} f\,\mathrm d\Delta p\right|\notag\\
 &=\sup_{f\in\mathbb B_k}
   \left|\int_{\mathcal{A}} f\,\mathrm d(\Delta p_\theta-\Delta p)\right|\notag\\
 &=\left\|\mu_k(\Delta p_\theta-\Delta p)\right\|_{\mathcal{H}_k}\notag\\
 &=\left\|\mu_k(\Delta p_\theta)-\mu_k(\Delta p)\right\|_{\mathcal{H}_k}.
 \label{app:eq:dk-def}
\end{align}

We next prove that \emph{every coupling with the prescribed marginals
gives the same embedded signed change}. We can therefore use any learner coupling (including shared
randomness) within each learner pair without changing the objective.
This choice lets us take the state derivative of a single sample
function when constructing the JVP in Theorem~\hyperref[app:theorem:jvp-objective-exists-one-sample-estimator]{\ref*{theorem: jvp objective exists one sample estimator}}.

Consider any $\gamma\in\Pi(p_0,p_1)$. Splitting the difference and applying
\eqref{app:eq:coupling-marginalization} to $a\mapsto k(a,a')$ gives
\begin{align}
 &\left[\int_{\mathcal{A}\times\mathcal{A}}
   \bigl(k(a_1,\cdot)-k(a_0,\cdot)\bigr)
   \,\gamma(\mathrm da_0,\mathrm da_1)\right](a')\notag\\
 &\quad=\int_{\mathcal{A}\times\mathcal{A}}\bigl(k(a_1,a')-k(a_0,a')\bigr)
                  \,\gamma(\mathrm da_0,\mathrm da_1)\notag\\
 &\quad=\int_{\mathcal{A}} k(a_1,a')\,p_1(\mathrm da_1)
       -\int_{\mathcal{A}} k(a_0,a')\,p_0(\mathrm da_0)\notag\\
 &\quad=\bigl[\mu_k(\Delta p)\bigr](a').
 \label{app:eq:embedding-as-pair-expectation}
\end{align}
Equality at every $a'$ implies equality in $\mathcal{H}_k$. Repeating the argument
for the learner marginals gives, for any $\gamma\in\Pi(p_0,p_1)$ and
$\gamma_\theta\in\Pi(p_0(\theta),p_1(\theta))$,
\begin{subequations}\label{app:eq:delta-embedding}
\begin{align}
 \mu_k(\Delta p)
 &=\mathbb{E}_{(a_0,a_1)\sim\gamma}
      \bigl[k(a_1,\cdot)-k(a_0,\cdot)\bigr],\label{app:eq:mu-data}\\
 \mu_k(\Delta p_\theta)
 &=\mathbb{E}_{(a_0(\theta),a_1(\theta))\sim\gamma_\theta}
      \bigl[k(a_1(\theta),\cdot)-k(a_0(\theta),\cdot)\bigr].
 \label{app:eq:mu-def}
\end{align}
\end{subequations}

Finally, suppose $k$ is characteristic. By definition, the embedding is
injective on probability measures \cite{simon2018kernel}. That is,
\[
 \forall P,Q\in\mathcal P(\mathcal{A}),\qquad
 \mu_k(P)=\mu_k(Q)\ \Longrightarrow\ P=Q.
\]
Here $\mathcal P(\mathcal{A})$ denotes the set of probability measures on $\mathcal{A}$.
To use this implication, we rewrite equality of the signed embeddings
as equality of the embeddings of two probability mixtures.
By \eqref{app:eq:dk-def} and linearity,
\begin{align*}
 d_k(\Delta p_\theta,\Delta p)=0
 &\;\Longleftrightarrow\;
 \mu_k(p_1(\theta))-\mu_k(p_0(\theta))=\mu_k(p_1)-\mu_k(p_0)\\
 &\;\Longleftrightarrow\;
 \mu_k\!\left(\frac{p_1(\theta)+p_0}{2}\right)
 =\mu_k\!\left(\frac{p_0(\theta)+p_1}{2}\right).
\end{align*}
Note that we divide by 2 in the last equation to construct a standard probability measure whose total mass is 1. Both mixtures belong to $\mathcal P(\mathcal{A})$, so injectivity gives
\[
 \frac{p_1(\theta)+p_0}{2}=\frac{p_0(\theta)+p_1}{2}
 \quad\Longrightarrow\quad
 p_1(\theta)-p_0(\theta)=p_1-p_0.
\]
Conversely, equality of the signed changes gives zero distance directly
by \eqref{app:eq:dk-def}. Thus
\begin{equation}
 d_k(\Delta p_\theta,\Delta p)=0
 \quad\Longleftrightarrow\quad \Delta p_\theta=\Delta p.
 \label{app:eq:delta-equiv}
\end{equation}
Since \eqref{app:eq:L} averages nonnegative squared distances, it vanishes
exactly when the signed changes match on state pairs drawn from $\rho$.

We now derive the one-sample estimator.
Set $\nu=\Delta p_\theta-\Delta p$. Applying the Bochner integral
identity in \eqref{app:eq:embedding-test-function} to each argument of the
inner product and then using the reproducing property gives
\begin{align}
 d_k^2(\Delta p_\theta,\Delta p)
 &=\left\langle \int_{\mathcal{A}} k(a,\cdot)\,\nu(\mathrm da),
        \int_{\mathcal{A}} k(a',\cdot)\,\nu(\mathrm da')\right\rangle_{\mathcal{H}_k}\notag\\
 &=\iint_{\mathcal{A}\times\mathcal{A}}\left\langle k(a,\cdot), k(a',\cdot)\right\rangle_{\mathcal{H}_k}\,
       \nu(\mathrm da)\nu(\mathrm da')\notag\\
 &=\iint_{\mathcal{A}\times\mathcal{A}} k(a,a')\,\nu(\mathrm da)\nu(\mathrm da').
 \label{app:eq:kernel-double-integral}
\end{align}
Expanding the squared norm in \eqref{app:eq:dk-def} separates the
learner and data contributions, giving
\begin{equation}
 d_k^2(\Delta p_\theta,\Delta p)
 =\left\|\mu_k(\Delta p_\theta)\right\|_{\mathcal{H}_k}^2
   -2\left\langle \mu_k(\Delta p_\theta), \mu_k(\Delta p)\right\rangle_{\mathcal{H}_k}
   +\left\|\mu_k(\Delta p)\right\|_{\mathcal{H}_k}^2.
 \label{app:eq:squared-distance-expansion}
\end{equation}
The last term depends only on the data policy and the two states.
Dropping it from \eqref{app:eq:L} leaves the minimizers unchanged.
From here on, we use $\mathcal L_k$ for the equivalent training objective
\begin{equation}
 \mathcal L_k
 =\mathbb{E}_{(s_0,s_1)\sim\mathcal{D}}\!\left[
   \left\|\mu_k(\Delta p_\theta)\right\|_{\mathcal{H}_k}^2
   -2\left\langle \mu_k(\Delta p_\theta), \mu_k(\Delta p)\right\rangle_{\mathcal{H}_k}\right].
 \label{app:eq:data-constant}
\end{equation}

Given $s_0,s_1$, a learner pair $(a_0(\theta),a_1(\theta))$ has marginals
$p_0(\theta),p_1(\theta)$. The two actions within a pair may share
randomness or be drawn independently. Distinct learner pairs are
conditionally independent of one another and of the observed data pair.
The two data actions may be dependent except where explicitly stated in
the RL result.

At fixed $s_0,s_1$, draw two independent learner pairs. For convenience,
use the same coupling $\gamma_\theta$ for both and write
\begin{align*}
 X  &=k(a_1(\theta),\cdot)-k(a_0(\theta),\cdot),\\
 X' &=k(a'_1(\theta),\cdot)-k(a'_0(\theta),\cdot).
\end{align*}
Starting from the integral defining the learner embedding and using
\eqref{app:eq:mu-def} to integrate both terms against the same coupling,
we obtain
\begin{align*}
 \mu_k(\Delta p_\theta)
 &=\int_{\mathcal{A}} k(a,\cdot)\,\Delta p_\theta(\mathrm da)\\
 &=\int_{\mathcal{A}\times\mathcal{A}}
   \bigl(k(a_1,\cdot)-k(a_0,\cdot)\bigr)
      \,\gamma_\theta(\mathrm da_0,\mathrm da_1)\\
 &=\mathbb{E}[X\mid s_0,s_1]=\mathbb{E}[X'\mid s_0,s_1].
\end{align*}
These expectations depend only on the marginals, so the two pairs could also
use different couplings. Given $s_0,s_1$, the learner draws $X$ and $X'$ are
independent and $\mu_k(\Delta p)$ is fixed. Hence
\begin{align*}
 \mathbb{E}[\left\langle X, X'\right\rangle_{\mathcal{H}_k}\mid s_0,s_1]
 &=\left\langle \mathbb{E}[X\mid s_0,s_1], \mathbb{E}[X'\mid s_0,s_1]\right\rangle_{\mathcal{H}_k}
 =\left\|\mu_k(\Delta p_\theta)\right\|_{\mathcal{H}_k}^2,\\
 \mathbb{E}[\left\langle X, \mu_k(\Delta p)\right\rangle_{\mathcal{H}_k}\mid s_0,s_1]
 &=\left\langle \mathbb{E}[X\mid s_0,s_1], \mu_k(\Delta p)\right\rangle_{\mathcal{H}_k}
 =\left\langle \mu_k(\Delta p_\theta), \mu_k(\Delta p)\right\rangle_{\mathcal{H}_k}.
\end{align*}
Only the second term requires the unknown data embedding. Replacing it
by the observed difference $z=k(A_1,\cdot)-k(A_0,\cdot)$ gives the
sample expression $\left\langle X, X'\right\rangle_{\mathcal{H}_k}-2\left\langle X, z\right\rangle_{\mathcal{H}_k}$.

Using $\left\langle k(a,\cdot), k(a',\cdot)\right\rangle_{\mathcal{H}_k}=k(a,a')$, we first expand
\begin{align}
 \left\langle X, X'\right\rangle_{\mathcal{H}_k}
 &=k(a_1(\theta),a'_1(\theta))
   +k(a_0(\theta),a'_0(\theta))\notag\\
 &\quad-k(a_1(\theta),a'_0(\theta))
       -k(a_0(\theta),a'_1(\theta)).
 \label{app:eq:four-learner-terms}
\end{align}
The last two kernels each use one action from each independent learner
pair. After swapping the arguments of the second kernel by symmetry,
both are evaluated under the same product distribution. Thus
\begin{align}
 \mathbb{E}[k(a_1(\theta),a'_0(\theta))\mid s_0,s_1]
 &=\iint k(a_1,a_0)\,\pi_\theta(\mathrm da_1\mid s_1)
                \pi_\theta(\mathrm da_0\mid s_0)\notag\\
 &=\mathbb{E}[k(a_0(\theta),a'_1(\theta))\mid s_0,s_1].
 \label{app:eq:cross-term-expectation-symmetry}
\end{align}
We may therefore replace the last two terms of
\eqref{app:eq:four-learner-terms} by $-2k(a_1(\theta),a'_0(\theta))$
in expectation. Their sum can differ from this value on a particular
draw. The cross term expands directly as
\begin{align}
 -2\left\langle X, z\right\rangle_{\mathcal{H}_k}
 &=-2k(a_1(\theta),A_1)+2k(a_1(\theta),A_0)\notag\\
 &\quad+2k(a_0(\theta),A_1)-2k(a_0(\theta),A_0).
 \label{app:eq:four-data-cross-terms}
\end{align}
Putting the seven terms of \eqref{app:eq:Lhat} together and using conditional
independence of the learner draws and the data yields
\begin{align}
 &\mathbb{E}[\widehat{\mathcal L}_k\mid s_0,s_1]\notag\\
 &\quad=\mathbb{E}\!\left[
 \begin{aligned}
    &k(a_1(\theta),a'_1(\theta))+k(a_0(\theta),a'_0(\theta))
        -2k(a_1(\theta),a'_0(\theta))\\
    &{}-2k(a_1(\theta),A_1)+2k(a_1(\theta),A_0)\\
    &{}+2k(a_0(\theta),A_1)-2k(a_0(\theta),A_0)
 \end{aligned}
 \,\middle|\,s_0,s_1\right]\notag\\
 &\quad=\mathbb{E}[\left\langle X, X'\right\rangle_{\mathcal{H}_k}-2\left\langle X, z\right\rangle_{\mathcal{H}_k}\mid s_0,s_1]\notag\\
 &\quad=\left\|\mu_k(\Delta p_\theta)\right\|_{\mathcal{H}_k}^2
   -2\left\langle \mu_k(\Delta p_\theta), \mathbb{E}[z\mid s_0,s_1]\right\rangle_{\mathcal{H}_k}.
 \label{app:eq:bilinear-expectation}
\end{align}

Let $\tilde p_0=\mathcal{L}(A_0\mid S_0=s_0,S_1=s_1)$ denote the posterior
distribution of the current action after observing the next state.
With $A_1$ still drawn from $p_1$ given $s_0,s_1$, adding and subtracting
$\mu_k(p_0)$ gives
\begin{align}
 \mathbb{E}[z\mid s_0,s_1]
 &=\mu_k(p_1)-\mu_k(\tilde p_0)\notag\\
 &=\mu_k(p_1)-\mu_k(p_0)+\mu_k(p_0)-\mu_k(\tilde p_0)\notag\\
 &=\mu_k(\Delta p)-\bigl(\mu_k(\tilde p_0)-\mu_k(p_0)\bigr).
 \label{app:eq:conditioning-embedding-bias}
\end{align}
Substituting into \eqref{app:eq:bilinear-expectation} yields
\begin{align}
 \mathbb{E}[\widehat{\mathcal L}_k\mid s_0,s_1]
 &=\left\|\mu_k(\Delta p_\theta)\right\|_{\mathcal{H}_k}^2
   -2\left\langle \mu_k(\Delta p_\theta), \mu_k(\Delta p)\right\rangle_{\mathcal{H}_k}\notag\\
 &\quad+2\left\langle \mu_k(\Delta p_\theta), \mu_k(\tilde p_0)-\mu_k(p_0)\right\rangle_{\mathcal{H}_k}.
 \label{app:eq:conditional-seven-term-bias}
\end{align}
Averaging the first line gives \eqref{app:eq:data-constant}, so the gap is
\begin{equation}
 \mathbb{E}\widehat{\mathcal L}_k-\mathcal L_k
 =2\mathbb{E}_{(s_0,s_1)\sim\rho}
   \left\langle \mu_k(\Delta p_\theta), \mu_k(\tilde p_0)-\mu_k(p_0)\right\rangle_{\mathcal{H}_k}.
 \label{app:eq:population-estimator-gap}
\end{equation}

For the error bound, we note that in practice, the action space $\mathcal{A}$ is bounded, so $k$ is also
bounded. Write
\begin{equation}
 K=\sup_{a,a'\in\mathcal{A}}|k(a,a')|.
 \label{app:eq:action-domain-bound}
\end{equation}
We measure the change from $p_0$ to $\tilde p_0$ using total variation,
\begin{equation}
 \operatorname{TV}(P,Q)=\sup_{B\text{ measurable}}|P(B)-Q(B)|,
 \qquad |P-Q|(\mathcal{A})=2\operatorname{TV}(P,Q).
 \label{app:eq:tv-convention}
\end{equation}
In practice, the next state may reveal little additional information
about the current action, making $\tilde p_0$ close to $p_0$. Denote
an upper bound on their average discrepancy by $\varepsilon$, so that
\begin{equation}
 \mathbb{E}_{(s_0,s_1)\sim\mathcal{D}}\operatorname{TV}(\tilde p_0,p_0)\leq\varepsilon.
 \label{app:eq:mean-tv-assumption}
\end{equation}
By the reproducing property, $\left\|k(a,\cdot)\right\|_{\mathcal{H}_k}=\sqrt{k(a,a)}\leq\sqrt K$.
Integrating against the total variation measure and using
\eqref{app:eq:tv-convention} gives
\begin{align}
 \left\|\mu_k(\tilde p_0)-\mu_k(p_0)\right\|_{\mathcal{H}_k}
 &=\left\|\int_{\mathcal{A}} k(a,\cdot)\,(\tilde p_0-p_0)(\mathrm da)\right\|_{\mathcal{H}_k}
   \notag\\
 &\leq\int_{\mathcal{A}}\left\|k(a,\cdot)\right\|_{\mathcal{H}_k}\,|\tilde p_0-p_0|(\mathrm da)\notag\\
 &\leq 2\sqrt K\,\operatorname{TV}(\tilde p_0,p_0).
 \label{app:eq:tv-embedding-bound}
\end{align}
Each learner marginal is a probability measure, so its embedding has
norm at most $\sqrt K$. The triangle inequality thus gives
\[
 \left\|\mu_k(\Delta p_\theta)\right\|_{\mathcal{H}_k}
 \leq\left\|\mu_k(p_1(\theta))\right\|_{\mathcal{H}_k}+\left\|\mu_k(p_0(\theta))\right\|_{\mathcal{H}_k}
 \leq 2\sqrt K.
\]
By Cauchy--Schwarz,
\begin{align}
 2\left|\left\langle \mu_k(\Delta p_\theta), \mu_k(\tilde p_0)-\mu_k(p_0)\right\rangle_{\mathcal{H}_k}\right|
 &\leq 2(2\sqrt K)\bigl(2\sqrt K\,\operatorname{TV}(\tilde p_0,p_0)\bigr)\notag\\
 &=8K\,\operatorname{TV}(\tilde p_0,p_0).
 \label{app:eq:pointwise-tv-bound}
\end{align}
Taking absolute values in \eqref{app:eq:population-estimator-gap} and
averaging this bound over the state pairs yields
\begin{equation}
 \left|\mathbb{E}\widehat{\mathcal L}_k-\mathcal L_k\right|
 \leq 8K\mathbb{E}_{(s_0,s_1)\sim\rho}\operatorname{TV}(\tilde p_0,p_0)
 \leq 8K\varepsilon.
 \label{app:eq:seven-term-tv-bound}
\end{equation}
This bounds the bias of the one-sample estimator.

For simplicity, the remaining analysis treats the clean case in which
conditioning on both states preserves the two action marginals.
The case with a nonzero discrepancy can be analyzed in parallel.

At fixed $s_0,s_1$, we can reuse the observed difference
$z=k(A_1,\cdot)-k(A_0,\cdot)$ across $M\geq2$ independent learner
pairs. Write
\[
 X_j=k(a_1^{(j)}(\theta),\cdot)-k(a_0^{(j)}(\theta),\cdot),
 \qquad j=1,\ldots,M.
\]
For $j\ne\ell$, the same factorization as in the one-sample estimator
gives
\begin{align*}
 \mathbb{E}[\left\langle X_j, X_\ell\right\rangle_{\mathcal{H}_k}\mid s_0,s_1]
 &=\left\langle \mathbb{E}[X_j\mid s_0,s_1], \mathbb{E}[X_\ell\mid s_0,s_1]\right\rangle_{\mathcal{H}_k}
 =\left\|\mu_k(\Delta p_\theta)\right\|_{\mathcal{H}_k}^2,\\
 \mathbb{E}[\left\langle X_j, z\right\rangle_{\mathcal{H}_k}\mid s_0,s_1]
 &=\left\langle \mu_k(\Delta p_\theta), \mu_k(\Delta p)\right\rangle_{\mathcal{H}_k}.
\end{align*}
Since the first equality relies on independence, each of the $M$ draws
can be paired only with the other $M-1$ draws to estimate the quadratic
term. For the cross term, every draw can be paired with $z$.
Averaging the two groups separately gives
\begin{equation}
 \widehat\ell_{k,M}
 =\frac{1}{M(M-1)}\sum_{j\ne\ell}\left\langle X_j, X_\ell\right\rangle_{\mathcal{H}_k}
  -\frac{2}{M}\sum_{j=1}^{M}\left\langle X_j, z\right\rangle_{\mathcal{H}_k}.
 \label{app:eq:M-pair-estimator}
\end{equation}
Although all cross terms share $z$, linearity of expectation gives
\begin{equation}
 \mathbb{E}[\widehat\ell_{k,M}\mid s_0,s_1]
 =\left\|\mu_k(\Delta p_\theta)\right\|_{\mathcal{H}_k}^2
   -2\left\langle \mu_k(\Delta p_\theta), \mu_k(\Delta p)\right\rangle_{\mathcal{H}_k}.
 \label{app:eq:M-pair-expectation}
\end{equation}
Averaging over $(s_0,s_1)\sim\rho$ yields
$\mathbb{E}\widehat\ell_{k,M}=\mathcal L_k$.

Expanding both inner products using the reproducing property gives
\begin{align}
 \left\langle X_j, X_\ell\right\rangle_{\mathcal{H}_k}
 &=k\bigl(a_1^{(j)}(\theta),a_1^{(\ell)}(\theta)\bigr)
   +k\bigl(a_0^{(j)}(\theta),a_0^{(\ell)}(\theta)\bigr)\notag\\
 &\quad-k\bigl(a_1^{(j)}(\theta),a_0^{(\ell)}(\theta)\bigr)
       -k\bigl(a_0^{(j)}(\theta),a_1^{(\ell)}(\theta)\bigr),
 \label{app:eq:M-pair-kernel-expansion}\\
 \left\langle X_j, z\right\rangle_{\mathcal{H}_k}
 &=k\bigl(a_1^{(j)}(\theta),A_1\bigr)
   -k\bigl(a_1^{(j)}(\theta),A_0\bigr)\notag\\
 &\quad-k\bigl(a_0^{(j)}(\theta),A_1\bigr)
       +k\bigl(a_0^{(j)}(\theta),A_0\bigr).\notag
\end{align}
For $M=2$, averaging over the two orders of the learner pairs
symmetrizes \eqref{app:eq:Lhat}. The two estimators agree in expectation
but can differ on a given draw.

Equation~\eqref{app:eq:mu-def} lets us choose how to couple actions
\emph{within} each learner pair. For a reparameterized policy, draw
independent noise realizations $\xi_1,\ldots,\xi_M$ and use the same
$\xi_j$ at both states in pair $j$. This gives
\[
 X_j=k(a_\theta(s_0+\delta s,\xi_j),\cdot)-k(a_\theta(s_0,\xi_j),\cdot).
\]
Holding $\xi_j$ fixed makes $X_j$ the increment of a single function
$s\mapsto k(a_\theta(s,\xi_j),\cdot)$ along $\delta s$. Its directional
derivative at $s_0$ gives the pathwise JVP in the proof of
Theorem~\hyperref[app:theorem:jvp-objective-exists-one-sample-estimator]{\ref*{theorem: jvp objective exists one sample estimator}}.
Independence across $j$ still supplies the distinct draws needed for
the quadratic term.
\end{proof}

\appRestateNumber{theorem: jvp objective exists one sample estimator}
\subsection{Proof of Theorem~\ref{theorem: jvp objective exists one sample estimator}}
\begin{theorem}
\label{app:theorem:jvp-objective-exists-one-sample-estimator}
The objective $\mathcal L_k^{1\mathrm{st}}$ in \eqref{app:eq:jvp-loss}
compares the learner's first-order response
$\nabla_s m_\theta(s_0)^\top\delta s$ with the behavioral change target
$\mu_k(\Delta p)$. Like $\mathcal L_k$, it admits a tractable one-sample
estimator, given in \eqref{app:eq:first-order-abstract-estimator}.
Under a mild local smoothness condition, $\mu_k(\Delta p)$ approximates
the first-order target $\nabla_s m(s_0)^\top\delta s$ with an
$O(\|\delta s\|^2)$ error.
\begin{subequations}\label{app:eq:jvp}
\begin{equation}
\mathcal L_k^{1\mathrm{st}}
=
\left\|
\operatorname{JVP}(m_\theta;\,s_0,\delta s)
-
\mu_k(\Delta p)
\right\|_{\mathcal H_k}^{2}.
\label{app:eq:jvp-loss}
\end{equation}
\begin{equation}
\left\|
\mu_k(\Delta p)
-
\operatorname{JVP}(m;\,s_0,\delta s)
\right\|_{\mathcal H_k}
=
O\!\left(\|\delta s\|^2\right).
\label{app:eq:jvp-approx}
\end{equation}
\end{subequations}
\end{theorem}

\begin{proof}
Fix $s_0,s_1$ and write $\delta s=s_1-s_0$. In \eqref{app:eq:jvp-loss},
we keep the data target $\mu_k(\Delta p)$ and replace the learner's
finite change $\mu_k(\Delta p_\theta)$ by its first-order response
\[
 J_\theta=J_\theta(s_0,s_1)
 =\operatorname{JVP}(m_\theta;s_0,\delta s)
 =\nabla_s m_\theta(s_0)^\top\delta s.
\]
We use column gradients, so $\nabla_s f(s)^\top$ is the Jacobian of a
vector-valued $f$. For an RKHS-valued $f$, the same notation means
\[
 \nabla_s f(s_0)^\top\delta s
 =\sum_{j=1}^{d_s}(\delta s)_j\,\partial_{s^{(j)}}f(s_0),
\]
where $s^{(j)}$ denotes coordinate $j$ of $s$.

We first show that to obtain a one-sample estimator for
$\mathcal L_k^{1\mathrm{st}}$, it suffices to construct an estimator
$G\in\mathcal{H}_k$ of $J_\theta$ such that
\[
 \mathbb{E}[G\mid s_0,s_1]=J_\theta.
\]
To see this, we start with the expansion of \eqref{app:eq:jvp-loss},
\[
 \mathcal L_k^{1\mathrm{st}}
 =\left\|J_\theta\right\|_{\mathcal{H}_k}^2
 -2\left\langle J_\theta, \mu_k(\Delta p)\right\rangle_{\mathcal{H}_k}
 +\left\|\mu_k(\Delta p)\right\|_{\mathcal{H}_k}^2.
\]
Draw two independent copies $G,G'$ at the given states, independently
of the observed data pair. Using $z=k(A_1,\cdot)-k(A_0,\cdot)$ and
factoring the conditional expectations as in \eqref{app:eq:bilinear-expectation}
gives
\begin{align*}
 \mathbb{E}[\left\langle G, G'\right\rangle_{\mathcal{H}_k}\mid s_0,s_1]
 &=\left\langle \mathbb{E}[G\mid s_0,s_1], \mathbb{E}[G'\mid s_0,s_1]\right\rangle_{\mathcal{H}_k}
 =\left\|J_\theta\right\|_{\mathcal{H}_k}^2,\\
 \mathbb{E}[\left\langle G, z\right\rangle_{\mathcal{H}_k}\mid s_0,s_1]
 &=\left\langle \mathbb{E}[G\mid s_0,s_1], \mathbb{E}[z\mid s_0,s_1]\right\rangle_{\mathcal{H}_k}
 =\left\langle J_\theta, \mu_k(\Delta p)\right\rangle_{\mathcal{H}_k}.
\end{align*}
Thus the estimator
\begin{equation}
 \widehat\ell^{1\mathrm{st}}
 =\left\langle G, G'\right\rangle_{\mathcal{H}_k}-2\left\langle G, z\right\rangle_{\mathcal{H}_k}
 \label{app:eq:first-order-abstract-estimator}
\end{equation}
satisfies
\begin{align}
 \mathbb{E}[\widehat\ell^{1\mathrm{st}}\mid s_0,s_1]
 &=\left\|J_\theta\right\|_{\mathcal{H}_k}^2-2\left\langle J_\theta, \mu_k(\Delta p)\right\rangle_{\mathcal{H}_k}\notag\\
 &=\mathcal L_k^{1\mathrm{st}}-\left\|\mu_k(\Delta p)\right\|_{\mathcal{H}_k}^2.
 \label{app:eq:first-order-estimator-expectation}
\end{align}
The expected estimator differs from the loss only by a constant
independent of $\theta$, so minimizing it is equivalent to minimizing
$\mathcal L_k^{1\mathrm{st}}$. We now give two constructions of $G$ and
evaluate the inner products in \eqref{app:eq:first-order-abstract-estimator}
for each.

Suppose $a_\theta(s,\xi)$ has distribution $\pi_\theta(\cdot\mid s)$,
where the distribution of $\xi$ is independent of $s$.
For example, a Gaussian policy can use
$a_\theta(s,\xi)=\bar a_\theta(s)+\Sigma_\theta(s)^{1/2}\xi$
with $\xi\sim\mathcal N(0,I)$. A flow policy can use $\xi$ as the
initial condition of a state-conditioned ODE and return its endpoint,
\[
 y(0)=\xi,\qquad
 \frac{\mathrm dy(u)}{\mathrm du}=v_\theta(y(u),u,s),\qquad
 a_\theta(s,\xi)=y(1).
\]

Under this reparameterization, $m_\theta(s)=\mathbb{E}_\xi[k(a_\theta(s,\xi),\cdot)]$.
To estimate $J_\theta$, we hold $\xi$ fixed and take the JVP of the
integrand at $s_0$ along $\delta s$,
\begin{align}
 G_\xi
 &=\left.\nabla_s k(a_\theta(s,\xi),\cdot)^\top\right|_{s=s_0}\delta s
 \notag\\
 &=\lim_{\tau\to0}
 \frac{k(a_\theta(s_0+\tau\delta s,\xi),\cdot)
             -k(a_\theta(s_0,\xi),\cdot)}{\tau}.
 \label{app:eq:shared-noise-jvp}
\end{align}
When differentiation and expectation commute, we obtain
\begin{align*}
 J_\theta
 &=\nabla_s m_\theta(s_0)^\top\delta s\\
 &=\lim_{\tau\to0}
   \frac{m_\theta(s_0+\tau\delta s)-m_\theta(s_0)}{\tau}\\
 &=\lim_{\tau\to0}\mathbb{E}_\xi\!\left[
 \frac{k(a_\theta(s_0+\tau\delta s,\xi),\cdot)
             -k(a_\theta(s_0,\xi),\cdot)}{\tau}\right]\\
 &=\mathbb{E}_\xi[G_\xi].
\end{align*}
The same $\xi$ appears twice inside the difference quotient.
An independent noise realization $\xi'$ supplies the second copy $G_{\xi'}$.

To calculate the one-sample estimator in \eqref{app:eq:first-order-abstract-estimator}
with these two draws, we need only two types of inner products,
\[
 \left\langle G_\xi, k(b,\cdot)\right\rangle_{\mathcal{H}_k}\quad (b\in\mathcal{A})
 \qquad\text{and}\qquad
 \left\langle G_\xi, G_{\xi'}\right\rangle_{\mathcal{H}_k}.
\]
This is because $z=k(A_1,\cdot)-k(A_0,\cdot)$, the difference between the first
inner product at $b=A_1$ and at $b=A_0$ gives the cross term
$\left\langle G_\xi, z\right\rangle_{\mathcal{H}_k}$. The second inner product is the quadratic term.

By \eqref{app:eq:shared-noise-jvp}, each $G$ is a directional derivative
of a kernel function. We can therefore compute the first inner product
by differentiating $\left\langle k(x,\cdot), k(y,\cdot)\right\rangle_{\mathcal{H}_k}=k(x,y)$ with respect
to the first action, and the second by differentiating once with respect
to each action. Write $a=a_\theta(s_0,\xi)$ and $a'=a_\theta(s_0,\xi')$.
For $x,y\in\mathbb{R}^{d_a}$, let $\nabla_1$ and $\nabla_2$ denote gradients
with respect to $x$ and $y$, respectively. The gradient we need for
the cross term is the column vector
\[
 \nabla_1 k(a,b)=
 \left.
 \begin{bmatrix}
  \dfrac{\partial k(x,y)}{\partial x_1}\\[3pt]
  \vdots\\[2pt]
  \dfrac{\partial k(x,y)}{\partial x_{d_a}}
 \end{bmatrix}
 \right|_{(x,y)=(a,b)}.
\]
For the quadratic term, differentiating each entry with respect to $y$
gives the $d_a\times d_a$ mixed derivative matrix
\[
 \nabla_1\nabla_2 k(a,a')=
 \left.
 \begin{bmatrix}
  \dfrac{\partial^2 k(x,y)}{\partial x_1\partial y_1}
   &\cdots&\dfrac{\partial^2 k(x,y)}{\partial x_1\partial y_{d_a}}\\[5pt]
  \vdots&\ddots&\vdots\\[3pt]
  \dfrac{\partial^2 k(x,y)}{\partial x_{d_a}\partial y_1}
   &\cdots&\dfrac{\partial^2 k(x,y)}{\partial x_{d_a}\partial y_{d_a}}
 \end{bmatrix}
 \right|_{(x,y)=(a,a')}.
\]

To determine the directions along which to differentiate the kernel,
consider how the two actions change as the state moves along $\delta s$,
\[
 \alpha(\tau)=a_\theta(s_0+\tau\delta s,\xi),\qquad
 \beta(\sigma)=a_\theta(s_0+\sigma\delta s,\xi').
\]
These paths start at $\alpha(0)=a$ and $\beta(0)=a'$. By the chain rule,
their directions in $\mathbb{R}^{d_a}$ are
\[
 \begin{aligned}
 t  &=\alpha'(0)=\nabla_s a_\theta(s_0,\xi)^\top\delta s,\\
 t' &=\beta'(0)=\nabla_s a_\theta(s_0,\xi')^\top\delta s.
 \end{aligned}
\]
In particular, the $d_a\times d_s$ action Jacobian acts on $\delta s$
componentwise as
\[
 \bigl[\nabla_s a_\theta(s_0,\xi)^\top\bigr]_{ij}
 =\left.\frac{\partial a_{\theta,i}(s,\xi)}{\partial s^{(j)}}\right|_{s=s_0},
 \qquad
 t_i=\sum_{j=1}^{d_s}
 \bigl[\nabla_s a_\theta(s_0,\xi)^\top\bigr]_{ij}(\delta s)_j.
\]

We now derive the two inner products for a differentiable action map
and a kernel for which $x\mapsto k(x,\cdot)$ is differentiable in $\mathcal{H}_k$
and the indicated mixed derivatives exist.
First hold $b$ fixed. The inner product with $k(b,\cdot)$ is continuous
and linear, so we can move the limit in \eqref{app:eq:shared-noise-jvp}
outside the inner product. The reproducing property then reduces the
RKHS difference quotient to a scalar one,
\begin{align}
 \left\langle G_\xi, k(b,\cdot)\right\rangle_{\mathcal{H}_k}
 &=\lim_{\tau\to0}
   \left\langle \frac{k(\alpha(\tau),\cdot)-k(a,\cdot)}{\tau}, k(b,\cdot)\right\rangle_{\mathcal{H}_k}
   \notag\\
 &=\lim_{\tau\to0}\frac{k(\alpha(\tau),b)-k(a,b)}{\tau}
   \notag\\
 &=\left.\frac{\mathrm d}{\mathrm d\tau}k(\alpha(\tau),b)\right|_{\tau=0}
   =t^\top\nabla_1 k(a,b).
 \label{app:eq:pathwise-kernel-first}
\end{align}
The last equality contracts the action gradient $\nabla_1 k(a,b)$
with the direction $t$ induced by $\delta s$.

Next hold $G_\xi$ fixed and vary the second action along $\beta$.
Using the difference quotient for $G_{\xi'}$ and applying
\eqref{app:eq:pathwise-kernel-first} at $b=\beta(\sigma)$ and $b=a'$ gives
\begin{align}
 \left\langle G_\xi, G_{\xi'}\right\rangle_{\mathcal{H}_k}
 &=\lim_{\sigma\to0}
   \frac{\left\langle G_\xi, k(\beta(\sigma),\cdot)\right\rangle_{\mathcal{H}_k}
        -\left\langle G_\xi, k(a',\cdot)\right\rangle_{\mathcal{H}_k}}{\sigma}\notag\\
 &=t^\top\lim_{\sigma\to0}
   \frac{\nabla_1 k(a,\beta(\sigma))-\nabla_1 k(a,a')}{\sigma}\notag\\
 &=t^\top\nabla_1\nabla_2 k(a,a')\,t'.
 \label{app:eq:pathwise-kernel-mixed}
\end{align}
To see the matrix product in the last step, apply the chain rule to
each component of the first gradient,
\[
 \left.\frac{\mathrm d}{\mathrm d\sigma}
       [\nabla_1 k(a,\beta(\sigma))]_i\right|_{\sigma=0}
 =\sum_{j=1}^{d_a}[\nabla_1\nabla_2 k(a,a')]_{ij}\,\beta'_j(0)
 =\bigl[\nabla_1\nabla_2 k(a,a')\,t'\bigr]_i.
\]

For the data cross term, linearity and \eqref{app:eq:pathwise-kernel-first}
give
\begin{align}
 \left\langle G_\xi, z\right\rangle_{\mathcal{H}_k}
 &=\left\langle G_\xi, k(A_1,\cdot)\right\rangle_{\mathcal{H}_k}-\left\langle G_\xi, k(A_0,\cdot)\right\rangle_{\mathcal{H}_k}\notag\\
 &=t^\top\nabla_1 k(a,A_1)-t^\top\nabla_1 k(a,A_0)\notag\\
 &=t^\top\bigl(\nabla_1 k(a,A_1)-\nabla_1 k(a,A_0)\bigr).
 \label{app:eq:pathwise-kernel-cross}
\end{align}
Substituting \eqref{app:eq:pathwise-kernel-mixed} and
\eqref{app:eq:pathwise-kernel-cross} into \eqref{app:eq:first-order-abstract-estimator}
yields
\begin{align}
 \widehat\ell^{1\mathrm{st}}_{\mathrm{path}}
 &=\left\langle G_\xi, G_{\xi'}\right\rangle_{\mathcal{H}_k}-2\left\langle G_\xi, z\right\rangle_{\mathcal{H}_k}\notag\\
 &=t^\top\nabla_1\nabla_2 k(a,a')\,t'
   -2t^\top\bigl(\nabla_1 k(a,A_1)-\nabla_1 k(a,A_0)\bigr).
 \label{app:eq:pathwise-first-order-estimator}
\end{align}
Since this expression equals \eqref{app:eq:first-order-abstract-estimator}
for every draw, it is a one-sample estimator for the first-order objective.

Alternatively, let $\pi_\theta(a\mid s)$ be a differentiable density
with respect to a fixed reference measure $\mathrm da$ on a locally
state-independent support. Holding $a$ fixed, define the directional
state score
\[
 \ell_\theta(a)
 =\left.\nabla_s\log\pi_\theta(a\mid s)^\top\right|_{s=s_0}\delta s.
\]
Where the density is positive, the chain rule gives
\[
 \left.\nabla_s\pi_\theta(a\mid s)^\top\right|_{s=s_0}\delta s
 =\pi_\theta(a\mid s_0)\,
   \left.\nabla_s\log\pi_\theta(a\mid s)^\top\right|_{s=s_0}\delta s
 =\pi_\theta(a\mid s_0)\ell_\theta(a).
\]
At a zero of the density, its state gradient vanishes by nonnegativity
and differentiability, so we may set the score to zero there.
When differentiation under the integral is valid, this identity gives
\begin{align}
 J_\theta
 &=\nabla_s m_\theta(s_0)^\top\delta s\notag\\
 &=\int_{\mathcal{A}} k(a,\cdot)\,
   \left.\nabla_s\pi_\theta(a\mid s)^\top\right|_{s=s_0}
   \delta s\,\mathrm da\notag\\
 &=\int_{\mathcal{A}} k(a,\cdot)\ell_\theta(a)\,\pi_\theta(a\mid s_0)\,\mathrm da
   \notag\\
 &=\mathbb{E}_{a\sim p_0(\theta)}[k(a,\cdot)\ell_\theta(a)].
 \label{app:eq:score-jvp-representation}
\end{align}
For independent $a,a'\sim p_0(\theta)$, take
$G=k(a,\cdot)\ell_\theta(a)$ and $G'=k(a',\cdot)\ell_\theta(a')$.
Pulling the scalar scores out of the inner products and applying the
reproducing property gives
\begin{align*}
 \left\langle G, G'\right\rangle_{\mathcal{H}_k}
 &=\ell_\theta(a)\ell_\theta(a')\left\langle k(a,\cdot), k(a',\cdot)\right\rangle_{\mathcal{H}_k}
 =\ell_\theta(a)\ell_\theta(a')k(a,a'),\\
 \left\langle G, z\right\rangle_{\mathcal{H}_k}
 &=\ell_\theta(a)\left\langle k(a,\cdot), k(A_1,\cdot)-k(A_0,\cdot)\right\rangle_{\mathcal{H}_k}
 =\ell_\theta(a)\bigl(k(a,A_1)-k(a,A_0)\bigr).
\end{align*}
Substituting into \eqref{app:eq:first-order-abstract-estimator} gives the
score-based one-sample estimator
\begin{align}
 \widehat\ell^{1\mathrm{st}}_{\mathrm{score}}
 &=\left\langle G, G'\right\rangle_{\mathcal{H}_k}-2\left\langle G, z\right\rangle_{\mathcal{H}_k}\notag\\
 &=\ell_\theta(a)\ell_\theta(a')k(a,a')
   -2\ell_\theta(a)\bigl(k(a,A_1)-k(a,A_0)\bigr).
 \label{app:eq:score-first-order-estimator}
\end{align}
For either construction, averaging \eqref{app:eq:first-order-estimator-expectation}
over state pairs sampled from $\mathcal D$ gives the population training
objective with the target-only term omitted.

With $M\geq2$ independent copies $G_1,\ldots,G_M$ of either construction,
replace each $X_j$ in \eqref{app:eq:M-pair-estimator} by $G_j$. This gives
\[
 \widehat\ell^{1\mathrm{st}}_M
 =\frac{1}{M(M-1)}\sum_{j\ne\ell}\left\langle G_j, G_\ell\right\rangle_{\mathcal{H}_k}
  -\frac{2}{M}\sum_{j=1}^{M}\left\langle G_j, z\right\rangle_{\mathcal{H}_k}.
\]
For $j\ne\ell$, the inner product of $G_j$ and $G_\ell$ estimates
$\left\|J_\theta\right\|_{\mathcal{H}_k}^2$. The inner product of
$G_j$ and $z$ estimates
$\left\langle J_\theta, \mu_k(\Delta p)\right\rangle_{\mathcal{H}_k}$.
Thus the conditional expectation is again
$\mathcal L_k^{1\mathrm{st}}-\left\|\mu_k(\Delta p)\right\|_{\mathcal{H}_k}^2$.
Since the subtracted term is independent of $\theta$, minimizing this
expectation is equivalent to minimizing $\mathcal L_k^{1\mathrm{st}}$.

It remains to bound the difference between $\mu_k(\Delta p)$ and
$\nabla_s m(s_0)^\top\delta s$. Consider a neighborhood of the segment
$\{s_0+u\delta s:0\leq u\leq1\}$ in $\mathcal{S}$. The local smoothness
condition in the theorem is that $m$ is differentiable there and its
Jacobian is Lipschitz with constant $L_m$, i.e.,
\begin{equation}
 \bigl\|\nabla_s m(x)^\top-\nabla_s m(y)^\top\bigr\|_{\mathrm{op}}
 \leq L_m\|x-y\|
 \label{app:eq:target-lipschitz-derivative}
\end{equation}
for all $x,y$ in this neighborhood. Here the operator norm measures
the largest RKHS norm of the response to a unit state increment.

Along $g(u)=m(s_0+u\delta s)$, the chain rule gives
$g'(u)=\nabla_s m(s_0+u\delta s)^\top\delta s$.
Since $\mu_k(\Delta p)=g(1)-g(0)$, the fundamental theorem of calculus
gives
\[
 \mu_k(\Delta p)=\int_0^1\nabla_s m(s_0+u\delta s)^\top\delta s\,\mathrm du.
\]
Subtracting the response at $s_0$ inside the integral yields
\begin{align*}
 &\mu_k(\Delta p)-\nabla_s m(s_0)^\top\delta s\\
 &\quad=\int_0^1
 \bigl(\nabla_s m(s_0+u\delta s)^\top-\nabla_s m(s_0)^\top\bigr)
 \delta s\,\mathrm du.
\end{align*}
The two Jacobians are evaluated at states $u\|\delta s\|$ apart.
Applying the operator norm bound and then
\eqref{app:eq:target-lipschitz-derivative} gives
\begin{align}
 &\left\|\mu_k(\Delta p)-\nabla_s m(s_0)^\top\delta s\right\|_{\mathcal{H}_k}\notag\\
 &\quad\leq\int_0^1
 \bigl\|\nabla_s m(s_0+u\delta s)^\top-\nabla_s m(s_0)^\top\bigr\|_{\mathrm{op}}
 \|\delta s\|\,\mathrm du\notag\\
 &\quad\leq\int_0^1 L_m u\|\delta s\|^2\,\mathrm du
 =\frac{L_m}{2}\|\delta s\|^2.
 \label{app:eq:explicit-taylor-bound}
\end{align}
This proves \eqref{app:eq:jvp-approx}.
\end{proof}

\appRestateNumber{prop:gradient-orthogonality}
\subsection{Proof of Proposition~\ref{prop:gradient-orthogonality}}
\begin{proposition}
Let \(\psi(s)\) denote \(\nabla_\theta a_\theta(s)\), which is the NTK
feature of state \(s\). Let \(g^{0\mathrm{th}}\) and \(g^{1\mathrm{st}}\)
be the parameter gradients of the zeroth-order objective and the BCS
objective (constructed respectively from \(a_\theta(s_0)\) and
\(\nabla_s a_\theta(s_0)^\top\delta s\)).
The following geometric interpretation holds,
\[
 \left|\cos\!\left(g^{0\mathrm{th}},g^{1\mathrm{st}}\right)\right|
 =
 \frac{\left|\bigl[\nabla_s\|\psi(s)\|\bigr]_{s=s_0}^{\top}\delta s\right|}
      {\left\|\nabla_s\psi(s_0)^\top\delta s\right\|}.
\]
This ratio measures how much of the total first-order change in $\psi(s_0)$ along $\delta s$ comes from radial change.
\label{app:prop:gradient-orthogonality}
\end{proposition}

\begin{proof}
Since BCS considers settings where the loss can be differentiated either through the reparameterized action or through the action probability, we use $a_\theta(s)$ to denote the differentiable, policy-dependent component entering the loss construction in either setting, associated with one action dimension.

Fix the targets and $\delta s=s_1-s_0$. Consider the differentiable losses
\[
 L^{0\mathrm{th}}(\theta)=\ell_0(a_\theta(s_0)),\qquad
 L^{1\mathrm{st}}(\theta)=\ell_1\!\left(\nabla_s a_\theta(s_0)^\top\delta s\right),
\]
each of which depends on $\theta$ only through its displayed argument.
We first express both loss gradients in terms of the NTK feature
$\psi(s)=\nabla_\theta a_\theta(s)$ and its directional derivative.
Write $\psi_0=\psi(s_0)$ and $\dot\psi=\nabla_s\psi(s_0)^\top\delta s$,
where $\nabla_s\psi(s)^\top\in\mathbb{R}^{d_\theta\times d_s}$ has entries
$\partial\psi_i(s)/\partial s^{(j)}$. The zeroth-order output has parameter
gradient $\psi_0$. To see why the first-order output has parameter
gradient $\dot\psi$, differentiate with respect to $\theta_i$ and
interchange the order of differentiation at a smooth point of the policy,
\begin{align*}
 \frac{\partial}{\partial\theta_i}
 \left(\nabla_s a_\theta(s_0)^\top\delta s\right)
 &=\sum_{j=1}^{d_s}
 \frac{\partial^2 a_\theta}{\partial\theta_i\,\partial s^{(j)}}(s_0)
 (\delta s)_j\\
 &=\sum_{j=1}^{d_s}
 \frac{\partial\psi_i}{\partial s^{(j)}}(s_0)(\delta s)_j
 =\dot\psi_i.
\end{align*}
The chain rule therefore gives
\[
 g^{0\mathrm{th}}=\ell_0'(a_\theta(s_0))\psi_0,\qquad
 g^{1\mathrm{st}}=\ell_1'\!\left(\nabla_s a_\theta(s_0)^\top\delta s\right)\dot\psi.
\]
When both gradients are nonzero, the two scalar factors cancel in the
absolute cosine. Using the Euclidean inner product and norm, we obtain
\begin{equation}
 \left|\cos(g^{0\mathrm{th}},g^{1\mathrm{st}})\right|
 =\frac{|\langle\psi_0,\dot\psi\rangle|}
        {\|\psi_0\|\,\|\dot\psi\|}.
 \label{app:eq:scalar-gradient-cosine}
\end{equation}

To evaluate the numerator in \eqref{app:eq:scalar-gradient-cosine},
differentiate $\|\psi(s)\|^2=\langle\psi(s),\psi(s)\rangle$ at $s_0$
along $\delta s$. The chain rule on the left and the product rule on
the right give
\[
 2\|\psi_0\|\bigl[\nabla_s\|\psi(s)\|\bigr]_{s=s_0}^{\top}\delta s
 =\langle\dot\psi,\psi_0\rangle+\langle\psi_0,\dot\psi\rangle
 =2\langle\psi_0,\dot\psi\rangle.
\]
Hence
\[
 \langle\psi_0,\dot\psi\rangle
 =\|\psi_0\|\bigl[\nabla_s\|\psi(s)\|\bigr]_{s=s_0}^{\top}\delta s.
\]
Substituting into \eqref{app:eq:scalar-gradient-cosine} gives
\begin{align*}
 \left|\cos(g^{0\mathrm{th}},g^{1\mathrm{st}})\right|
 &=\frac{\|\psi_0\|\left|\bigl[\nabla_s\|\psi(s)\|\bigr]_{s=s_0}^{\top}\delta s\right|}
       {\|\psi_0\|\,\|\dot\psi\|}\\
 &=\frac{\left|\bigl[\nabla_s\|\psi(s)\|\bigr]_{s=s_0}^{\top}\delta s\right|}
       {\left\|\nabla_s\psi(s_0)^\top\delta s\right\|}.
\end{align*}
If the NTK feature changes mainly in direction along $\delta s$ while
its norm remains nearly constant, the numerator is much smaller than
the denominator, so the two gradients are nearly orthogonal.
\end{proof}

\endgroup

\subsection{Proof of Theorem~\ref{app:theorem:rl-product-reweighting}}
\begin{theorem}
\label{app:theorem:rl-product-reweighting}
Let the optimal policy $p^*$ be a reweighting of the behavior policy $p$,
\begin{equation}
 p^*(\mathrm da\mid s)
 =\frac{w(s,a)}{Z(s)}p(\mathrm da\mid s),
 \qquad
 Z(s)=\int_{\mathcal{A}} w(s,a)\,p(\mathrm da\mid s),
 \label{app:eq:rl-weighted-policy}
\end{equation}
where $w$ is nonnegative and $0<Z(s)<\infty$. Write $w_i(a)=w(s_i,a)$,
$Z_i=Z(s_i)$, $p_i^*=p^*(\cdot\mid s_i)$, and $\Delta p^*=p_1^*-p_0^*$.
Consider the RL objective
\begin{equation}
 \mathcal L_k^{\mathrm{RL}}
 =\mathbb{E}_{(s_0,s_1)\sim\rho}\!\left[
 Z_0Z_1\left\|\mu_k(\Delta p_\theta)-\mu_k(\Delta p^*)\right\|_{\mathcal{H}_k}^2\right].
 \label{app:eq:rl-loss-and-constant}
\end{equation}
Under the sampling protocol described in the proof, a one-sample
estimator for this objective is
\begin{align*}
 \widehat{\mathcal L}_k^{\mathrm{RL}}
 &=W\widehat{\mathcal L}_k\\
 &=w_0(A_0)w_1(A_1)\left[
   \begin{aligned}
     &k(a_1(\theta),a'_1(\theta))+k(a_0(\theta),a'_0(\theta))
       -2k(a_1(\theta),a'_0(\theta))\\
     &{}-2k(a_1(\theta),A_1)+2k(a_1(\theta),A_0)\\
     &{}+2k(a_0(\theta),A_1)-2k(a_0(\theta),A_0)
   \end{aligned}
   \right],
\end{align*}
where $W=w_0(A_0)w_1(A_1)$ and $\widehat{\mathcal L}_k$ is given
in \eqref{app:eq:Lhat}. Evaluating
$W\widehat{\mathcal L}_k$ requires neither $Z_0$ nor $Z_1$.
For a characteristic kernel, $\mathcal L_k^{\mathrm{RL}}=0$ if and only if
$\Delta p_\theta=\Delta p^*$ for state pairs drawn from $\rho$.
\end{theorem}

\begin{proof}
We derive the reweighting formula for direct supervision using
$\mu_k(\Delta p_\theta)$. For first-order supervision, the same derivation
applies with the learner's JVP $J_\theta(s_0,s_1)$ in place of
$\mu_k(\Delta p_\theta)$ and \eqref{app:eq:first-order-abstract-estimator}
in place of \eqref{app:eq:Lhat}.

Fix $s_0,s_1$. We first average over the two learner draws while
holding the data actions $A_0,A_1$ fixed. As in the proof of
\eqref{app:eq:bilinear-expectation}, write
\[
 \begin{aligned}
 X  &=k(a_1(\theta),\cdot)-k(a_0(\theta),\cdot),\\
 X' &=k(a'_1(\theta),\cdot)-k(a'_0(\theta),\cdot).
 \end{aligned}
\]
Here $W$ and $k(A_1,\cdot)-k(A_0,\cdot)$ are fixed.
Conditioning on the data actions leaves
the two independent learner draws unchanged in distribution. By
\eqref{app:eq:cross-term-expectation-symmetry}, the first three terms in
\eqref{app:eq:Lhat} have the same expectation as $\left\langle X, X'\right\rangle_{\mathcal{H}_k}$.
Using the independence of $X$ and $X'$ then gives
\begin{align*}
 &\mathbb{E}[W\widehat{\mathcal L}_k\mid s_0,s_1,A_0,A_1]\\
 &\quad=W\mathbb{E}\!\left[\left\langle X, X'\right\rangle_{\mathcal{H}_k}-2\left\langle X, k(A_1,\cdot)-k(A_0,\cdot)\right\rangle_{\mathcal{H}_k}
   \mid s_0,s_1,A_0,A_1\right]\\
 &\quad=W\left\langle \mathbb{E}[X\mid s_0,s_1], \mathbb{E}[X'\mid s_0,s_1]\right\rangle_{\mathcal{H}_k}\\
 &\qquad-2W\left\langle \mathbb{E}[X\mid s_0,s_1], k(A_1,\cdot)-k(A_0,\cdot)\right\rangle_{\mathcal{H}_k}\\
 &\quad=W\left\|\mu_k(\Delta p_\theta)\right\|_{\mathcal{H}_k}^2
        -2W\left\langle \mu_k(\Delta p_\theta), k(A_1,\cdot)-k(A_0,\cdot)\right\rangle_{\mathcal{H}_k}.
\end{align*}
We now average over the joint distribution of $A_0,A_1$ given $s_0,s_1$.
The learner embedding depends only on the states and $\theta$, so
\begin{align*}
 &\mathbb{E}[W\widehat{\mathcal L}_k\mid s_0,s_1]\\
 &\quad=\mathbb{E}_{A_0,A_1}\!\left[
   \mathbb{E}[W\widehat{\mathcal L}_k\mid s_0,s_1,A_0,A_1]\mid s_0,s_1\right]\\
 &\quad=\mathbb{E}_{A_0,A_1}\!\left[
   W\left\|\mu_k(\Delta p_\theta)\right\|_{\mathcal{H}_k}^2
   -2W\left\langle \mu_k(\Delta p_\theta), k(A_1,\cdot)-k(A_0,\cdot)\right\rangle_{\mathcal{H}_k}
   \mid s_0,s_1\right]\\
 &\quad=\mathbb{E}_{A_0,A_1}[W\mid s_0,s_1]\left\|\mu_k(\Delta p_\theta)\right\|_{\mathcal{H}_k}^2
   \\
 &\qquad-2\left\langle \mu_k(\Delta p_\theta),
        \mathbb{E}_{A_0,A_1}\!\left[W\bigl(k(A_1,\cdot)-k(A_0,\cdot)\bigr)\mid s_0,s_1\right]\right\rangle_{\mathcal{H}_k}.
\end{align*}

When the data action sequences follow the independent
coupling $p_0\otimes p_1$ (a common sampling protocol for stochastic
Markov policies), we obtain the factorization
\begin{equation}
 \mathbb{E}_{A_0,A_1}[W\mid s_0,s_1]
 =\mathbb{E}_{A_0\sim p_0}[w_0(A_0)]\,\mathbb{E}_{A_1\sim p_1}[w_1(A_1)]
 =Z_0Z_1.
 \label{app:eq:product-weight-mean}
\end{equation}
To compute the cross term, first use
$Z_i p_i^*(\mathrm da)=w_i(a)p_i(\mathrm da)$ from
\eqref{app:eq:rl-weighted-policy}. For each $i\in\{0,1\}$, this gives
\begin{align*}
 Z_i\mu_k(p_i^*)
 &=Z_i\int_{\mathcal{A}} k(a,\cdot)\,p_i^*(\mathrm da)\\
 &=\int_{\mathcal{A}} k(a,\cdot)\,w_i(a)\,p_i(\mathrm da)
 =\mathbb{E}_{A_i\sim p_i}[w_i(A_i)k(A_i,\cdot)].
\end{align*}
In each term of the weighted kernel difference, conditional independence separates the weight
at one state from the weighted kernel at the other. Consequently,
\begin{align}
 &\mathbb{E}_{A_0,A_1}\!\left[W\bigl(k(A_1,\cdot)-k(A_0,\cdot)\bigr)\mid s_0,s_1\right]\notag\\
 &\quad=\mathbb{E}_{A_0,A_1}[w_0(A_0)w_1(A_1)k(A_1,\cdot)\mid s_0,s_1]\notag\\
 &\qquad-\mathbb{E}_{A_0,A_1}[w_0(A_0)w_1(A_1)k(A_0,\cdot)\mid s_0,s_1]\notag\\
 &\quad=\mathbb{E}_{A_0\sim p_0}[w_0(A_0)]\,\mathbb{E}_{A_1\sim p_1}[w_1(A_1)k(A_1,\cdot)]\notag\\
 &\qquad-\mathbb{E}_{A_1\sim p_1}[w_1(A_1)]\,\mathbb{E}_{A_0\sim p_0}[w_0(A_0)k(A_0,\cdot)]\notag\\
 &\quad=Z_0\bigl(Z_1\mu_k(p_1^*)\bigr)
   -Z_1\bigl(Z_0\mu_k(p_0^*)\bigr)\notag\\
 &\quad=Z_0Z_1\mu_k(\Delta p^*).
 \label{app:eq:weighted-data-embedding}
\end{align}
For other couplings, similar error bounds analysis can be derived following the proof of Theorem \hyperref[app:theorem:one-data-pair-estimator]{\ref*{theorem:one-data-pair-estimator}}.

Substituting \eqref{app:eq:product-weight-mean} and
\eqref{app:eq:weighted-data-embedding} into the conditional expectation
and completing the square gives
\begin{align}
 &\mathbb{E}[W\widehat{\mathcal L}_k\mid s_0,s_1]\notag\\
 &\quad=Z_0Z_1\left\|\mu_k(\Delta p_\theta)\right\|_{\mathcal{H}_k}^2
    -2\left\langle \mu_k(\Delta p_\theta), Z_0Z_1\mu_k(\Delta p^*)\right\rangle_{\mathcal{H}_k}\notag\\
 &\quad=Z_0Z_1\left(\left\|\mu_k(\Delta p_\theta)\right\|_{\mathcal{H}_k}^2
    -2\left\langle \mu_k(\Delta p_\theta), \mu_k(\Delta p^*)\right\rangle_{\mathcal{H}_k}\right)\notag\\
 &\quad=Z_0Z_1\left(\left\|\mu_k(\Delta p_\theta)-\mu_k(\Delta p^*)\right\|_{\mathcal{H}_k}^2
             -\left\|\mu_k(\Delta p^*)\right\|_{\mathcal{H}_k}^2\right).
 \label{app:eq:rl-conditional-identity}
\end{align}
Because $W$ multiplies the entire estimator, the quadratic term and the
cross term both carry the factor $Z_0Z_1$. Averaging over state pairs
and using \eqref{app:eq:rl-loss-and-constant} gives
\begin{equation}
 \mathbb{E}[W\widehat{\mathcal L}_k]
 =\mathcal L_k^{\mathrm{RL}}
 -\mathbb{E}_{(s_0,s_1)\sim\mathcal{D}}\!\left[Z_0Z_1\left\|\mu_k(\Delta p^*)\right\|_{\mathcal{H}_k}^2\right].
 \label{app:eq:rl-population-identity}
\end{equation}
Note that the
subtracted term is independent of $\theta$. Thus minimizing the expected
weighted estimator is equivalent to minimizing $\mathcal L_k^{\mathrm{RL}}$.

Finally, since $Z_0Z_1>0$ and the squared norm in
\eqref{app:eq:rl-loss-and-constant} is nonnegative, the objective vanishes
exactly when the two embeddings agree for state pairs drawn from $\rho$.
For a characteristic kernel, applying \eqref{app:eq:delta-equiv} to the
target marginals $p_0^*,p_1^*$ gives
\[
 \mu_k(\Delta p_\theta)=\mu_k(\Delta p^*)
 \quad\Longleftrightarrow\quad \Delta p_\theta=\Delta p^*.
 \qedhere
\]
\end{proof}

%% file: App-pseudocode.tex
\section{Algorithm Details}

Appendices~\ref{app:direct-matching} and~\ref{app:first-order-supervision}
give algorithms for direct signed-measure matching and behavioral change
supervision (BCS), respectively. Appendix~\ref{app:practical-implementation}
describes how to implement BCS for Gaussian and flow policies and for
weighted regression in offline RL. In these algorithms, $\lambda_t$ weights
the auxiliary loss relative to the baseline loss at step $t$.
Appendix~\ref{app:implementation-tricks} discusses practical design choices,
including the auto-scaling rule in Eq.~\eqref{eq:bcs-auto-scaling},
which sets $\lambda_t$ using the ratio of the two gradient norms.

\paragraph{Notation and conventions.}
Recall from the proof of Theorem~\ref{theorem:one-data-pair-estimator} (Appendix~\ref{app:theorem:one-data-pair-estimator})
that $\mathcal D$ is the joint law of two consecutive state--action pairs
$(S_0,A_0)$ and $(S_1,A_1)$. We use lowercase letters for their realizations
and write $\delta s=s_1-s_0$. As in the proof of
Theorem~\ref{theorem: jvp objective exists one sample estimator} (Appendix~\ref{app:theorem:jvp-objective-exists-one-sample-estimator}), we use column gradients, so
$\operatorname{JVP}(f;\,s,\delta s)=\nabla_s f(s)^\top\delta s$.
At each optimization step $t=1,\ldots,T$, we sample a minibatch $\mathcal B$
of size $B$. In the sampling algorithms, $M$ counts independent learner
draws per data pair. Each draw is an action pair for direct matching
or a single action for BCS.

In the pseudocode, expectations denote minibatch averages.
We write $\widehat\ell^{1\mathrm{st}}$ for a per-sample BCS estimate
and $\widehat{\mathcal L}_k^{1\mathrm{st}}$ for its minibatch average.
As in Appendix~A, we omit the target-only term in each squared distance.
The baseline loss $\mathcal L_0$ is the behavior cloning loss in IL
and the weighted actor loss in offline RL. As in
Proposition~\ref{prop:gradient-orthogonality}, $g^{0\mathrm{th}}$ and
$g^{1\mathrm{st}}$ denote the baseline and BCS gradients before scaling.

\subsection{Direct Signed-Measure Matching}
\label{app:direct-matching}

Equation~\eqref{eq:L} defines $\mathcal L_k$ as the expected squared
kernel distance between the learner and data signed measures.
Theorem~\ref{theorem:one-data-pair-estimator} gives the one-sample estimator
\begin{equation}
\label{eq:Lhat}
\begin{aligned}
    \widehat{\mathcal L}_k
    ={}&
    k\bigl(a_1(\theta),a'_1(\theta)\bigr)
    +k\bigl(a_0(\theta),a'_0(\theta)\bigr)
    -2k\bigl(a_1(\theta),a'_0(\theta)\bigr)\\
    &-2k\bigl(a_1(\theta),a_1\bigr)
    +2k\bigl(a_1(\theta),a_0\bigr)\\
    &+2k\bigl(a_0(\theta),a_1\bigr)
    -2k\bigl(a_0(\theta),a_0\bigr).
\end{aligned}
\end{equation}

The learner pairs $(a_0(\theta),a_1(\theta))$ and $(a'_0(\theta),a'_1(\theta))$
are independent given $s_0,s_1$. Algorithms~\ref{alg:direct-two} and~\ref{alg:direct-many}
use $\widehat{\mathcal L}_k$ from Eq.~\eqref{eq:Lhat} and $\widehat\ell_{k,M}$
from Eq.~\eqref{app:eq:M-pair-estimator}, respectively.
In each algorithm, $\bar{\ell}_{\mathcal B}$ denotes the minibatch mean of the estimator.

\begingroup
\setboolean{ALC@noend}{false}
\renewcommand{\algorithmicendfor}{\textbf{end}}
\renewcommand{\algorithmiccomment}[1]{\hfill\mbox{\footnotesize\itshape // #1}}
\linespread{1.28}\selectfont

\noindent
\begin{minipage}[t]{0.49\linewidth}
\begin{algorithm}[H]
\caption{Direct SMM with two learner pairs}
\label{alg:direct-two}
\begin{algorithmic}[1]
\REQUIRE $\mathcal D,\pi_\theta,k,T,B,\{\lambda_t\}_{t=1}^T$
\FOR{$t=1$ \textbf{to} $T$}
    \STATE $\mathcal B\gets
    \bigl\{\{(s_i^{(b)},a_i^{(b)})\}_{i=0}^{1}
    \sim\mathcal D\bigr\}_{b=1}^{B}$
    \FOR{$\{(s_i,a_i)\}_{i=0}^{1}\in\mathcal B$}
        \STATE $a_i(\theta),a'_i(\theta)
        \overset{\mathrm{i.i.d.}}{\sim}
        \pi_\theta(\cdot\mid s_i),\quad i=0,1$
        \STATE $\widehat{\mathcal L}_k\gets
        -2k(a_1(\theta),a'_0(\theta))$
        \FOR{$i=0$ \textbf{to} $1$}
            \STATE $\widehat{\mathcal L}_k\gets\widehat{\mathcal L}_k
            +k(a_i(\theta),a'_i(\theta))$
            \STATE $\widehat{\mathcal L}_k\gets\widehat{\mathcal L}_k
            -2k(a_i(\theta),a_i)$
            \STATE $\widehat{\mathcal L}_k\gets\widehat{\mathcal L}_k
            +2k(a_i(\theta),a_{1-i})$
        \ENDFOR
    \ENDFOR
    \STATE $\bar{\ell}_{\mathcal B}\gets
    \frac{1}{B}\sum_{\{(s_i,a_i)\}_{i=0}^1\in\mathcal B}\widehat{\mathcal L}_k$
    \STATE $\mathcal L_0\gets
    \textsc{BC}(\pi_\theta,\mathcal B)$
    \STATE $\mathcal L\gets
    \mathcal L_0+\lambda_t\bar{\ell}_{\mathcal B}$
    \STATE $\theta\gets
    \textsc{Update}(\theta,\nabla_\theta\mathcal L)$
\ENDFOR
\item[] \textbf{return} $\pi_\theta$
\end{algorithmic}
\end{algorithm}
\end{minipage}\hfill
\begin{minipage}[t]{0.49\linewidth}
\begin{algorithm}[H]
\caption{Direct SMM with $M$ learner pairs}
\label{alg:direct-many}
\begin{algorithmic}[1]
\REQUIRE $\mathcal D,\pi_\theta,k,T,B,
\{\lambda_t\}_{t=1}^T,M\geq 2$
\FOR{$t=1$ \textbf{to} $T$}
    \STATE $\mathcal B\gets
    \bigl\{\{(s_i^{(b)},a_i^{(b)})\}_{i=0}^{1}
    \sim\mathcal D\bigr\}_{b=1}^{B}$
    \FOR{$\{(s_i,a_i)\}_{i=0}^{1}\in\mathcal B$}
        \STATE $\{a_i^{(j)}(\theta)\}_{j=1}^{M}
        \overset{\mathrm{i.i.d.}}{\sim}
        \pi_\theta(\cdot\mid s_i),\quad i=0,1$
        \STATE $\widehat\ell_{k,M}\gets
        -\frac{2}{M(M-1)}
        \sum\limits_{j\ne r}
        k(a_1^{(j)}(\theta),a_0^{(r)}(\theta))$
        \FOR{$i=0$ \textbf{to} $1$}
            \STATE $\widehat\ell_{k,M}\gets\widehat\ell_{k,M}
            +\frac{1}{M(M-1)}
            \sum\limits_{j\ne r}
            k(a_i^{(j)}(\theta),a_i^{(r)}(\theta))$
            \STATE $\widehat\ell_{k,M}\gets\widehat\ell_{k,M}
            -\frac{2}{M}\sum_{j=1}^{M}
            k(a_i^{(j)}(\theta),a_i)$
            \STATE $\widehat\ell_{k,M}\gets\widehat\ell_{k,M}
            +\frac{2}{M}\sum_{j=1}^{M}
            k(a_i^{(j)}(\theta),a_{1-i})$
        \ENDFOR
    \ENDFOR
    \STATE $\bar{\ell}_{\mathcal B}\gets
    \frac{1}{B}\sum_{\{(s_i,a_i)\}_{i=0}^1\in\mathcal B}\widehat\ell_{k,M}$
    \STATE $\mathcal L_0\gets
    \textsc{BC}(\pi_\theta,\mathcal B)$
    \STATE $\mathcal L\gets
    \mathcal L_0+\lambda_t\bar{\ell}_{\mathcal B}$
    \STATE $\theta\gets
    \textsc{Update}(\theta,\nabla_\theta\mathcal L)$
\ENDFOR
\item[] \textbf{return} $\pi_\theta$
\end{algorithmic}
\end{algorithm}
\end{minipage}
\par
\endgroup

\subsection{Behavioral Change Supervision}
\label{app:first-order-supervision}
\label{app:first-order-algorithm}

The proof of Theorem~\ref{theorem: jvp objective exists one sample estimator} in
Appendix~\ref{app:theorem:jvp-objective-exists-one-sample-estimator}
gives two one-sample estimators for $\mathcal L_k^{1\mathrm{st}}$
in Eq.~\eqref{eq:jvp-loss}.
Following Appendix~\ref{app:direct-matching}, we write $a_0,a_1$ for the
observed actions and $a_0(\theta),a'_0(\theta)$ for two independent
draws from $p_0(\theta)=\pi_\theta(\cdot\mid s_0)$.

\paragraph{Log-probability JVP.}
For fixed $a$, the directional state score is
$\ell_\theta(a)=\operatorname{JVP}(\log\pi_\theta(a\mid\cdot);\,s_0,\delta s)$.
Equation~\eqref{app:eq:score-first-order-estimator} gives
\[
\begin{aligned}
\widehat{\ell}^{1\mathrm{st}}_{\mathrm{score}}
&=\ell_\theta(a_0(\theta))\,\ell_\theta(a'_0(\theta))\,
  k\bigl(a_0(\theta),a'_0(\theta)\bigr)\\
&\quad-2\ell_\theta(a_0(\theta))
  \bigl(k(a_0(\theta),a_1)-k(a_0(\theta),a_0)\bigr).
\end{aligned}
\]

\paragraph{Reparameterization JVP.}
Write $a_0(\theta)=a_\theta(s_0,\xi)$ and $a'_0(\theta)=a_\theta(s_0,\xi')$
with $\xi,\xi'\overset{\mathrm{i.i.d.}}{\sim}p_\xi$.
The noise law $p_\xi$ is independent of $s$. We hold both draws fixed
when differentiating with respect to $s$.
Equation~\eqref{app:eq:pathwise-first-order-estimator} gives
\[
\begin{aligned}
\widehat{\ell}^{1\mathrm{st}}_{\mathrm{path}}
&=\operatorname{JVP}(a_\theta(\cdot,\xi);\,s_0,\delta s)^\top
  \nabla_1\nabla_2 k\bigl(a_0(\theta),a'_0(\theta)\bigr)
  \operatorname{JVP}(a_\theta(\cdot,\xi');\,s_0,\delta s)\\
&\quad-2\operatorname{JVP}(a_\theta(\cdot,\xi);\,s_0,\delta s)^\top
  \bigl(\nabla_1 k(a_0(\theta),a_1)-\nabla_1 k(a_0(\theta),a_0)\bigr).
\end{aligned}
\]

For each data sample, Algorithms~\ref{alg:bcs-logprob}
and~\ref{alg:bcs-reparam} draw $M\geq 2$ independent
learner actions $\{a_0^{(j)}(\theta)\}_{j=1}^M$ at $s_0$.
They compute $\widehat\ell_M^{1\mathrm{st}}$ by averaging
the first term over the $M(M-1)$ ordered pairs $(j,r)$
with $j\ne r$ and the second over the $M$ individual draws.

\begingroup
\setboolean{ALC@noend}{false}
\renewcommand{\algorithmicendfor}{\textbf{end}}
\renewcommand{\algorithmiccomment}[1]{\hfill\mbox{\footnotesize\itshape // #1}}
\linespread{1.28}\selectfont

\noindent
\begin{minipage}[t]{0.49\linewidth}
\begin{algorithm}[H]
\caption{BCS via log-probability JVPs}
\label{alg:bcs-logprob}
\begin{algorithmic}[1]
\REQUIRE $\mathcal D,\pi_\theta,k,T,B,
\{\lambda_t\}_{t=1}^T,M\geq 2$
\FOR{$t=1$ \textbf{to} $T$}
    \STATE $\mathcal B\gets
    \bigl\{\{(s_i^{(b)},a_i^{(b)})\}_{i=0}^{1}
    \sim\mathcal D\bigr\}_{b=1}^{B}$
    \FOR{$\{(s_i,a_i)\}_{i=0}^{1}\in\mathcal B$}
        \STATE $\delta s\gets s_1-s_0$
        \FOR[Independent draws]{$j=1$ \textbf{to} $M$}
            \STATE $a_0^{(j)}(\theta)\sim\pi_\theta(\cdot\mid s_0)$
            \STATE $\begin{aligned}[t]
            &\ell_\theta(a_0^{(j)}(\theta))\gets\\
            &\quad\operatorname{JVP}\bigl(\log\pi_\theta(a_0^{(j)}(\theta)\mid\cdot);\,s_0,\delta s\bigr)
            \end{aligned}$
        \ENDFOR
        \STATE $\begin{aligned}[t]
        &\widehat\ell_M^{1\mathrm{st}}\gets\textstyle
        \frac{1}{M(M-1)}\sum_{j\ne r}\Bigl[
        k(a_0^{(j)}(\theta),a_0^{(r)}(\theta))\\
        &\quad{}\times\ell_\theta(a_0^{(j)}(\theta))\,
        \ell_\theta(a_0^{(r)}(\theta))\Bigr]
        \end{aligned}$
        \STATE $\begin{aligned}[t]
        &\widehat\ell_M^{1\mathrm{st}}\gets\textstyle\widehat\ell_M^{1\mathrm{st}}
        -\frac{2}{M}\sum_{j=1}^M\Bigl[\\
        &\quad\ell_\theta(a_0^{(j)}(\theta))\\
        &\quad{}\times\bigl(k(a_0^{(j)}(\theta),a_1)
        -k(a_0^{(j)}(\theta),a_0)\bigr)\Bigr]
        \end{aligned}$
    \ENDFOR
    \STATE $\widehat{\mathcal L}_k^{1\mathrm{st}}\gets
    \frac{1}{B}\sum_{\{(s_i,a_i)\}_{i=0}^1\in\mathcal B}\widehat\ell_M^{1\mathrm{st}}$
    \STATE $\mathcal L_0\gets
    \textsc{BC}(\pi_\theta,\mathcal B)$
    \STATE $\mathcal L\gets
    \mathcal L_0+\lambda_t\widehat{\mathcal L}_k^{1\mathrm{st}}$
    \STATE $\theta\gets
    \textsc{Update}(\theta,\nabla_\theta\mathcal L)$
\ENDFOR
\item[] \textbf{return} $\pi_\theta$
\end{algorithmic}
\end{algorithm}
\end{minipage}\hfill
\begin{minipage}[t]{0.49\linewidth}
\begin{algorithm}[H]
\caption{BCS via reparameterization JVPs}
\label{alg:bcs-reparam}
\begin{algorithmic}[1]
\REQUIRE $\mathcal D,\pi_\theta,a_\theta,p_\xi,k,T,B,
\{\lambda_t\}_{t=1}^T,M\geq 2$
\FOR{$t=1$ \textbf{to} $T$}
    \STATE $\mathcal B\gets
    \bigl\{\{(s_i^{(b)},a_i^{(b)})\}_{i=0}^{1}
    \sim\mathcal D\bigr\}_{b=1}^{B}$
    \FOR{$\{(s_i,a_i)\}_{i=0}^{1}\in\mathcal B$}
        \STATE $\delta s\gets s_1-s_0$
        \FOR[Independent draws]{$j=1$ \textbf{to} $M$}
            \STATE $\xi_j\sim p_\xi,\quad
            a_0^{(j)}(\theta)\gets a_\theta(s_0,\xi_j)$
        \ENDFOR
        \STATE $\begin{aligned}[t]
        &\widehat\ell_M^{1\mathrm{st}}\gets\textstyle
        \frac{1}{M(M-1)}\sum_{j\ne r}\Bigl[\\
        &\quad\operatorname{JVP}(a_\theta(\cdot,\xi_j);\,s_0,\delta s)^\top\\
        &\quad{}\times
        \nabla_1\nabla_2 k(a_0^{(j)}(\theta),a_0^{(r)}(\theta))\\
        &\quad{}\times\operatorname{JVP}(a_\theta(\cdot,\xi_r);\,s_0,\delta s)\Bigr]
        \end{aligned}$
        \STATE $\begin{aligned}[t]
        &\widehat\ell_M^{1\mathrm{st}}\gets\textstyle\widehat\ell_M^{1\mathrm{st}}
        -\frac{2}{M}\sum_{j=1}^M\Bigl[\\
        &\quad\operatorname{JVP}(a_\theta(\cdot,\xi_j);\,s_0,\delta s)^\top\\
        &\quad{}\times\bigl(\nabla_1 k(a_0^{(j)}(\theta),a_1)
        -\nabla_1 k(a_0^{(j)}(\theta),a_0)\bigr)\Bigr]
        \end{aligned}$
    \ENDFOR
    \STATE $\widehat{\mathcal L}_k^{1\mathrm{st}}\gets
    \frac{1}{B}\sum_{\{(s_i,a_i)\}_{i=0}^1\in\mathcal B}\widehat\ell_M^{1\mathrm{st}}$
    \STATE $\mathcal L_0\gets
    \textsc{BC}(\pi_\theta,\mathcal B)$
    \STATE $\mathcal L\gets
    \mathcal L_0+\lambda_t\widehat{\mathcal L}_k^{1\mathrm{st}}$
    \STATE $\theta\gets
    \textsc{Update}(\theta,\nabla_\theta\mathcal L)$
\ENDFOR
\item[] \textbf{return} $\pi_\theta$
\end{algorithmic}
\end{algorithm}
\end{minipage}
\par
\endgroup

\subsection{Practical Implementation}
\label{app:practical-implementation}

\paragraph{Closed form for Gaussian policies.}
In some cases, we can evaluate the kernel expectations in
Appendix~\ref{app:first-order-supervision} analytically, avoiding
Monte Carlo estimation over learner actions. Consider
a Gaussian policy paired with a Gaussian RBF kernel.
As in the proof of Theorem~\ref{theorem: jvp objective exists one sample estimator} (Appendix~\ref{app:theorem:jvp-objective-exists-one-sample-estimator}),
$\bar a_\theta(s)$ and $\Sigma_\theta(s)$ are the mean and covariance of
$\pi_\theta(\cdot\mid s)=\mathcal N(\bar a_\theta(s),\Sigma_\theta(s))$.
Here $\Sigma_\theta(s)$ is diagonal, with variance $\Sigma_{\theta,qq}(s)$
in action coordinate $q$.
Let $k=k_\sigma$ with $k_\sigma(x,y)=\exp(-\|x-y\|^2/(2\sigma^2))$.
For $x-y\sim\mathcal N(r,\Sigma)$ with diagonal covariance $\Sigma$,
the kernel expectation admits a closed-form expression
\begin{equation}
\label{eq:gaussian-rbf-integral}
\bar k_\sigma(r,\Sigma)
:=\mathbb E[k_\sigma(x,y)]
=\prod_{q=1}^{d_a}\int_{\mathbb R}
 e^{-u^2/(2\sigma^2)}\mathcal N(u;r_q,\Sigma_{qq})\,\mathrm du
=\exp\!\left[-\frac12\sum_{q=1}^{d_a}
 \left(\log\!\left(1+\frac{\Sigma_{qq}}{\sigma^2}\right)
 +\frac{r_q^2}{\sigma^2+\Sigma_{qq}}\right)\right].
\end{equation}

Recall from the proof of Theorem~\ref{theorem:one-data-pair-estimator} (Appendix~\ref{app:theorem:one-data-pair-estimator})
that $m_\theta(s)=\mu_k(\pi_\theta(\cdot\mid s))$ is the learner's kernel
mean embedding. With $p_i$ denoting the data action distribution at $s_i$
and $\Delta p=p_1-p_0$ as in Eq.~\eqref{eq:data-signed-change},
the BCS objective in Eq.~\eqref{eq:jvp-loss} is
\[
\mathcal L_k^{1\mathrm{st}}
=
\left\|
\operatorname{JVP}(m_\theta;\,s_0,\delta s)
-
\mu_k(\Delta p)
\right\|_{\mathcal H_k}^{2}.
\]
Following the derivation in Appendix~\ref{app:first-order-supervision},
we need the state derivatives of two kernel expectations to estimate
this objective.
By the reproducing property and
Eq.~\eqref{eq:gaussian-rbf-integral}, both admit closed-form expressions
\begin{equation}
\begin{aligned}
m_\theta(s)(a_i)
&=\bar k_\sigma\bigl(a_i-\bar a_\theta(s),\Sigma_\theta(s)\bigr),
\qquad i=0,1,\\
\langle m_\theta(s),m_\theta(s')\rangle_{\mathcal H_{k_\sigma}}
&=\bar k_\sigma\bigl(\bar a_\theta(s)-\bar a_\theta(s'),
\Sigma_\theta(s)+\Sigma_\theta(s')\bigr).
\end{aligned}
\end{equation}
For each data pair, Algorithm~\ref{alg:gaussian-closed} evaluates
$\widehat\ell^{1\mathrm{st}}$ in Eq.~\eqref{app:eq:first-order-abstract-estimator}
with $G=G'=\operatorname{JVP}(m_\theta;\,s_0,\delta s)$.

\begingroup
\setboolean{ALC@noend}{false}
\renewcommand{\algorithmicendfor}{\textbf{end}}
\renewcommand{\algorithmiccomment}[1]{\hfill\mbox{\footnotesize\itshape // #1}}
\linespread{1.28}\selectfont

\begin{algorithm}[H]
\caption{Closed-form BCS for Gaussian policies}
\label{alg:gaussian-closed}
\begin{algorithmic}[1]
\REQUIRE $\mathcal D,\pi_\theta,\sigma,T,B,\{\lambda_t\}_{t=1}^T$
\FOR{$t=1$ \textbf{to} $T$}
    \STATE $\mathcal B\gets
    \bigl\{\{(s_i^{(b)},a_i^{(b)})\}_{i=0}^{1}
    \sim\mathcal D\bigr\}_{b=1}^{B}$
    \FOR{$\{(s_i,a_i)\}_{i=0}^{1}\in\mathcal B$}
        \STATE $\delta s\gets s_1-s_0$
        \STATE $C_q\gets\sigma^2+\Sigma_{\theta,qq}(s_0),\quad
        D_q\gets\sigma^2+2\Sigma_{\theta,qq}(s_0)$
        \COMMENT{For all $q=1,\ldots,d_a$}
        \STATE $\begin{aligned}[t]
        \widehat\ell^{1\mathrm{st}}\gets\bar k_\sigma(0,2\Sigma_\theta(s_0))
        &\left[
        \sum_q
        \frac{\operatorname{JVP}(\bar a_{\theta,q};\,s_0,\delta s)^2}{D_q}
        \right.\\
        &\quad\left.{}+\frac14\left(\sum_q
        \frac{\operatorname{JVP}(\Sigma_{\theta,qq};\,s_0,\delta s)}{D_q}
        \right)^2
        +\frac12\sum_q\left(
        \frac{\operatorname{JVP}(\Sigma_{\theta,qq};\,s_0,\delta s)}{D_q}
        \right)^2
        \right]
        \end{aligned}$
        \FOR{$i=0$ \textbf{to} $1$}
            \STATE $r\gets a_i-\bar a_\theta(s_0)$
            \STATE $\displaystyle
            \widehat\ell^{1\mathrm{st}}\gets\widehat\ell^{1\mathrm{st}}
            +2(-1)^i\bar k_\sigma(r,\Sigma_\theta(s_0))
            \sum_q\left[
            \frac{r_q\,\operatorname{JVP}(\bar a_{\theta,q};\,s_0,\delta s)}{C_q}
            +\frac{\operatorname{JVP}(\Sigma_{\theta,qq};\,s_0,\delta s)}{2}
            \left(\frac{r_q^2}{C_q^2}-\frac1{C_q}\right)
            \right]$
        \ENDFOR
    \ENDFOR
    \STATE $\displaystyle
    \widehat{\mathcal L}_k^{1\mathrm{st}}\gets
    \frac1B\sum_{\{(s_i,a_i)\}_{i=0}^1\in\mathcal B}\widehat\ell^{1\mathrm{st}}$
    \STATE $\mathcal L_0\gets
    \textsc{BC}(\pi_\theta,\mathcal B)$
    \STATE $\mathcal L\gets
    \mathcal L_0+\lambda_t\widehat{\mathcal L}_k^{1\mathrm{st}}$
    \STATE $\theta\gets
    \textsc{Update}(\theta,\nabla_\theta\mathcal L)$
\ENDFOR
\item[] \textbf{return} $\pi_\theta$
\end{algorithmic}
\end{algorithm}
\endgroup

\paragraph{Multi-bandwidth RBF.}
Although the Gaussian RBF kernel yields a closed-form BCS estimator for
Gaussian policies, its sensitivity to the distance between actions peaks
at a single scale, $\|x-y\|=\sigma$.
Combining RBF kernels with different bandwidths preserves the closed
form and allows us to approximate a broader class of radial kernels.
For instance, we approximate the energy kernel for signed measures of
zero total mass by a weighted sum over bandwidths,
\begin{equation}
\label{eq:energy-rbf}
 -\|x-y\|=\sqrt{\frac{2}{\pi}}\int_0^\infty
 \bigl(k_\sigma(x,y)-1\bigr)\,\mathrm d\sigma
 \approx\sum_l c_l\bigl(k_{\sigma_l}(x,y)-1\bigr).
\end{equation}
Here $c_l$ is the quadrature weight associated with bandwidth $\sigma_l$.
The constant terms integrate to zero against either signed measure,
so we use $k=\sum_l c_l k_{\sigma_l}$ in Eq.~\eqref{eq:jvp-loss}.
To distinguish bandwidths, we write $\widehat\ell^{1\mathrm{st}}(k_{\sigma_l})$
for the per-sample estimate from Algorithm~\ref{alg:gaussian-closed} at bandwidth $\sigma_l$.
By linearity in $k$, Algorithm~\ref{alg:gaussian-multi} computes
$\widehat\ell^{1\mathrm{st}}=\sum_l c_l\,\widehat\ell^{1\mathrm{st}}(k_{\sigma_l})$.
We compute the JVPs of the policy mean and variance once per state pair
and reuse them across bandwidths. As noted above, this RBF approximation extends to other radial kernels with similar integral representations, from which we can compute the coefficients $c_l$ by quadrature.

\begingroup
\setboolean{ALC@noend}{false}
\renewcommand{\algorithmicendfor}{\textbf{end}}
\renewcommand{\algorithmiccomment}[1]{\hfill\mbox{\footnotesize\itshape // #1}}
\linespread{1.28}\selectfont

\begin{algorithm}[H]
\caption{Closed-form BCS for Gaussian policies with a multi-bandwidth RBF kernel}
\label{alg:gaussian-multi}
\begin{algorithmic}[1]
\REQUIRE $\mathcal D,\pi_\theta,\{(\sigma_l,c_l)\}_{l=1}^L,T,B,\{\lambda_t\}_{t=1}^T$
\FOR{$t=1$ \textbf{to} $T$}
    \STATE $\mathcal B\gets
    \bigl\{\{(s_i^{(b)},a_i^{(b)})\}_{i=0}^{1}
    \sim\mathcal D\bigr\}_{b=1}^{B}$
    \FOR{$\{(s_i,a_i)\}_{i=0}^{1}\in\mathcal B$}
        \STATE $\delta s\gets s_1-s_0$
        \STATE Compute $\operatorname{JVP}(\bar a_{\theta,q};\,s_0,\delta s)$ and
        $\operatorname{JVP}(\Sigma_{\theta,qq};\,s_0,\delta s)$ for all $q$
        \COMMENT{Reuse across bandwidths}
        \FOR{$l=1$ \textbf{to} $L$}
            \STATE Compute $\widehat\ell^{1\mathrm{st}}(k_{\sigma_l})$ using lines~5--10 of
            Algorithm~\ref{alg:gaussian-closed} with $\sigma=\sigma_l$
        \ENDFOR
        \STATE $\widehat\ell^{1\mathrm{st}}\gets
        \sum_{l=1}^L c_l\,\widehat\ell^{1\mathrm{st}}(k_{\sigma_l})$
    \ENDFOR
    \STATE $\displaystyle
    \widehat{\mathcal L}_k^{1\mathrm{st}}\gets
    \frac1B\sum_{\{(s_i,a_i)\}_{i=0}^1\in\mathcal B}
    \widehat\ell^{1\mathrm{st}}$
    \STATE $\mathcal L_0\gets
    \textsc{BC}(\pi_\theta,\mathcal B)$
    \STATE $\mathcal L\gets
    \mathcal L_0+\lambda_t\widehat{\mathcal L}_k^{1\mathrm{st}}$
    \STATE $\theta\gets
    \textsc{Update}(\theta,\nabla_\theta\mathcal L)$
\ENDFOR
\item[] \textbf{return} $\pi_\theta$
\end{algorithmic}
\end{algorithm}
\endgroup

\paragraph{BCS for flow policies.}
Recall from the proof of Theorem~\ref{theorem: jvp objective exists one sample estimator} (Appendix~\ref{app:theorem:jvp-objective-exists-one-sample-estimator})
that $y(u)$ denotes the action at flow time $u\in[0,1]$.
Given a state $s$, the policy maps Gaussian noise $\xi$ to the terminal
action $y(1)$ by integrating the learned velocity field $v_\theta$.
\[
 y(0)=\xi\sim\mathcal N(0,I),\qquad
 \frac{\mathrm dy(u)}{\mathrm du}=v_\theta(y(u),u,s),\qquad
 a_\theta(s,\xi)=y(1)\sim\pi_\theta(\cdot\mid s).
\]
We use the reparameterization estimator
$\widehat{\ell}^{1\mathrm{st}}_{\mathrm{path}}$ from
Appendix~\ref{app:first-order-supervision}.
For each data sample, Algorithm~\ref{alg:bcs-reparam} (lines~8--9)
computes $\widehat\ell_M^{1\mathrm{st}}$ from the $M$ sampled actions and their state JVPs.
Since both depend on all $N$
flow steps, direct reverse-mode differentiation of $\widehat\ell_M^{1\mathrm{st}}$
requires backpropagation through time (BPTT).
We use the discrete adjoint method~\cite{chen2018neural} to compute the parameter
gradient in one backward pass.
\par\filbreak
On the grid $u_n=n/N$, let $y(u_n)$ be the Euler approximation
and $F_n(a,s)$ the step from $u_n$ to $u_{n+1}$ for $0\le n<N$.
Holding each draw $\xi_j\sim\mathcal N(0,I)$ fixed, we differentiate
at $s_0$ along $\delta s$ to obtain
\begin{equation}
\label{eq:flow-euler-bcs}
\begin{aligned}
 y(u_{n+1})
 &=F_n(y(u_n),s_0)
 =y(u_n)+\tfrac1N v_\theta(y(u_n),u_n,s_0),
 & y(0)&=\xi_j,\\
 \operatorname{JVP}(y(u_{n+1});\,s_0,\delta s)
 &=\operatorname{JVP}\!\left(F_n;\,(y(u_n),s_0),
   \bigl(\operatorname{JVP}(y(u_n);\,s_0,\delta s),\delta s\bigr)\right),
 &\operatorname{JVP}(y(0);\,s_0,\delta s)&=0.
\end{aligned}
\end{equation}
Here $y(u_n)$ is a function of the state for fixed $\xi_j$.
At $u_N=1$, we obtain
$a_0^{(j)}(\theta)=a_\theta(s_0,\xi_j)$ and its state JVP
$\operatorname{JVP}(a_\theta(\cdot,\xi_j);\,s_0,\delta s)$.

Let $X_n$ collect the action and its JVP at step $n$ for all $M$ draws.
Since $\widehat\ell_M^{1\mathrm{st}}$ depends on $\theta$ only through $X_N$, we
propagate the adjoint $\alpha_n=\nabla_{X_n}\widehat\ell_M^{1\mathrm{st}}$ backward for
$n=N-1,\ldots,0$ and accumulate the parameter gradient,
\[
 \alpha_N=\nabla_{X_N}\widehat\ell_M^{1\mathrm{st}},\qquad
 \alpha_n=(\nabla_{X_n}X_{n+1})\alpha_{n+1},\qquad
 \nabla_\theta\widehat\ell_M^{1\mathrm{st}}=
 \sum_{n=0}^{N-1}(\nabla_\theta X_{n+1})\alpha_{n+1}.
\]
Here $\nabla_{X_n}X_{n+1}$ is the transposed Jacobian of the full step
in Eq.~\eqref{eq:flow-euler-bcs}. We evaluate $\nabla_\theta X_{n+1}$ at fixed $X_n$.

\begingroup
\setboolean{ALC@noend}{false}
\renewcommand{\algorithmicendfor}{\textbf{end}}
\renewcommand{\algorithmicendif}{\textbf{end}}
\normalsize\linespread{1.12}\selectfont
\begin{algorithm}[H]
\caption{BCS for flow policies via sample JVPs}
\label{alg:flow-sample-jvp}
\begin{algorithmic}[1]
\REQUIRE $\mathcal D,\pi_\theta,v_\theta,k,T,B,\{\lambda_t\}_{t=1}^T,N\geq1,M\geq2$
\FOR{$t=1,\ldots,T$}
    \STATE Sample $B$ pairs $\{(s_i,a_i)\}_{i=0}^1$ from $\mathcal D$ and set $\delta s\gets s_1-s_0$ for each pair
    \STATE For each $(s,a)$ in the behavior cloning minibatch, draw $u\sim\mathcal U[0,1]$ and $\xi\sim\mathcal N(0,I)$ independently
    \STATE $\mathcal L_0\gets\mathbb E\big[\|v_\theta((1-u)\xi+ua,u,s)-(a-\xi)\|^2\big]$
    \STATE $g^{0\mathrm{th}}\gets\nabla_\theta\mathcal L_0$
    \FOR{$j=1,\ldots,M$ in parallel}
        \STATE Draw $\xi_j\sim\mathcal N(0,I)$ independently and set $y(0)\gets\xi_j$
        \STATE $\operatorname{JVP}(y(0);\,s_0,\delta s)\gets0$
        \FOR{$n=0,\ldots,N-1$}
            \STATE $y(u_{n+1})\gets y(u_n)+\frac1N v_\theta(y(u_n),u_n,s_0)$
            \STATE $\operatorname{JVP}(y(u_{n+1});\,s_0,\delta s)\gets
            \operatorname{JVP}\!\left(F_n;\,(y(u_n),s_0),
            \bigl(\operatorname{JVP}(y(u_n);\,s_0,\delta s),\delta s\bigr)\right)$
        \ENDFOR
        \STATE $a_0^{(j)}(\theta)\gets y(1),\qquad
        \operatorname{JVP}(a_\theta(\cdot,\xi_j);\,s_0,\delta s)\gets
        \operatorname{JVP}(y(1);\,s_0,\delta s)$
    \ENDFOR
    \STATE Compute $\widehat\ell_M^{1\mathrm{st}}$ using lines~8--9 of Algorithm~\ref{alg:bcs-reparam}
    with the sampled actions and their state JVPs
    \STATE $\alpha_N\gets\nabla_{X_N}\widehat\ell_M^{1\mathrm{st}}$
    \FOR{$n=N-1,\ldots,0$}
        \STATE Compute $(\nabla_\theta X_{n+1})\alpha_{n+1}$ holding $X_n$ fixed
        \STATE $\alpha_n\gets(\nabla_{X_n}X_{n+1})\alpha_{n+1}$
    \ENDFOR
    \STATE $\displaystyle g^{1\mathrm{st}}\gets
    \mathbb E\!\left[\sum_{n=0}^{N-1}(\nabla_\theta X_{n+1})\alpha_{n+1}\right]$
    \STATE $\theta\gets\textsc{Update}(\theta,g^{0\mathrm{th}}+\lambda_t g^{1\mathrm{st}})$
\ENDFOR
\item[] \textbf{return} $\pi_\theta$
\end{algorithmic}
\end{algorithm}
\endgroup

\par\filbreak
For the log-probability estimator
$\widehat\ell_{\mathrm{score}}^{1\mathrm{st}}$
in Appendix~\ref{app:first-order-supervision}, we evaluate the directional state score
$\ell_\theta(a)$
at each sampled action $a_0^{(j)}(\theta)$, holding $a$ fixed
when differentiating with respect to $s$.
Let $\pi_{\theta,n}(\cdot\mid s)$ denote the density of
$y(u_n)$ before clipping. At step $n$, we write
\[
 \ell_{\theta,n}(a):=
 \operatorname{JVP}\bigl(\log\pi_{\theta,n}(a\mid\cdot);\,s_0,\delta s\bigr).
\]
Assuming that each Euler step $F_n(\cdot,s)$ in
Eq.~\eqref{eq:flow-euler-bcs} is a diffeomorphism,
the change-of-variables formula gives
\begin{equation}
\label{eq:flow-logprob-bcs}
 \log\pi_{\theta,n+1}(F_n(a,s)\mid s)
 =\log\pi_{\theta,n}(a\mid s)
 -\log|\det\nabla_a F_n(a,s)|.
\end{equation}
Since $F_n(a,s)$ depends on $s$, we also need the action score
$q_n=\left.\nabla_a\log\pi_{\theta,n}(a\mid s_0)\right|_{a=y(u_n)}$.
Differentiating Eq.~\eqref{eq:flow-logprob-bcs} with respect
to $a$ and $s$ gives the corresponding updates.
Algorithm~\ref{alg:flow-logprob-jvp} uses the same adjoint
recursion as above, with $X_n$ now collecting $y(u_n)$,
$q_n$, and the log-probability JVP for all $M$ draws.

\begingroup
\setboolean{ALC@noend}{false}
\renewcommand{\algorithmicendfor}{\textbf{end}}
\renewcommand{\algorithmicendif}{\textbf{end}}
\normalsize\linespread{1.12}\selectfont
\begin{algorithm}[H]
\caption{BCS for flow policies via log-probability JVPs}
\label{alg:flow-logprob-jvp}
\begin{algorithmic}[1]
\REQUIRE $\mathcal D,\pi_\theta,v_\theta,k,T,B,\{\lambda_t\}_{t=1}^T,N\geq1,M\geq2$
\FOR{$t=1,\ldots,T$}
    \STATE Sample $B$ pairs $\{(s_i,a_i)\}_{i=0}^1$ from $\mathcal D$ and set $\delta s\gets s_1-s_0$ for each pair
    \STATE For each $(s,a)$ in the behavior cloning minibatch, draw $u\sim\mathcal U[0,1]$ and $\xi\sim\mathcal N(0,I)$ independently
    \STATE $\mathcal L_0\gets\mathbb E\big[\|v_\theta((1-u)\xi+ua,u,s)-(a-\xi)\|^2\big]$
    \STATE $g^{0\mathrm{th}}\gets\nabla_\theta\mathcal L_0$
    \FOR{$j=1,\ldots,M$ in parallel}
        \STATE Draw $\xi_j\sim\mathcal N(0,I)$ independently and set $y(0)\gets\xi_j$
        \STATE $q_0\gets-\xi_j,\qquad \ell_{\theta,0}(y(0))\gets0$
        \FOR{$n=0,\ldots,N-1$}
            \STATE $y(u_{n+1})\gets y(u_n)+\frac1N v_\theta(y(u_n),u_n,s_0)$
            \STATE Solve $(\nabla_a F_n)q_{n+1}=q_n-\nabla_a\log|\det\nabla_a F_n|$ for $q_{n+1}$
            \STATE $\begin{aligned}[t]
            \ell_{\theta,n+1}(y(u_{n+1}))&\gets
            \ell_{\theta,n}(y(u_n))
            -\operatorname{JVP}\bigl(\log|\det\nabla_a F_n(y(u_n),\cdot)|;\,s_0,\delta s\bigr)\\
            &\quad{}-q_{n+1}^{\top}\operatorname{JVP}\bigl(F_n(y(u_n),\cdot);\,s_0,\delta s\bigr)
            \end{aligned}$
        \ENDFOR
        \STATE $a_0^{(j)}(\theta)\gets y(1),\qquad
        \ell_\theta(a_0^{(j)}(\theta))\gets\ell_{\theta,N}(y(1))$
    \ENDFOR
    \STATE Compute $\widehat\ell_M^{1\mathrm{st}}$ using lines~9--10 of Algorithm~\ref{alg:bcs-logprob}
    with the sampled actions and their log-probability JVPs
    \STATE $\alpha_N\gets\nabla_{X_N}\widehat\ell_M^{1\mathrm{st}}$
    \FOR{$n=N-1,\ldots,0$}
        \STATE Compute $(\nabla_\theta X_{n+1})\alpha_{n+1}$ holding $X_n$ fixed
        \STATE $\alpha_n\gets(\nabla_{X_n}X_{n+1})\alpha_{n+1}$
    \ENDFOR
    \STATE $\displaystyle g^{1\mathrm{st}}\gets
    \mathbb E\!\left[\sum_{n=0}^{N-1}(\nabla_\theta X_{n+1})\alpha_{n+1}\right]$
    \STATE $\theta\gets\textsc{Update}(\theta,g^{0\mathrm{th}}+\lambda_t g^{1\mathrm{st}})$
\ENDFOR
\item[] \textbf{return} $\pi_\theta$
\end{algorithmic}
\end{algorithm}
\endgroup

\paragraph{Weighted regression in offline RL.}
For IQL and FIQL, we exponentiate the advantage computed from the two
action-value estimates $Q_1,Q_2$ and the state-value estimate $V$.
With inverse temperature $\beta>0$ and cap $w_{\max}>0$, this gives
\begin{equation}
\label{eq:rl-advantage-bcs}
 w(s,a)=\min\!\left\{
 \exp\!\left(\beta\left[\min_{j\in\{1,2\}} Q_j(s,a)-V(s)\right]\right),
 w_{\max}\right\}.
\end{equation}
The baseline uses all records. As in the proof of
Theorem~\ref{theorem:one-data-pair-estimator} (Appendix~\ref{app:theorem:one-data-pair-estimator}), $\rho$ is the state-pair
marginal of $\mathcal D$. Following Theorem~\ref{app:theorem:rl-product-reweighting},
we write $w_i(a)=w(s_i,a)$ for $i=0,1$ and $W=w_0(A_0)w_1(A_1)$.
The actor objective is
\[
 \mathcal L_0+\lambda_t\,
 \mathbb E_{(s_0,s_1)\sim\rho}\!\left[
 \mathbb E\!\left[
 W\,\widehat\ell^{1\mathrm{st}}
 \,\middle|\,s_0,s_1\right]\right].
\]
\par\filbreak
Recall from Eq.~\eqref{app:eq:rl-weighted-policy} that the reweighted policy at $s_i$ is
$p_i^*(\mathrm da)=w_i(a)p_i(\mathrm da)/Z_i$,
where $Z_i=\mathbb E_{A_i\sim p_i}[w_i(A_i)]$.
Write
$\Delta p^*=p_1^*-p_0^*$ and assume
$(A_0,A_1)\mid s_0,s_1\sim p_0\otimes p_1$.
With conditionally independent learner draws, the first-order
counterpart of Eq.~\eqref{app:eq:rl-conditional-identity} is
\begin{equation}
\label{eq:rl-first-order-bcs}
\begin{aligned}
 &\mathbb E\!\left[
 W\,\widehat\ell^{1\mathrm{st}}
 \,\middle|\,s_0,s_1\right]\\
 &\quad=Z_0Z_1\left(
 \left\|\operatorname{JVP}(m_\theta;\,s_0,\delta s)
       -\mu_k(\Delta p^*)\right\|_{\mathcal H_k}^2
 -\|\mu_k(\Delta p^*)\|_{\mathcal H_k}^2
 \right).
\end{aligned}
\end{equation}
The last term is independent of $\theta$ during the actor update.
We hold the weights fixed and average the weighted loss over consecutive
observations from the same trajectory. This requires neither $Z_0$ nor $Z_1$.
Critic learning is unchanged.

\begingroup
\setboolean{ALC@noend}{false}
\renewcommand{\algorithmicendfor}{\textbf{end}}
\renewcommand{\algorithmicendif}{\textbf{end}}
\normalsize\linespread{1.04}\selectfont
\begin{algorithm}[H]
\caption{BCS for weighted regression in offline RL}
\label{alg:rl-weighted-bcs}
\begin{algorithmic}[1]
\REQUIRE Offline trajectories, $\pi_\theta,Q_1,Q_2,V,\beta,w_{\max},k,T,B,\{\lambda_t\}_{t=1}^T$
and, for flow policies, $v_\theta,N\geq1,M\geq2$
\FOR{$t=1,\ldots,T$}
    \STATE Sample a minibatch $\mathcal B$ of $B$ records $(s_0,a_0)$ from the offline trajectories
    \STATE $w_0(a_0)\gets\operatorname{stopgrad}\!\left[w(s_0,a_0)\right]$ using Eq.~\eqref{eq:rl-advantage-bcs}
    \IF{IQL}
        \STATE $\mathcal L_0\gets-\mathbb E[w_0(a_0)\log\pi_\theta(a_0\mid s_0)]$
    \ENDIF
    \IF{FIQL}
        \STATE Draw $u\sim\mathcal U[0,1]$ and $\xi\sim\mathcal N(0,I)$ independently for each record
        \STATE $\mathcal L_0\gets\mathbb E\!\left[w_0(a_0)
        \big\|v_\theta((1-u)\xi+ua_0,u,s_0)-(a_0-\xi)\big\|^2\right]$
    \ENDIF
    \STATE $\mathcal L\gets\mathcal L_0$
    \STATE Pair each record in $\mathcal B$ with its immediate successor in the same trajectory, if present, to form $\mathcal B_{\mathrm{pair}}$
    \IF{$\mathcal B_{\mathrm{pair}}\ne\varnothing$}
        \STATE Set $\delta s\gets s_1-s_0$ for each $\{(s_i,a_i)\}_{i=0}^1\in\mathcal B_{\mathrm{pair}}$
        \STATE $w_1(a_1)\gets\operatorname{stopgrad}\!\left[w(s_1,a_1)\right]$ using Eq.~\eqref{eq:rl-advantage-bcs}
        \STATE $W\gets w_0(a_0)w_1(a_1)$
        \IF{IQL}
            \STATE Compute $\widehat\ell^{1\mathrm{st}}$ using lines~5--10 of Algorithm~\ref{alg:gaussian-closed}
            or lines~5--9 of Algorithm~\ref{alg:gaussian-multi}
            \STATE $\mathcal L\gets\mathcal L_0+\lambda_t\,
            \mathbb E_{\mathcal B_{\mathrm{pair}}}\!\left[W\,\widehat\ell^{1\mathrm{st}}\right]$
        \ENDIF
        \IF{FIQL}
            \STATE Compute $\widehat\ell_M^{1\mathrm{st}}$
            using lines~6--15 of Algorithm~\ref{alg:flow-sample-jvp} or lines~6--16 of Algorithm~\ref{alg:flow-logprob-jvp}
            \STATE $\mathcal L\gets\mathcal L_0+\lambda_t\,
            \mathbb E_{\mathcal B_{\mathrm{pair}}}\!\left[W\,\widehat\ell_M^{1\mathrm{st}}\right]$
        \ENDIF
    \ENDIF
    \STATE $\theta\gets\textsc{Update}(\theta,\nabla_\theta\mathcal L)$
\ENDFOR
\item[] \textbf{return} $\pi_\theta$
\end{algorithmic}
\end{algorithm}
\endgroup

\par\filbreak

\subsection{Pratical design}
\label{app:implementation-tricks}
\paragraph{Auto-scaling.}
The relative magnitudes of the zeroth-order and BCS gradients can vary
across minibatches. With a fixed weight, BCS can dominate some updates
and contribute little to others. At step $t$, we compute the zeroth-order
actor gradient $g_0$ and the BCS actor gradient $g_1$ on the same minibatch
before scaling, as in Appendix~\ref{app:gradient_details}.
For $g_1\ne 0$ and target norm ratio $\eta$, we set
\begin{equation}
\label{eq:bcs-auto-scaling}
 \lambda_t=\eta\,\frac{\|g_0\|_2}{\|g_1\|_2},
 \qquad
 \nabla_\theta\mathcal L=g_0+\lambda_t g_1 .
\end{equation}

\paragraph{Intermediate states.}
The first-order approximation in Eq.~\eqref{eq:jvp-approx} can be
inaccurate when the target embedding varies highly nonlinearly between $s_0$ and $s_1$.
Let $s(u)=s_0+u\delta s$ for $u\in[0,1]$.
Under the Lipschitz condition in Eq.~\eqref{app:eq:target-lipschitz-derivative},
the argument in the proof of Theorem~\ref{theorem: jvp objective exists one sample estimator} (Appendix~\ref{app:theorem:jvp-objective-exists-one-sample-estimator})
gives
\begin{equation}
\label{eq:bcs-intermediate-bound}
 \left\|\mu_k(\Delta p)-\nabla_s m(s(u))^\top\delta s\right\|_{\mathcal H_k}
 \leq L_m\|\delta s\|^2\int_0^1 |v-u|\,\mathrm dv
 =\frac{L_m}{2}\bigl(u^2+(1-u)^2\bigr)\|\delta s\|^2 .
\end{equation}
Averaging this bound over $U\sim\mathcal U[0,1]$ reduces the coefficient
of $\|\delta s\|^2$ from $L_m/2$ at $s_0$ to $L_m/3$.

This tighter bound suggests that the same finite difference
$\mu_k(\Delta p)=m(s_1)-m(s_0)$ may approximate the directional
derivative of $m$ more accurately at intermediate states than at $s_0$.
This motivates us to use the same finite difference to supervise
the learner's JVP at multiple states along the segment.

In practice, we retain the original supervision at $s_0$ and
add supervision at a uniformly sampled intermediate state $s(U)$,
where $U\sim\mathcal U[0,1]$.
Both states share the same behavioral change target
$\mu_k(\Delta p)$ and direction $\delta s$.
Accordingly, we modify Eq.~\eqref{eq:jvp-loss} as follows,
\begin{equation}
\label{eq:bcs-intermediate-loss}
\begin{aligned}
\mathcal L_k^{1\mathrm{st}}
&=\frac12
\left\|
\operatorname{JVP}(m_\theta;\,s_0,\delta s)
-\mu_k(\Delta p)
\right\|_{\mathcal H_k}^2\\
&\quad+\frac12\mathbb E_U\!\left[
\left\|
\operatorname{JVP}(m_\theta;\,s(U),\delta s)
-\mu_k(\Delta p)
\right\|_{\mathcal H_k}^2
\right].
\end{aligned}
\end{equation}
We sample one $U$ for each observed state pair during training.
In Algorithms~\ref{alg:flow-sample-jvp}--\ref{alg:flow-logprob-jvp},
we share $U$ across draws and reuse each independent noise sample
$\xi_j$ at $s_0$ and $s(U)$.

%% file: App-Experimental_detail.tex
\begingroup
\renewcommand{\topfraction}{0.90}
\renewcommand{\textfraction}{0.08}
\setlength{\textfloatsep}{16pt plus 2pt minus 2pt}
\raggedbottom

\section{Experimental Details}
\label{app:Experimental Details}
In this section, we provide additional details on the benchmark settings,
policy architectures, and training and evaluation protocols used in our
experiments.

\subsection{Benchmark and Evaluation Protocols}
\label{app:benchmark}
\paragraph{D4RL.}
We use the expert, medium, medium-expert, and medium-replay v2 datasets
for HalfCheetah, Hopper, and Walker2d~\citep{fu2020d4rl}.
Following \citet{cheng2026higherorder}, we sample complete trajectories
totaling approximately $10{,}000$ transitions from each of the 12 datasets.
We train each policy for $500{,}000$ updates in imitation learning (IL)
and $1{,}000{,}000$ updates in offline reinforcement learning (RL).
We report normalized return at the final policy update, averaged over
50 evaluation episodes for IL and 50 for offline RL.

\paragraph{OGBench.}
We use the reward-based single-task setting with state observations
and the full official training datasets~\citep{park2025ogbench}.
We evaluate 35 tasks, five in each of seven environments.
For each task, we train a separate offline RL policy for $1{,}000{,}000$
updates and report its final success rate over 50 evaluation episodes.

\paragraph{LIBERO.}
We evaluate on four suites of LIBERO~\citep{liu2023libero},
namely Spatial, Object, Goal, and Long (LIBERO-10).
Following the joint training protocol in LeRobot~\citep{cadene2024lerobot},
we pool demonstrations from all ten tasks within each suite
and train a separate language-conditioned policy per suite
for $20{,}000$ updates.
We evaluate the final checkpoint over 50 episodes per task
for each of three training seeds and report mean success rates
for each suite and across all 40 tasks.

\subsection{Methods and Hyperparameters}
\label{app:architectures}

\paragraph{Gaussian BC and Flow BC.}
On D4RL, both IL policies use an MLP with four hidden layers of
512 units each and GELU activations.
We train both policies with Adam at a learning rate of $3\times10^{-4}$
and a batch size of 256.
For Gaussian BC~\citep{cheng2026higherorder}, we fit a diagonal
Gaussian policy by maximum likelihood.
Two linear heads map the state features to the mean and log standard
deviation of each action dimension.
For Flow BC (FBC)~\cite{Park2025FlowQ, cheng2026higherorder}, the network predicts a
velocity given the state, the interpolated action, and the flow time.
We train it by conditional flow matching along straight paths from
standard Gaussian noise to dataset actions.
At evaluation, we integrate the learned velocity field using ten
Euler steps per action.

\paragraph{IQL.}
We use implicit Q-learning (IQL)~\citep{iql} with the network sizes
and optimizer settings of \citet{cheng2026higherorder}.
The diagonal Gaussian actor, the two action-value networks $Q_1$ and
$Q_2$, and the state-value network $V$ each have four hidden layers of
256 units.
We train them jointly, fitting $V$ by expectile regression and the
actor by advantage-weighted maximum likelihood.
On D4RL, we use an expectile of $0.7$, a discount factor of $0.99$,
and an inverse temperature of $3$ for the advantage weights.
On OGBench, we use an expectile of $0.9$.
The discount factor is $0.995$ for AntMaze Giant and both HumanoidMaze
environments and $0.99$ elsewhere.
The inverse temperature is $3$ for Puzzle $4\times4$ and $10$ elsewhere.

\paragraph{FIQL.}
FIQL combines IQL value learning with the advantage-weighted flow
matching objective of the FAWAC baseline in \citet{Park2025FlowQ}.
We adopt a two-stage training protocol to facilitate a fair comparison
of policy learning under a fixed and informative critic.
We first train $Q_1$, $Q_2$, and $V$ jointly with a policy for
$1{,}000{,}000$ updates.

On OGBench and D4RL, we evaluate the first-stage flow actor over 50 episodes
every $100{,}000$ updates and retain the value networks from the
checkpoint with the highest success rate.
For FIQL and all its variants, we then freeze the value networks and
train a new flow actor from scratch for $1{,}000{,}000$ updates.
Keeping the advantage weights fixed helps isolate the effect of BCS
on policy extraction from suboptimal data.
The flow actor and all three value networks each have four hidden
layers of 512 units on D4RL and three hidden layers of 512 units on
OGBench.
The expectile, discount factor, and inverse temperature are
$(0.7, 0.99, 3)$ on D4RL and $(0.9, 0.99, 10)$ on OGBench.
We generate each action from Gaussian noise using ten Euler steps.
For both IQL and FIQL, we use Adam with a learning rate of
$3\times10^{-4}$ and a batch size of 256.

\paragraph{GMM.}
We adapt the LIBERO BC-RNN policy~\citep{liu2023libero} to LeRobot
observations.
Separate ResNet-18 encoders process $128\times128$ images from the
external and wrist cameras.
A two-layer LSTM with $1{,}024$ hidden units per layer combines the
visual features, a fixed BERT embedding of the task instruction, and
an eight-dimensional vector containing the end-effector pose and
gripper joint positions.
The action head predicts a five-component Gaussian mixture model (GMM)
with diagonal covariances over seven-dimensional actions.
We minimize the negative log-likelihood of the demonstrated actions
using AdamW with weight decay $10^{-4}$ and batches of 32 ten-frame
sequences.
The learning rate increases to $10^{-4}$ over the first $1{,}000$
updates and then follows a cosine schedule to zero.
At evaluation, we carry the LSTM state across steps within each
episode and sample one action per step from the mixture.

\setlength{\parfillskip}{0pt plus 0.78\linewidth}
\hyphenpenalty=500
\subsection{Implementation Details}

\paragraph{+BCS.}
In IL, we augment the original imitation loss $\mathcal L_0$
with the BCS objective in Eq.~\eqref{eq:jvp-loss},
\[
\mathcal L
=
\mathcal L_0
+\lambda_t\widehat{\mathcal L}_k^{1\mathrm{st}}.
\]
Recall that $\widehat{\mathcal L}_k^{1\mathrm{st}}$ denotes
the minibatch average of the one-sample estimator
$\widehat\ell^{1\mathrm{st}}$ defined in
Eq.~\eqref{app:eq:first-order-abstract-estimator}.

In offline RL, $\mathcal L_0$ denotes the advantage-weighted
actor loss of IQL or FIQL.
When $(A_0,A_1)\mid s_0,s_1\sim p_0\otimes p_1$,
Theorem~\ref{app:theorem:rl-product-reweighting} establishes the
product reweighting rule
$\widehat{\mathcal L}_k^{\mathrm{RL}}=W\widehat{\mathcal L}_k$,
where $W=w_0(A_0)w_1(A_1)$.
Algorithm~\ref{alg:rl-weighted-bcs} further provides the first-order
instantiation of this rule for BCS.
We denote the per-pair first-order estimator after reweighting by
$W\,\widehat\ell^{1\mathrm{st}}$.
Using the advantage weights defined in Eq.~\eqref{eq:rl-advantage-bcs},
we optimize the following actor objective,
\[
\mathcal L
=
\mathcal L_0
+\lambda_t\,\mathbb E_{\mathcal B_{\mathrm{pair}}}
\!\left[W\,\widehat\ell^{1\mathrm{st}}\right],
\]
where $\mathcal B_{\mathrm{pair}}$ is formed by pairing each
sampled state-action record with its immediate successor
in the same trajectory, if present.

For the GMM policy, let $\alpha_j(s)$, $\mu_j(s)$, and
$\Sigma_j(s)=\operatorname{diag}(\sigma_j^2(s))$ denote the mixture
weight, mean, and covariance of the $j$-th Gaussian component,
respectively.
Let $m_j(s)=\mathbb E_{a\sim\mathcal N(\mu_j(s),\Sigma_j(s))}
[k(a,\cdot)]$ denote its kernel mean embedding.
By linearity, the kernel mean embedding of the GMM policy is
$m_\theta(s)=\sum_{j=1}^{5}\alpha_j(s)m_j(s)$.
Following the Taylor expansion in Eq.~\eqref{eq:taylor-exp-b},
the first-order term of the learner's behavioral change is
\[
\begin{aligned}
\nabla_s m_\theta(s_0)^\top\delta s
=\sum_{j=1}^{5}\Big[
&\bigl(\nabla_s\alpha_j(s_0)^\top\delta s\bigr)m_j(s_0)\\
&+\alpha_j(s_0)\nabla_s m_j(s_0)^\top\delta s
\Big].
\end{aligned}
\]
We substitute this expression into Eq.~\eqref{eq:jvp-loss}
to obtain the BCS objective for the GMM policy.
Here, $\delta s$ corresponds to the observed change in
proprioception, with the visual features, instruction embedding,
and incoming LSTM state held fixed.
All kernel expectations are evaluated analytically using
Eq.~\eqref{eq:gaussian-rbf-integral}.

Across our benchmark and toy experiments, we use the closed-form
BCS estimator described in Algorithm~\ref{alg:gaussian-multi}
for Gaussian and GMM policies, with $L=32$ Gaussian RBF kernels
whose bandwidths are logarithmically spaced over $[0.1, 10]$
for Gaussian policies and $[0.02, 1]$ for GMM policies.
For the latter, we additionally scale each quadrature weight
$c_l$ by $\exp(-\epsilon^2/(2\sigma_l^2))$, with $\epsilon=10^{-3}$.
We adopt the auto-scaling rule in Eq.~\eqref{eq:bcs-auto-scaling}
to determine the BCS loss weight $\lambda_t$.
Table~\ref{tab:bcs-auto-scaling} summarizes the corresponding
target gradient norm ratios $\eta$ for D4RL and OGBench.
For the GMM policy, we set $\eta=10\%$ across all four LIBERO suites.
We also adopt the intermediate-state scheme introduced in
Appendix~\ref{app:implementation-tricks}, averaging the losses at
the initial and intermediate states as in
Eq.~\eqref{eq:bcs-intermediate-loss}.

\begin{table}[t]
\centering
\caption{Auto-scaling targets $\eta$ for +BCS on D4RL and OGBench.
For each method, we use the same target across all datasets or tasks
within an environment family. A dash indicates that the method is
not evaluated on that benchmark.}
\label{tab:bcs-auto-scaling}
\small
\setlength{\tabcolsep}{4pt}
\renewcommand{\arraystretch}{1.1}
\begin{tabular*}{\textwidth}{@{\extracolsep{\fill}}llcccc@{}}
\toprule
\textbf{Benchmark} & \textbf{Environment family}
  & \textbf{Gaussian BC} & \textbf{Flow BC}
  & \textbf{IQL} & \textbf{FIQL} \\
\midrule
D4RL & Hopper
  & $10\%$ & $30\%$ & $30\%$ & $30\%$ \\
 & HalfCheetah
  & $10\%$ & $10\%$ & $10\%$ & $50\%$ \\
 & Walker2d
  & $30\%$ & $30\%$ & $80\%$ & $30\%$ \\
\midrule
OGBench & AntMaze (Large, Giant)
  & -- & -- & $80\%$ & $10\%$ \\
 & HumanoidMaze (Medium, Large)
  & -- & -- & $80\%$ & $30\%$ \\
 & Scene (Play)
  & -- & -- & $80\%$ & $100\%$ \\
 & Puzzle ($3\times3$, $4\times4$)
  & -- & -- & $80\%$ & $10\%$ \\
\bottomrule
\end{tabular*}
\end{table}

\paragraph{+HOAS.}
For Gaussian and flow policies on D4RL and OGBench, we follow
\citet{cheng2026higherorder} for the hyperparameters
of first-order action supervision. For FIQL, the baseline and +BCS share the same frozen value networks, while +HOAS uses separately trained value networks with HJB regularization on the Q-functions, following \citet{cheng2026higherorder}.
Since the original paper does not report results on LIBERO, we
instantiate HOAS for the GMM policy by applying the
Ornstein--Uhlenbeck model to each Gaussian component.
Using the same notation and state displacement $\delta s$ as in
\texttt{+BCS}, we set both the time step and the mean reversion
rate to one.
The mean action increment $b_j$ of component $j$ and the resulting
per-pair HOAS loss are given by
\[
\begin{aligned}
b_j
&=\nabla_s\mu_j(s_0)^\top\delta s
+\bigl(\nabla_s\sigma_j(s_0)^\top\delta s-\sigma_j(s_0)\bigr)
\odot\frac{a_0-\mu_j(s_0)}{\sigma_j(s_0)+10^{-8}},\\
\ell_{\mathrm{HOAS}}
&=-\log\sum_{j=1}^{5}\alpha_j(s_0)\,
\mathcal N\!\left(a_1-a_0\mid b_j,2\Sigma_j(s_0)\right).
\end{aligned}
\]
Here, multiplication and division in $b_j$ are elementwise.
We add the resulting negative log-likelihood to the BC loss
with coefficient $1$.

\setlength{\parskip}{4pt}
\setlength{\textfloatsep}{12pt plus 2pt minus 2pt}
\setlength{\abovedisplayskip}{5pt plus 2pt minus 2pt}
\setlength{\belowdisplayskip}{5pt plus 2pt minus 2pt}

\section{Additional In-depth analysis}

\subsection{Empirical Evidence of Orthogonality's Geometric Interpretation}
\label{app: Empirical Evidence of Orthogonality's Geometric Interpretation}
We conduct experiments on D4RL datasets. Since the Gaussian policy is reparameterized as $a_\theta(s) = \mu_\theta(s) + \sigma_\theta(s) \odot \epsilon$, given an action $a$ at state $s$ in the dataset, we evaluate the learner policy, solve for the corresponding noise $\epsilon$, and compute $\nabla_\theta a_\theta(s)$ with $\epsilon$ held fixed. As the action is affine in $\epsilon$ and the zeroth-order objective keeps the learner's output actions close to the dataset actions, the result computed in this way stays close to that induced by whichever action the learner actually samples during training.

For each checkpoint at different training steps, we take a fixed set of $512$ transitions $(s_t, s_{t+1})$ from the training data, set $d = s_{t+1} - s_t$. For each
action dimension in $a_\theta(s_t)$, we compute the parameter gradient $\psi(s_t) = \nabla_\theta
 a_{\theta}(s_t)$ and its directional state derivative $\bigl[\nabla_s\|\psi(s)\|\bigr]_{s=s_t}^{\top}d$.
The radial change energy fraction defined in \ref{prop:gradient-orthogonality}
measures how much of the sensitivity change lies along the sensitivity feature itself;
the remainder is purely tangential. We average over all transition $\times$
dimensions at a checkpoint and report the mean, probing
checkpoints every 25k gradient steps.

\begin{figure}[t]
\centering
\captionsetup{width=0.92\linewidth}
\includegraphics[width=\linewidth]{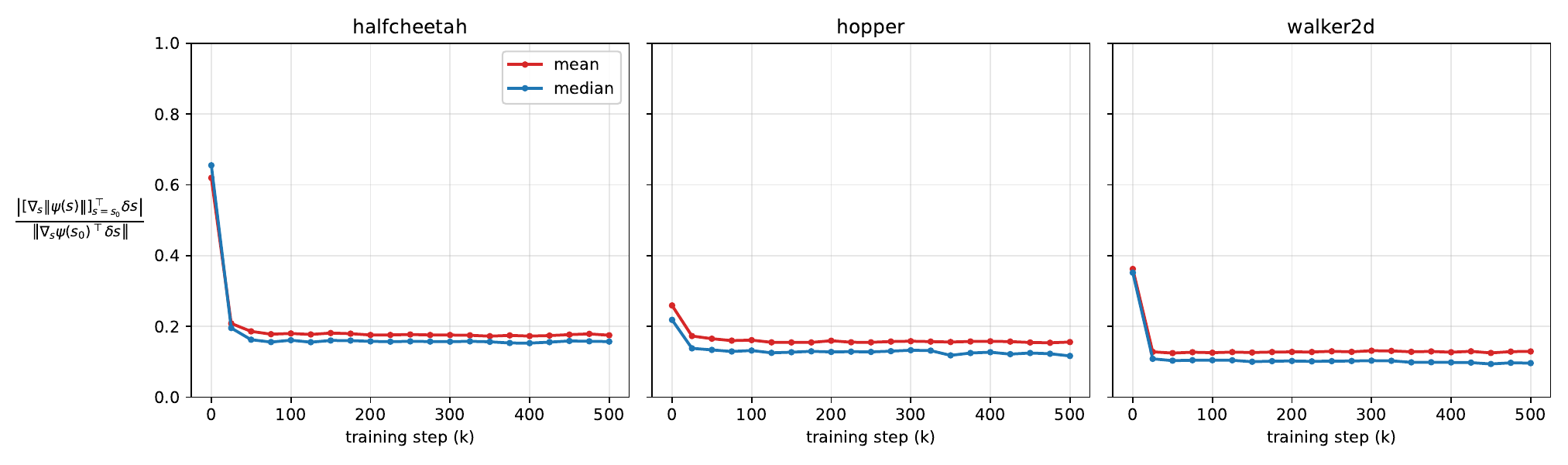}
\caption{Radial energy fraction along training in the three D4RL locomotion environments. In all
cases it collapses within the first 25k gradient steps and then stays on
a low plateau: the parameter sensitivity of the policy changes almost purely
tangentially along expert transitions.}
\label{fig:emperical evidence for orthogonality}
\end{figure}

\subsection{Coupling Invariance}
\label{app:coupling_details}

\paragraph{Data and couplings.}
We ask whether the way expert actions are paired across consecutive
states affects the policy learned at either state. With only one action
per state, it would be difficult to tell whether a poor fit arose from
the coupling or from insufficient data. We therefore draw many actions
at each state so that BC can estimate both the mean and the variance
of the expert distribution. To isolate the effect of coupling, we hold
the states and both sets of actions fixed and vary only the pairing.

\setlength{\parfillskip}{0pt plus 1fil}
We use OGBench PointMaze Medium~\citep{park2025ogbench} because its
two-dimensional action space allows us to visualize the full action
density directly. For the experiment in Figure~\ref{fig:coupling_invariance},
we fix $600$ pairs of consecutive states $(s_0,s_1)$, with no change in local subgoal.
We use $400$ training, $100$ validation, and $100$ test pairs from
disjoint sets of trajectories.
In each repetition, we resample $N=512$ expert actions at each endpoint
of every fixed state pair. This yields $614{,}400$ state--action samples
in total, including $409{,}600$ for training. Both couplings reuse
the same samples.
At position $s\in\mathbb R^2$, the expert samples actions from
$\mathcal N(\mu_E(s),\sigma_E^2 I_2)$, where $\mu_E(s)$ points toward
the navigator's local subgoal and $\sigma_E=0.5$.
We train directly on \emph{unclipped} expert
actions and plot the expert and learned Gaussian densities before
any action clipping.

For each fixed pair $(s_0,s_1)$, we draw $n=256$ independent noise
vectors $\xi_i\sim\mathcal N(0,I_2)$ and include their negatives
$\xi_{i+n}=-\xi_i$, giving $N=512$ samples per state. For
$i=1,\ldots,N$, we pair $a_{0,i}=\mu_E(s_0)+\sigma_E\xi_i$ with
\begin{equation}
 a_{1,i} =
 \begin{cases}
 \mu_E(s_1)+\sigma_E\xi_i & \text{(Same-noise)},\\
 \mu_E(s_1)-\sigma_E\xi_i & \text{(Opposite-noise)}.
 \end{cases}
 \label{eq:app:coupling_rules}
\end{equation}
\setlength{\parskip}{2pt}

Under Same-noise, the noise cancels in every action increment
$a_{1,i}-a_{0,i}$, leaving $\Delta\mu_E=\mu_E(s_1)-\mu_E(s_0)$.
Under Opposite-noise, the increment is $\Delta\mu_E-2\sigma_E\xi_i$.
Since every noise vector appears together with its negative, reversing
the sign only permutes the actions at $s_1$. The empirical action
distributions $\widehat P_{s_0}$ and $\widehat P_{s_1}$ are thus
identical across couplings, as is the BCS target
\begin{equation}
 \widehat P_{s_1}-\widehat P_{s_0}
 =\frac1N\sum_{i=1}^N
 \bigl(\delta_{a_{1,i}}-\delta_{a_{0,i}}\bigr).
 \label{eq:app:coupling_target}
\end{equation}

\paragraph{Training.}
We use a $4\times512$ GELU diagonal-Gaussian policy, standardized
position inputs, log standard deviations clipped to $[-5,2]$, and
$500{,}000$ Adam updates at learning rate $3\times10^{-4}$.
The BC and auxiliary losses use separate batches of $256$ state pairs.
BC weights the two endpoints equally. Across five repetitions, methods
share initialization, endpoint samples, and BC sampling within each
repetition. For \texttt{+HOAS}, we use the same hyperparameters as in
the PointMaze experiment in the main text.
For \texttt{+BCS}, we set the auto-scaling target to $10\%$
of the BC gradient norm.

\paragraph{More Visualization.}
To complement the results presented in
Figure~\ref{fig:coupling_invariance} of the main text,
we provide additional visualizations for two other pairs of
consecutive states in OGBench PointMaze.
Figure~\ref{fig:coupling_invariance_appendix} illustrates how
varying the coupling between expert actions can substantially
affect the distributions learned by HOAS, while BCS closely
matches the expert distributions under both couplings
in these examples.
\begin{figure}[t]
    \centering
    \includegraphics[width=0.87\linewidth]{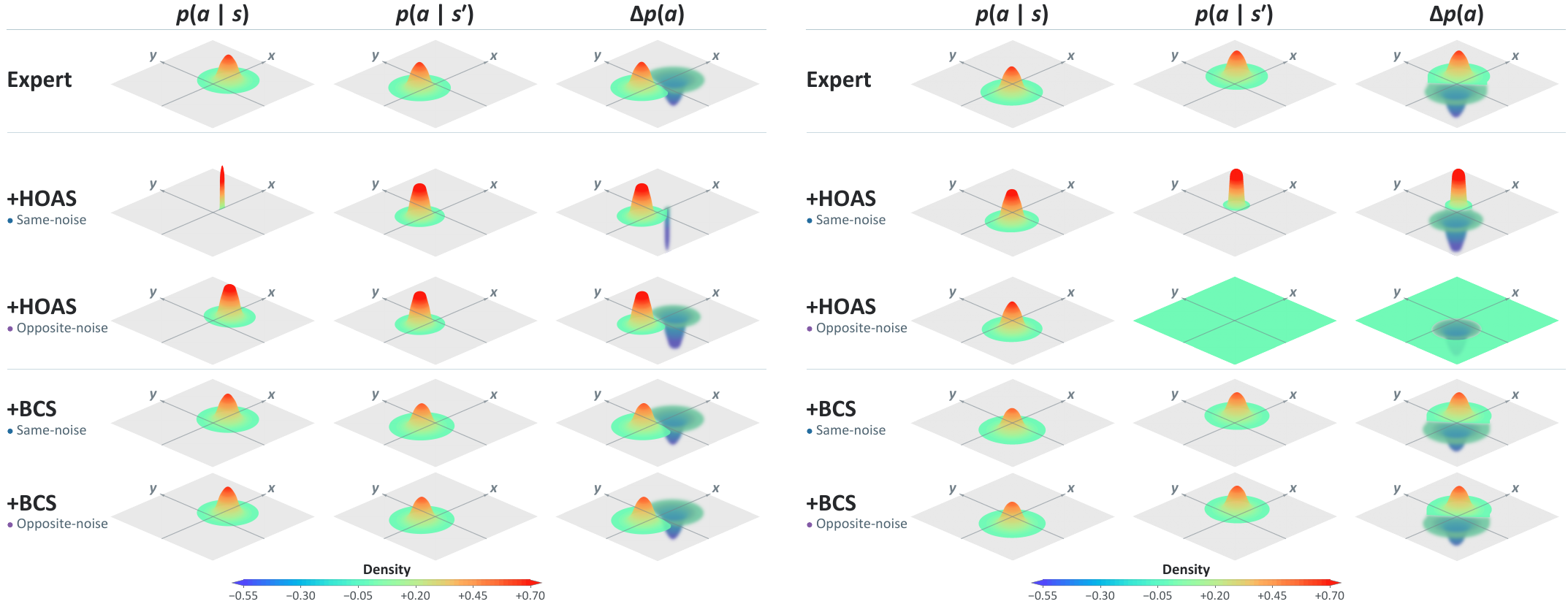}
    
    \caption{
        \textbf{Additional visualizations of learned policies under
        different couplings.}
        Each panel corresponds to a different pair of consecutive
        states $(s_0,s_1)$ in OGBench PointMaze.
        Following Figure~\ref{fig:coupling_invariance}, we visualize,
        from left to right, the action distributions at $s_0$ and
        $s_1$ and their corresponding signed difference.
        We vary the coupling between expert actions while keeping
        both marginal distributions fixed. In these examples,
        changing the coupling leads to noticeable shifts in the
        location and spread of the distributions learned by HOAS,
        whereas those learned by BCS remain close to the expert
        distributions across both couplings.
        }
    \label{fig:coupling_invariance_appendix}
\end{figure}


\subsection{Finite Changes versus Local Derivatives}
\label{app:finite_local_details}
As shown in Figures~\ref{fig:finite_vs_local} and~\ref{fig:pointmaze_finite}, we compare three variants of BCS that share the same behavioral change target $\mu_k(\Delta p)$ but differ in how they represent the learner's behavioral change. Specifically, +BCS (1st) denotes our proposed method in Eq.~\eqref{eq:jvp-loss}, which retains only the first-order variation. +BCS (1st+2nd) denotes the variant that retains the sum of the first- and second-order terms in the Taylor expansion of Eq.~\eqref{eq:taylor-exp-a}. +BCS (all order) denotes the direct signed-measure matching objective in Eq.~\eqref{eq:L}, which uses the full embedding difference $m_\theta(s_1)-m_\theta(s_0)$ without Taylor truncation.

\paragraph{Expert and learner checkpoints.}
For the upper panel of Figure~\ref{fig:finite_vs_local}, we recover
the expert policy from the weights stored under \texttt{metadata/policy}
in the official D4RL \texttt{walker2d-expert-v2} HDF5 file~\citep{fu2020d4rl}.
For all five methods, we reuse the $500{,}000$-step checkpoints from
the main Walker2d experiment.

\paragraph{Directional and finite-difference losses.}
As in Eq.~\eqref{eq:taylor-exp-b}, let $m_\theta(s)$ and $m(s)$ denote
the kernel mean embeddings of the learner's and expert's action
distributions at state $s$, respectively. For each state pair $(s_0,s_1)$,
we compute
\begin{equation}
\begin{aligned}
\mathcal L_{\mathrm{dir}}
&= \bigl\|
   \nabla_s m_\theta(s_0)^\top (s_1-s_0)
   - \nabla_s m(s_0)^\top (s_1-s_0)
   \bigr\|_{\mathcal H_k}^2, \\
\mathcal L_{\mathrm{FD}}
&= \bigl\|
   \bigl(m_\theta(s_1)-m_\theta(s_0)\bigr)
   - \bigl(m(s_1)-m(s_0)\bigr)
   \bigr\|_{\mathcal H_k}^2.
\end{aligned}
\label{eq:app:finite_local_losses}
\end{equation}
We use Jacobian--vector products for the directional derivatives at $s_0$.

\setlength{\parskip}{5pt}
\setlength{\textfloatsep}{16pt plus 2pt minus 2pt}
\setlength{\floatsep}{16pt plus 2pt minus 2pt}

\paragraph{A controlled experiment on PointMaze.}
On OGBench PointMaze Medium~\citep{park2025ogbench}, the official
navigator gives the expert's Gaussian action distribution and its
directional derivative in closed form.
We follow the Same-noise sampling protocol in
Appendix~\ref{app:coupling_details}, with the same number of state
pairs per split and expert actions per endpoint.
In Figure~\ref{fig:pointmaze_finite}, \texttt{+BCS} has the lowest
mean loss on both measures. Adding the second-order term increases
both losses, especially the directional loss.

\begin{figure}[t]
    \centering
    \captionsetup{width=0.72\linewidth}
    \includegraphics[width=0.60\linewidth]{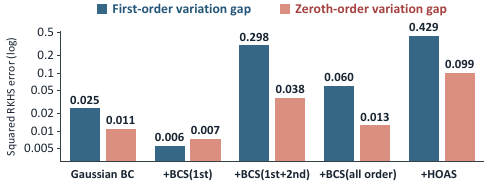}
    \caption{\textbf{Directional and finite-difference losses on PointMaze.}
    Each bar shows the mean loss from Eq.~\eqref{eq:app:finite_local_losses}
    over $100$ test intervals and three training seeds after $500{,}000$ updates.}
    \label{fig:pointmaze_finite}
\end{figure}

\subsection{Gradient Orthogonality}
\label{app:gradient_details}
Table~\ref{tab:bcs-orthogonality} reports mean gradient orthogonality
for Gaussian BC and IQL on D4RL, IQL on OGBench, and GMM on LIBERO,
all trained with BCS as described in Section~\ref{sec:standard-benchmarks}.
For ease of reporting, we average the orthogonal energy measured at
the end of training across all datasets or tasks within each benchmark.
For a more detailed view of how orthogonal energy evolves during training,
see Figures~\ref{fig:jvp_orthogonality}(a) and~\ref{fig:app_orthogonality}.

\setlength{\intextsep}{14pt plus 2pt minus 1pt}
\begin{figure}[ht]
    \centering
    \includegraphics[width=\linewidth]{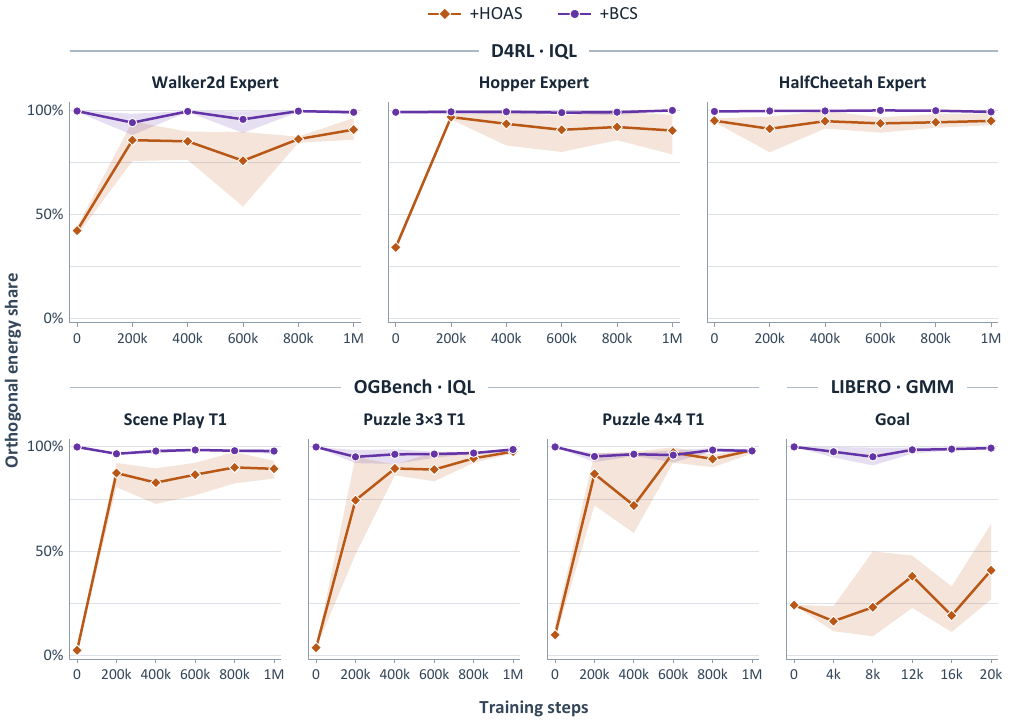}
    \caption{\textbf{Orthogonal energy during IQL and GMM training.}
    Lines show the mean over three seeds, and shading shows the range.
    For~GMM on LIBERO-GOAL, each point uses $32$ ten-frame sequences per seed.}
    \label{fig:app_orthogonality}
\end{figure}

\begin{samepage}
We use checkpoints from the main benchmark experiments for
Figure~\ref{fig:jvp_orthogonality}(a). At each checkpoint, we compute the zeroth- and first-order actor
gradients $g_0,g_1$ on the same diagnostic minibatch, before auxiliary
scaling and optimizer transformations. The orthogonal energy is
\begin{equation}
\mathcal E_\perp=100\left(1-
\frac{\langle g_0,g_1\rangle^2}
     {\|g_0\|_2^2\|g_1\|_2^2}\right)\%.
\label{eq:app:orthogonal_energy}
\end{equation}
\end{samepage}
We compute this quantity per minibatch before averaging; it is undefined
for zero-norm gradients. The parameter vector includes actor
parameters receiving either loss. For GMM, the auxiliary loss acts on
the recurrent network and action head; the visual and language encoders
receive only the zeroth-order gradient. The full-actor statistic thus
also reflects this difference in parameter support.

Figure~\ref{fig:app_orthogonality} complements Figure~\ref{fig:jvp_orthogonality}(a)
with results for IQL on D4RL and OGBench and for GMM on LIBERO-GOAL.

\subsection{Cross Frequency Generalization}
\label{app:cross_frequency}

We test whether near-expert performance at the training frequency
translates to good performance at higher control frequencies.
To give all three methods enough data to learn the task at $20$~Hz,
we train Gaussian BC, BC + HOAS, and BC + BCS on the full dataset of
$1{,}000$ Walker2d trajectories collected at $20$~Hz by a soft
actor-critic expert~\citep{haarnoja2018soft}. We sample minibatches
of $256$ transitions with replacement. 

We evaluate each checkpoint without fine-tuning at $20$, $50$, $100$,
$150$, $200$, and $250$~Hz using $50$ episodes per frequency.
Following the D4RL scoring protocol~\citep{fu2020d4rl}, we normalize
returns separately at each frequency and average over three training seeds.

\section{Additional Benchmark Results}
\label{app:additional_results}

\subsection{LIBERO Results}
\label{app:libero_full_results}

We train each policy jointly on all ten tasks for $20{,}000$ steps and
evaluate the same final checkpoint on every task.
Figure~\ref{fig:app_libero_curves} compares GMM with its +HOAS
 and +BCS variants.

\begin{figure}[ht]
    \centering
    \captionsetup{width=\linewidth}
    \includegraphics[width=\linewidth]{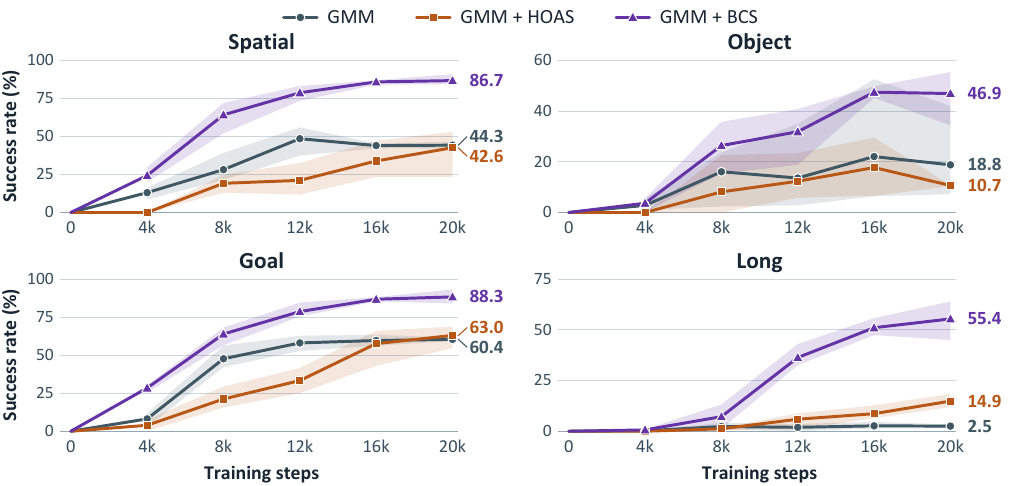}
    \caption{\textbf{Success rate curves for the four LIBERO suites.}
    At each checkpoint, we average success rates over three random seeds.
    The shaded areas span the minimum and maximum success rates across seeds.}
    \label{fig:app_libero_curves}
\end{figure}

\clearpage
\subsection{OGBench Results}
\label{app:ogbench_full_results}
We also report results for each OGBench task over three seeds.

\setlength{\intextsep}{9pt plus 1pt minus 1pt}
\begin{table}[ht]
\centering
\captionsetup{skip=5pt}
\caption{Final success rates (\%, mean \(\pm\) standard deviation) for the
35 OGBench tasks in Table~\ref{tab:ogbench-policy-comparison}.}
\label{tab:app_ogbench_tasks}
\fontsize{9}{10.3}\selectfont
\setlength{\tabcolsep}{0pt}
\setlength{\aboverulesep}{2pt}
\setlength{\belowrulesep}{2pt}
\newcommand{\oggroupgap}{.03\linewidth}
\newcommand{\ogdivider}{\noalign{\vskip 1.9pt{\color{black!35}\hrule height .32pt}\vskip 1.9pt}}
\newcommand{\oghead}[1]{\makebox[.105\linewidth][c]{#1}}
\newcommand{\ogslot}[2]{\makebox[10pt][r]{#1}\kern1pt\makebox[14pt][l]{#2}}
\newcommand{\ogstd}[1]{{\color{black!76}\fontsize{7.1}{8}\selectfont\(\pm#1\)}}
\newcommand{\ogscore}[2]{\ogslot{#1}{\ogstd{#2}}}
\newcommand{\ogwin}[2]{\ogscore{\textbf{#1}}{#2}}
\newcommand{\ogchange}[2]{{\color{black!75}\fontsize{7.1}{8}\selectfont(\(#1\)#2)}}
\newcommand{\ogbestgain}[1]{{\fontsize{7.1}{8}\selectfont\bfseries\boldmath\scriptspace=0pt (\({\uparrow_{}}\)#1)}}
\newcommand{\ogavg}[2]{\ogslot{#1}{#2}}
\newcommand{\ogtopavg}[2]{\ogavg{\textbf{#1}}{#2}}
\begin{tabular}{@{}lccc@{\hspace{\oggroupgap}}ccc@{}}
\toprule
& \multicolumn{3}{@{}c@{\hspace{\oggroupgap}}}{\textbf{Gaussian Policy}}
& \multicolumn{3}{@{}c@{}}{\textbf{Flow Policy}} \\
\cmidrule(r{\oggroupgap}){2-4}\cmidrule{5-7}
\makebox[.34\linewidth][l]{Task}
  & \oghead{IQL}  & \oghead{+HOAS} & \oghead{+BCS}
  & \oghead{FIQL} & \oghead{+HOAS} & \oghead{+BCS} \\
\midrule
antmaze-large-navigate-task1-v0
  & \ogscore{55}{21} & \ogscore{52}{8} & \ogwin{69}{12}
  & \ogscore{13}{11} & \ogscore{3}{3} & \ogwin{14}{12} \\
antmaze-large-navigate-task2-v0
  & \ogscore{43}{14} & \ogscore{25}{9} & \ogwin{59}{9}
  & \ogscore{0}{0} & \ogscore{0}{0} & \ogscore{0}{0} \\
antmaze-large-navigate-task3-v0
  & \ogscore{73}{3} & \ogscore{75}{17} & \ogwin{90}{14}
  & \ogscore{58}{21} & \ogscore{45}{22} & \ogwin{64}{4} \\
antmaze-large-navigate-task4-v0
  & \ogscore{20}{16} & \ogscore{52}{17} & \ogwin{69}{9}
  & \ogscore{0}{0} & \ogwin{1}{1} & \ogwin{1}{2} \\
antmaze-large-navigate-task5-v0
  & \ogscore{59}{7} & \ogwin{80}{3} & \ogscore{75}{15}
  & \ogscore{15}{20} & \ogscore{11}{12} & \ogwin{21}{22} \\
\ogdivider
antmaze-giant-navigate-task1-v0
  & \ogscore{0}{0} & \ogscore{0}{0} & \ogscore{0}{0}
  & \ogscore{0}{0} & \ogscore{0}{0} & \ogscore{0}{0} \\
antmaze-giant-navigate-task2-v0
  & \ogwin{3}{3} & \ogscore{1}{1} & \ogwin{3}{3}
  & \ogscore{0}{0} & \ogscore{0}{0} & \ogscore{0}{0} \\
antmaze-giant-navigate-task3-v0
  & \ogscore{0}{0} & \ogscore{0}{0} & \ogscore{0}{0}
  & \ogscore{0}{0} & \ogscore{0}{0} & \ogscore{0}{0} \\
antmaze-giant-navigate-task4-v0
  & \ogscore{0}{0} & \ogscore{0}{0} & \ogwin{1}{2}
  & \ogscore{0}{0} & \ogscore{0}{0} & \ogscore{0}{0} \\
antmaze-giant-navigate-task5-v0
  & \ogscore{16}{2} & \ogscore{17}{11} & \ogwin{25}{12}
  & \ogscore{0}{0} & \ogscore{0}{0} & \ogscore{0}{0} \\
\ogdivider
humanoidmaze-medium-navigate-task1-v0
  & \ogscore{22}{4} & \ogscore{22}{5} & \ogwin{23}{4}
  & \ogscore{21}{16} & \ogscore{5}{3} & \ogwin{23}{10} \\
humanoidmaze-medium-navigate-task2-v0
  & \ogscore{34}{11} & \ogscore{35}{12} & \ogwin{43}{12}
  & \ogwin{37}{11} & \ogscore{11}{10} & \ogscore{33}{5} \\
humanoidmaze-medium-navigate-task3-v0
  & \ogwin{25}{3} & \ogscore{23}{5} & \ogscore{23}{3}
  & \ogscore{19}{3} & \ogscore{12}{0} & \ogwin{24}{2} \\
humanoidmaze-medium-navigate-task4-v0
  & \ogwin{1}{1} & \ogscore{0}{0} & \ogwin{1}{1}
  & \ogscore{0}{0} & \ogscore{0}{0} & \ogscore{0}{0} \\
humanoidmaze-medium-navigate-task5-v0
  & \ogwin{51}{10} & \ogscore{45}{4} & \ogwin{51}{3}
  & \ogwin{59}{11} & \ogscore{28}{14} & \ogscore{58}{2} \\
\ogdivider
humanoidmaze-large-navigate-task1-v0
  & \ogscore{1}{1} & \ogscore{2}{2} & \ogwin{3}{3}
  & \ogscore{0}{0} & \ogscore{0}{0} & \ogscore{0}{0} \\
humanoidmaze-large-navigate-task2-v0
  & \ogscore{0}{0} & \ogscore{0}{0} & \ogscore{0}{0}
  & \ogscore{0}{0} & \ogscore{0}{0} & \ogscore{0}{0} \\
humanoidmaze-large-navigate-task3-v0
  & \ogwin{5}{1} & \ogscore{3}{4} & \ogwin{5}{1}
  & \ogwin{2}{2} & \ogscore{0}{0} & \ogscore{1}{1} \\
humanoidmaze-large-navigate-task4-v0
  & \ogwin{1}{1} & \ogscore{0}{0} & \ogscore{0}{0}
  & \ogscore{0}{0} & \ogscore{0}{0} & \ogscore{0}{0} \\
humanoidmaze-large-navigate-task5-v0
  & \ogwin{3}{1} & \ogscore{0}{0} & \ogwin{3}{3}
  & \ogscore{0}{0} & \ogscore{0}{0} & \ogscore{0}{0} \\
\ogdivider
scene-play-task1-v0
  & \ogscore{65}{28} & \ogscore{75}{6} & \ogwin{81}{15}
  & \ogwin{99}{2} & \ogscore{76}{23} & \ogscore{96}{7} \\
scene-play-task2-v0
  & \ogscore{2}{2} & \ogwin{5}{6} & \ogscore{1}{1}
  & \ogscore{9}{6} & \ogscore{9}{8} & \ogwin{11}{5} \\
scene-play-task3-v0
  & \ogscore{34}{5} & \ogscore{19}{19} & \ogwin{67}{18}
  & \ogwin{46}{9} & \ogscore{19}{17} & \ogscore{45}{10} \\
scene-play-task4-v0
  & \ogwin{1}{1} & \ogscore{0}{0} & \ogwin{1}{1}
  & \ogwin{5}{4} & \ogscore{1}{1} & \ogwin{5}{4} \\
scene-play-task5-v0
  & \ogscore{0}{0} & \ogscore{0}{0} & \ogwin{1}{1}
  & \ogscore{0}{0} & \ogscore{0}{0} & \ogscore{0}{0} \\
\ogdivider
puzzle-3x3-play-task1-v0
  & \ogscore{38}{26} & \ogwin{47}{6} & \ogscore{39}{4}
  & \ogwin{71}{23} & \ogscore{45}{12} & \ogscore{69}{17} \\
puzzle-3x3-play-task2-v0
  & \ogscore{1}{1} & \ogscore{1}{1} & \ogwin{4}{4}
  & \ogscore{5}{3} & \ogwin{7}{2} & \ogscore{3}{1} \\
puzzle-3x3-play-task3-v0
  & \ogscore{0}{0} & \ogscore{0}{0} & \ogwin{1}{1}
  & \ogwin{2}{2} & \ogscore{1}{1} & \ogscore{1}{2} \\
puzzle-3x3-play-task4-v0
  & \ogscore{5}{6} & \ogscore{0}{0} & \ogwin{15}{27}
  & \ogscore{0}{0} & \ogscore{0}{0} & \ogscore{0}{0} \\
puzzle-3x3-play-task5-v0
  & \ogwin{3}{2} & \ogscore{1}{2} & \ogwin{3}{5}
  & \ogscore{1}{1} & \ogscore{1}{1} & \ogwin{2}{2} \\
\ogdivider
puzzle-4x4-play-task1-v0
  & \ogscore{10}{3} & \ogscore{17}{5} & \ogwin{25}{6}
  & \ogscore{1}{1} & \ogscore{5}{9} & \ogwin{7}{8} \\
puzzle-4x4-play-task2-v0
  & \ogscore{7}{10} & \ogwin{9}{9} & \ogscore{3}{4}
  & \ogscore{0}{0} & \ogwin{1}{1} & \ogscore{0}{0} \\
puzzle-4x4-play-task3-v0
  & \ogwin{15}{4} & \ogscore{12}{7} & \ogscore{11}{8}
  & \ogwin{3}{5} & \ogwin{3}{3} & \ogscore{1}{2} \\
puzzle-4x4-play-task4-v0
  & \ogscore{3}{3} & \ogscore{6}{3} & \ogwin{11}{11}
  & \ogscore{0}{0} & \ogwin{2}{2} & \ogwin{2}{2} \\
puzzle-4x4-play-task5-v0
  & \ogscore{5}{1} & \ogscore{4}{3} & \ogwin{11}{5}
  & \ogscore{0}{0} & \ogwin{1}{1} & \ogscore{0}{0} \\
\midrule
\textbf{Average Score (35 tasks)}
  & \ogavg{17}{} & \ogavg{18}{\ogchange{\uparrow}{1}} & \ogtopavg{23}{\ogbestgain{6}}
  & \ogavg{13}{} & \ogavg{8}{\ogchange{\downarrow}{5}} & \ogtopavg{14}{\ogbestgain{1}} \\
\bottomrule
\end{tabular}
\end{table}

\section{Computational Cost}
\label{app:gmm_cost}

Table~\ref{tab:app:gmm_cost} compares training times with and without BCS.
We estimate the time per run from the time per update.
For GMM, BCS improves success rates on all four LIBERO suites with modest
computational overhead (Figure~\ref{fig:libero-gmm}).
BCS also improves average performance on D4RL and OGBench
(Tables~\ref{tab:d4rl-il-rl} and~\ref{tab:ogbench-policy-comparison})
and reduces both directional and finite-change errors in our PointMaze
toy experiment (Figure~\ref{fig:pointmaze_finite}).

\begin{table}[ht]
\centering
\captionsetup{skip=5pt}
\caption{Training time per run, estimated from update times on a single NVIDIA A100.}
\label{tab:app:gmm_cost}
\small
\renewcommand{\arraystretch}{1.16}
\setlength{\tabcolsep}{0pt}
\setlength{\aboverulesep}{2pt}
\setlength{\belowrulesep}{2pt}
\newcommand{\costgap}{28pt}
\newcommand{\costhead}[1]{\makebox[32pt][c]{#1}}
\begin{tabular}{@{}lcc@{\hspace{\costgap}}cc@{\hspace{\costgap}}cc@{}}
\toprule
& \multicolumn{2}{@{}c@{\hspace{\costgap}}}{\textbf{Gaussian BC}}
& \multicolumn{2}{@{}c@{\hspace{\costgap}}}{\textbf{GMM}}
& \multicolumn{2}{@{}c@{}}{\textbf{IQL}} \\
\cmidrule(r{\costgap}){2-3}\cmidrule(r{\costgap}){4-5}\cmidrule{6-7}
& \costhead{Base} & \costhead{+BCS}
& \costhead{Base} & \costhead{+BCS}
& \costhead{Base} & \costhead{+BCS} \\
\midrule
\makebox[71pt][l]{GPU minutes} & 3.8 & 8.6 & 53.0 & 64.1 & 28.2 & 37.9 \\
\bottomrule
\end{tabular}
\end{table}

\endgroup